%% file: main.tex
\documentclass[10pt,twocolumn,letterpaper]{article}
\usepackage[pagenumbers]{cvpr}  % To force page numbers, e.g. for an arXiv version
\input{preamble}

\definecolor{cvprblue}{rgb}{0.21,0.49,0.74}
\usepackage[pagebackref,breaklinks,colorlinks,allcolors=cvprblue]{hyperref}
\def\confName{CVPR}
\def\confYear{2027}
\title{
    On-Demand Feed-Forward 4D Gaussian Splatting
}
\author{
    Ruxiao Duan\textsuperscript{1,2} \quad
    Daniel Wang\textsuperscript{1,2} \quad
    Patrick Rim\textsuperscript{1} \quad
    Qian Zhang\textsuperscript{2} \quad
    Zhengyang Shen\textsuperscript{2} \quad
    \\
    Eric Turner\textsuperscript{2} \quad
    Federico Tombari\textsuperscript{2} \quad
    Alex Wong\textsuperscript{1} \quad
    Dongxu Zhao\textsuperscript{2}
    \vspace{2mm}
    \\
    \textsuperscript{1}Yale University \quad
    \textsuperscript{2}Google
    \\
    \tt\small \textsuperscript{1}\{ruxiao.duan, daniel.wang.dhw33, patrick.rim, alex.wong\}@yale.edu
    \\
    \tt\small \textsuperscript{2}\{ruxiao, danhw, qzane, zyshen, elturner, tombari, dongxuz\}@google.com
}

\begin{document}

\input{sections/main}
{
    \small
    \bibliographystyle{ieeenat_fullname}
    \bibliography{main}
}
% \clearpage

\input{sections/supp}
% \clearpage
% {
%     \small
%     \bibliographystyle{ieeenat_fullname}
%     \bibliography{main}
% }

\end{document}

%% file: preamble.tex
\usepackage{algorithm}
\usepackage{algorithmicx}
\usepackage{algpseudocode}
\usepackage{multirow}
\usepackage{graphicx}

\usepackage{booktabs}
\usepackage{pifont}
\usepackage{xcolor}
\usepackage{colortbl}
\usepackage{cuted}
\usepackage{capt-of}
\usepackage{tikz}
\DeclareRobustCommand{\circledplus}{%
  \tikz[baseline=-0.55ex]{\node[circle, draw, inner sep=0pt, minimum size=1.75ex, line width=0.55pt] {\scriptsize\sffamily\textbf{+}};}%
}
\DeclareRobustCommand{\circledC}{%
  \tikz[baseline=-0.55ex]{\node[circle, draw, inner sep=0pt, minimum size=1.75ex, line width=0.55pt] {\scriptsize\sffamily C};}%
}

\newcommand{\paragraphtitle}[1]{\noindent \textbf{#1}}
\newcommand{\R}{\mathbb{R}}
\newcommand{\E}{\mathcal{E}}
\newcommand{\Dp}{\mathcal{D}_\text{p}}
\newcommand{\Dg}{\mathcal{D}_\text{g}}
\newcommand{\Df}{\mathcal{D}_\text{f}}
\newcommand{\G}{\mathcal{G}}
\newcommand{\U}{\mathcal{U}}
\newcommand{\V}{\mathcal{V}}
\newcommand{\T}{\mathcal{T}}
\newcommand{\Q}{\mathcal{Q}}
\newcommand{\B}{\mathcal{B}}
\newcommand{\SE}{\mathbb{SE}}
\renewcommand{\S}{\mathbb{S}}
\newcommand{\loss}{\mathcal{L}}
\newcommand{\tsrc}{t_\text{s}}
\newcommand{\ttgt}{t_\text{t}}
\newcommand{\tcam}{t_\text{c}}
\newcommand{\cmark}{\textcolor{ForestGreen}{\ding{51}}}
\newcommand{\xmark}{\textcolor{red}{\ding{55}}}

\expandafter\def\expandafter\UrlBreaks\expandafter{\UrlBreaks\do\_}
\DeclareRobustCommand{\seq}[1]{%
  \begingroup
  \urlstyle{same}%
  \renewcommand{\UrlFont}{\rmfamily\itshape}%
  \nolinkurl{#1}%
  \endgroup
}

%% file: sections/main.tex
\maketitle

\begin{abstract}
Feed-forward 4D Gaussian splatting models have been introduced to directly predict 4D Gaussian primitives from a video for dynamic novel view synthesis.
However, current methods predominantly produce per-pixel, transient Gaussians with linear motion, without establishing persistent, nonlinear trajectories across the video.
Even among persistent designs, pixel-aligned approaches introduce severe redundancy across spacetime, while token-aligned methods lack per-scene adaptivity.
To address all these limitations, we propose feed-forward 4D Gaussian splatting from on-demand spatiotemporal queries, decoding Gaussian trajectories from a video by querying Gaussians adaptively across spacetime according to the scene complexity.
Across eight standardized benchmarks, while prior models achieve an average PSNR of $18.7$--$24.5$, our method improves it to $30.5$.
\end{abstract}

\section{Introduction}

Optimization-based dynamic Gaussian splatting methods~\cite{yang2024deformable,wu20244d,yang2024real} achieve remarkable fidelity in dynamic novel view synthesis (NVS), yet optimizing a representation per scene remains computationally prohibitive, sometimes taking hours to fit a single scene.
Inspired by foundational 3D/4D reconstruction models~\cite{wang2025vggt,wang2026pi,lin2025depth,zhang2025monst3r,feng2025st4rtrack,li2025megasam}, feed-forward 4D Gaussian splatting (FF4DGS)~\cite{xu20254dgt,lin2026movies,yang2026neoverse} has been proposed to directly predict dynamic Gaussians from a video in seconds with a single forward pass, bypassing the time-consuming per-scene optimization process.

However, the trade-off between efficiency offered by feed-forward models and fidelity of optimization-based methods still remains.
Existing FF4DGS approaches predominantly bind Gaussians to input video pixels, each assigned a locally linear velocity, largely for architectural simplicity.
This design is fundamentally suboptimal in three critical aspects compared to general motion representations in optimization-based methods~\cite{yang2024deformable,wu20244d,yang2024real,lei2025mosca,wang2025shape} in terms of modeling scene dynamics.
(1) \textbf{Adaptivity.}
Allocating one Gaussian per pixel is oblivious to the photometric, geometric, and motion complexity of the scene, as primitive allocation is mostly uniform across spacetime, unlike per-scene optimization approaches that dynamically adjust the number of primitives for each scene.
(2) \textbf{Expressiveness.}
Per-pixel Gaussians with linear velocities cannot capture the nonlinear dynamics ubiquitous in real-world scenes, and the Gaussians are consequently made transient with short lifespans as a compromise to model a local segment of the entire motion trajectory, contradicting the physical persistence of common objects in the real world; conversely, to express persistent motion trajectories with pixel-wise Gaussians, for a $T$-frame clip with $H \times W$ pixels, it would require maintaining $THW$ Gaussian primitives at any time and $T^2 HW$ Gaussian states across spacetime, rapidly exhausting GPU memory and incurring severe redundancy across frames.
(3) \textbf{Resolution bottleneck.}
Current feed-forward models cap their Gaussian generation to the transformer network, where the input image resolution is constrained by memory, making the predicted Gaussians ignorant of the fine details in the native-resolution images.

\input{figures/teaser}

\input{figures/method}

To address these issues, we propose feed-forward 4D Gaussian splatting from on-demand spatiotemporal queries.
Rather than densely decoding per-pixel Gaussian primitives, we query the Gaussian at any source-image coordinate at various timestamps, connecting them with splines to derive explicit and persistent Gaussian trajectories (\cref{fig:method}).
This formulation overcomes all the limitations simultaneously:
(1) Queries are allocated adaptively across spacetime according to scene complexity.
(2) Persistent, non-redundant Gaussian trajectories capture nonlinear motions at tractable memory and runtime.
(3) The resolution bottleneck is bypassed by extracting local query patches and base Gaussian colors directly from native-resolution frames.

Our contributions can be summarized as follows:
(1) We propose an on-demand approach for feed-forward 4D Gaussian splatting to resolve the aforementioned limitations.
(2) We establish, to the best of our knowledge, the largest benchmark for evaluating feed-forward dynamic novel view synthesis models, spanning $8$ datasets and $16$ baselines.
(3) We achieve state-of-the-art dynamic scene rendering performance; while prior FF4DGS methods achieve an average rendering PSNR of $18.7$--$24.5$, our approach reaches $30.5$.

\section{Related Work}

\paragraphtitle{Dynamic Gaussian splatting.}
Following the success of Gaussian Splatting~\cite{kerbl20233d} in 3D scene reconstruction and novel view synthesis, numerous works~\cite{yang2024deformable,wu20244d,yang2024real} extend the explicit Gaussian representation to dynamic scenes.
Despite impressive rendering fidelity, per-scene optimization is computationally expensive in general, sometimes requiring hours to learn the representation of a single scene.

\paragraphtitle{Feed-forward reconstruction.}
Foundational feed-forward 3D reconstruction models~\cite{wang2025vggt,wang2026pi,lin2025depth} have revolutionized multi-view reconstruction by directly regressing camera poses and dense point maps from unconstrained image collections via large-scale transformers in a single forward propagation.
Later works further extend this paradigm to dynamic scenes~\cite{zhang2025monst3r,feng2025st4rtrack,li2025megasam}.
Recently, D4RT~\cite{zhang2026efficiently} unifies camera estimation, scene reconstruction, and point tracking through a query-based formulation: a global spatiotemporal encoder extracts scene features, followed by a lightweight decoder that predicts the 3D coordinates of any 2D source point at any target timestamp and camera frame.

\paragraphtitle{Feed-forward 4D Gaussian splatting.}
4DGT~\cite{xu20254dgt} takes calibrated, posed videos to predict pixel-aligned 2D Gaussians with linear velocities and temporally fading opacities, followed by patch-level pruning with a predetermined mask.
StreamSplat~\cite{wu2026streamsplat} incrementally processes consecutive frame pairs from a video stream to infer bidirectional linear motion and temporal opacity decay for grid-aligned 3D Gaussians.
MoVieS~\cite{lin2026movies} predicts canonical per-pixel Gaussians from calibrated, posed frames and queries time-conditioned deformation maps at target timestamps.
Lyra~\cite{bahmani2026lyra} pairs a video diffusion model with a Gaussian decoder supervised by the generated frames.
NeoVerse~\cite{yang2026neoverse} predicts Gaussians with temporal lifespans and bidirectional linear velocities, optionally using a video diffusion model to refine the renderings in a post-hoc manner.
UFO-4D~\cite{hur2026ufo} operates on consecutive image pairs, predicting pixel-aligned Gaussians alongside motion vectors that linearly displace primitives within each pair.
FSM~\cite{ma2026fast} incorporates test-time training to adapt fast weights on input views during inference, with its FSM-LVSM variant directly regressing target views without an explicit scene representation and its FSM-LRM variant decoding Gaussians.
TokenGS~\cite{ren2026tokengs} uses a set of learnable tokens that cross-attend to the multi-view image features to produce a fixed number of Gaussians.
NoPo4D~\cite{balice2026no} reconstructs per-pixel Gaussians with linear velocities from static cameras, predicting 2D pixel shifts and depth displacements toward adjacent frames.
T4GS~\cite{kim2026learning} departs from pixel-aligned representations by decoding a compact set of time-conditioned learnable tokens into Gaussians at any target time.
AEON~\cite{zhang2026aeon} transforms generative video latents into reconstructive 4D latents via an adapter, predicting camera trajectories and 4D Gaussians from monocular videos.

\section{Methodology}

\subsection{Preliminaries}

D4RT~\cite{zhang2026efficiently} is a unified feed-forward 4D reconstruction model that jointly recovers camera poses, point clouds, and point tracks from unconstrained images, based on individual queries.
Specifically, given a video with $T$ uncalibrated and unposed context images $V \in \R^{T \times 3 \times H \times W}$, D4RT employs a transformer encoder $\E$ with alternating frame-wise and global attention layers to extract the global scene feature as $\E(V) \in \R^{T \times N \times d}$ where $N$ is the number of patches per image and $d$ is the embedding dimension.
For any normalized 2D image coordinate $(u, v) \in [0, 1]^2$ in source frame $\tsrc$, its corresponding 3D point $\boldsymbol{x}_{\boldsymbol{q}} \in \R^3$ at time $\ttgt$ in the camera coordinate system of frame $\tcam$ can be derived by a cross-attention point decoder $\Dp$ as 
\begin{equation}
    \boldsymbol{x}_{\boldsymbol{q}} = \Dp(\boldsymbol{q}, \E(V)),
\end{equation}
where $\boldsymbol{q} = (u, v, \tsrc, \ttgt, \tcam)$ is the query and $\tsrc, \ttgt, \tcam \in [T] = \{0, 1, ..., T-1\}$ are the discrete time steps.
From the point queries, camera intrinsics and extrinsics can also be estimated as $K_t \in \R^{3 \times 3}$ and $P_t \in \SE(3)$ for $t \in [T]$.
More details can be found in~\cite{zhang2026efficiently} and~\cref{sec:architecture}.

\subsection{Gaussian Trajectories from Queries}

To achieve on-demand feed-forward 4D Gaussian splatting, we build upon D4RT and introduce a Gaussian decoder $\Dg$, with which the queries cross-attend to the global scene representation to predict Gaussian attributes as
\begin{equation}
    \label{eq:decode_gaussian}
    \Delta \boldsymbol{x}_{\boldsymbol{q}},
    \boldsymbol{s}_{\boldsymbol{q}},
    \boldsymbol{r}_{\boldsymbol{q}},
    \alpha_{\boldsymbol{q}},
    \Delta \boldsymbol{c}_{\boldsymbol{q}}
    = \Dg(\boldsymbol{q}, \E(V)),
\end{equation}
where $\Delta \boldsymbol{x}_{\boldsymbol{q}} \in \R^3$ is the Gaussian mean deviation from the D4RT-predicted point $\boldsymbol{x}_{\boldsymbol{q}}$, $\boldsymbol{s}_{\boldsymbol{q}} \in \R^3_+$ is the scale, $\boldsymbol{r}_{\boldsymbol{q}} \in \S^3$ is the rotation quaternion, $\alpha_{\boldsymbol{q}} \in [0, 1]$ is the opacity, and $\Delta \boldsymbol{c}_{\boldsymbol{q}} \in [-1, 1]^3$ is the color deviation from the source pixel color $\boldsymbol{c}(u, v, \tsrc) \in [0, 1]^3$.
The Gaussian $\G_{\boldsymbol{q}}$ corresponding to the query $\boldsymbol{q}$ is represented by
\begin{equation}
    \G_{\boldsymbol{q}} = \left(
        \boldsymbol{\mu}_{\boldsymbol{q}},
        \boldsymbol{s}_{\boldsymbol{q}},
        \boldsymbol{r}_{\boldsymbol{q}},
        \alpha_{\boldsymbol{q}},
        \boldsymbol{c}_{\boldsymbol{q}}
    \right),
\end{equation}
where Gaussian mean $\boldsymbol{\mu}_{\boldsymbol{q}} = \boldsymbol{x}_{\boldsymbol{q}} + \Delta \boldsymbol{x}_{\boldsymbol{q}} \in \R^3$, color $\boldsymbol{c}_{\boldsymbol{q}} = \text{Clip}(\boldsymbol{c}(u, v, \tsrc) + \Delta \boldsymbol{c}_{\boldsymbol{q}}; 0, 1) \in [0, 1]^3$, and $\text{Clip}(\cdot; 0, 1)$ denotes the operation of clipping values to $[0, 1]$.
See model architectural details in~\cref{sec:architecture,fig:architecture}.

In this scenario, we always let $\tcam = \tsrc$, i.e., the Gaussian attributes are predicted in their own source frame's camera coordinate system.
For simplicity, we use $\G_{\ttgt}$ to denote a Gaussian $\G_{\boldsymbol{q}}$ decoded at target time $\ttgt$.
A similar simplification applies to the notation of all individual Gaussian attributes as well.
As D4RT does not take arbitrary real-valued time as input, the point and Gaussian attributes between given context frames remain undefined.
Assuming the Gaussian trajectories are locally smooth in general, we propose to use cubic Hermite splines to smoothly traverse all the context-frame Gaussians.
Concretely, for any non-integer target time $\ttgt \in [0, T-1]$, with $k = \lfloor \ttgt \rfloor \in [T-1]$, the Gaussian attributes of $\G_{\ttgt}$ are interpolated by
\begin{align}
    \boldsymbol{\mu}_{\ttgt} &= \mathcal{I}_\text{spline}(
        \boldsymbol{\mu}_{k-1},
        \boldsymbol{\mu}_{k},
        \boldsymbol{\mu}_{k+1},
        \boldsymbol{\mu}_{k+2};
        \ttgt
    ),
    \\
    \boldsymbol{r}_{\ttgt} &= \mathcal{I}_\text{slerp}(
        \boldsymbol{r}_{k},
        \boldsymbol{r}_{k+1};
        \ttgt
    ),
    \\
    \boldsymbol{s}_{\ttgt} &= \mathcal{I}_\text{lerp}(
        \boldsymbol{s}_{k},
        \boldsymbol{s}_{k+1};
        \ttgt
    ),
    \\
    \alpha_{\ttgt} &= \mathcal{I}_\text{lerp}(
        \alpha_{k},
        \alpha_{k+1};
        \ttgt
    ),
    \\
    \boldsymbol{c}_{\ttgt} &= \mathcal{I}_\text{lerp}(
        \boldsymbol{c}_{k},
        \boldsymbol{c}_{k+1};
        \ttgt
    ),
\end{align}
where $\mathcal{I}_\text{spline}$, $\mathcal{I}_\text{slerp}$, and $\mathcal{I}_\text{lerp}$ denote cubic Hermite spline interpolation, spherical linear interpolation, and linear interpolation, respectively.
Their respective formulae are elaborated in~\cref{sec:interpolation}.
Intuitively, Gaussians are interpolated with smoothness assumptions across time: their means move in a cubic curve defined by the adjacent four Gaussian means, Gaussians have constant angular velocity for rotation, and their scale, opacity, and color deform linearly between two adjacent context frames.
Through this approach, a continuous Gaussian trajectory can be formulated from a set of discrete Gaussians decoded at various context times.

\subsection{Spatial Query Allocation}

Naively, Gaussian trajectories can be spawned from all pixels of all frames, but these trajectories are highly redundant in 3D space and it is unnecessary to generate all of them.
Therefore, we propose a rendering-based photometric saturation test for on-the-fly generation of unique Gaussian trajectories in~\cref{alg:spatial}.
Instead of spawning fully dense trajectories and performing post-hoc deduplication, we incrementally spawn Gaussians per frame, only at pixels not sufficiently explained by the existing trajectories.
If the rendering error of a pixel is sufficiently low and the accumulation is sufficiently high, we mark the pixel as visited and do not generate a new trajectory from that pixel.
\Cref{fig:spatial} shows a visual example of this procedure.
More algorithmic details are presented in~\cref{sec:algorithm,alg:spawn,alg:partition}.

\paragraphtitle{Adaptive block-level queries.}
Currently, Gaussians are still spawned from individual source pixels; this uniform allocation is still agnostic to the photometric and geometric complexity of the scene.
Smooth regions require fewer, larger Gaussians to represent, whereas complex regions require denser, smaller Gaussians to capture fine details.
To adaptively allocate Gaussians across space, we employ a quadtree block partitioning strategy.
Specifically, instead of densely querying all unvisited pixels in $\U_{\tsrc}$ at Line~5 of~\cref{alg:spatial}, we divide the image $I_{\tsrc}$ into blocks of $B \times B$ pixels.
Each block is then recursively subdivided into four sub-blocks until both photometric smoothness (the pixel color variance within the block falls below a threshold $\tau_c$) and geometric smoothness (the depth variance relative to adjacent blocks is within $\tau_z$) are satisfied.
Queries $(u, v)$ are then placed at the centers of all leaf blocks that contain at least one unvisited pixel, and the base color of this Gaussian becomes the average color of pixels in this block.

Furthermore, to ensure each Gaussian properly covers its corresponding block in 3D space, we make the Gaussian scale self-adaptive to the block size.
Rather than predicting the unconstrained 3D scale $\boldsymbol{s}$ directly as in~\cref{eq:decode_gaussian}, the network predicts a scale factor $\Delta\boldsymbol{s} \in \R^3_+$ which is multiplied by a base scale $s_0 \in \R_+$ to obtain the Gaussian scale $\boldsymbol{s}$ as
\begin{equation}
    \boldsymbol{s} = s_0 \cdot \Delta\boldsymbol{s},
    \quad
    s_0 = \frac{b \cdot z}{2} \left( \frac{1}{f_x} + \frac{1}{f_y} \right),
\end{equation}
where $b$ is the width of the leaf block in pixels, $z$ is the estimated depth of this point, and $f_x$ and $f_y$ are the estimated camera focal lengths.
Through this approach, the Gaussians are adaptively allocated in space according to the photometric and geometric scene complexity, drastically reducing redundant primitives in flat areas while allocating more Gaussians to reconstruct details of non-smooth regions.

\input{algorithms/spatial}

\paragraphtitle{High-resolution rendering.}
Existing FF4DGS methods encode the input video with a transformer and decode dense Gaussians directly from the features, with a resolution bottleneck: the image resolution that the encoder can ingest is restricted by memory and the Gaussians produced are ignorant of the native-resolution details beyond that limit.
Our query-based design bypasses this restriction by sampling color directly at pixels in the native-resolution image and assigning it as the Gaussian's base color.
Additionally, a local image patch centered at each query coordinate from the native-resolution image is passed to the decoder to recover fine geometric details (\cref{fig:architecture}).
As a result, the scene details from the original native-resolution images are preserved throughout the entire feed-forward process, enabling the model to directly scale to arbitrary-resolution inputs.

\input{figures/spatial}

\subsection{Temporal Query Allocation}

% A dynamic 3D trajectory can be viewed as a continuous time-varying signal $\boldsymbol{x}(t)$.
% The Nyquist-Shannon sampling theorem~\cite{nyquist1928certain,shannon1949communication} states that the minimum sampling frequency required to reconstruct a continuous signal without aliasing is fundamentally governed by its bandwidth.
Different trajectories have different complexities and do not require the same temporal sampling frequency to represent.
For instance, a static surface exhibits zero motion frequency, requiring only a single point to define its position across time; a surface point with constant linear velocity can have its path uniquely determined by two points at the trajectory boundary.
Densely querying Gaussian parameters at all target time $\ttgt \in [T]$ leads to severe sampling redundancy and is highly unnecessary.
To eliminate this redundancy, we formulate an on-demand temporal query allocation strategy that dynamically adapts temporal sampling density to the motion complexity of each physical trajectory.

For a source point $(u, v, \tsrc)$ to query, we first decode its Gaussian at its own time with query formulated as $\boldsymbol{q} = (u, v, \tsrc, \tsrc, \tsrc)$.
Then, we employ a lightweight motion frequency predictor $\Df$ to predict
\begin{equation}
    \hat{f} = \Df(\boldsymbol{q}, \E(V)),
\end{equation}
where $\hat{f}$ is the estimated sampling frequency needed to represent this trajectory.
Then, we sample $\ttgt$ along this trajectory at this frequency instead of iterating through $[T]$.
More details about sampling frequency are provided in~\cref{sec:frequency}.

\subsection{Learning}

The D4RT encoder $\E$ and point decoder $\Dp$ are frozen.
We first train the motion frequency probe $\Df$ by the actual frequency $f$ required to approximate each trajectory decoded at all the target time $\ttgt \in [T]$ with
\begin{equation}
    \loss_\text{freq} = (f - \hat{f})^2.
\end{equation}
Then freezing $\Df$, the Gaussian decoder $\Dg$ is subsequently trained with the rendering objective as
\begin{align}
    \loss_{\text{render},{\ttgt}}
    = \| I_{\ttgt} - \hat{I}_{\ttgt} \|_1
    &+ \lambda_\text{SSIM} \left( 1 - \text{SSIM}(I_{\ttgt}, \hat{I}_{\ttgt}) \right)
    \nonumber
    \\
    &+ \lambda_\text{LPIPS} \text{LPIPS}(I_{\ttgt}, \hat{I}_{\ttgt}),
\end{align}
for each target time $\ttgt$.
During training, for each scene, we select some views as context and some as target for supervision.
See training details and hyperparameters in~\cref{sec:training}.

\input{tables/main}

\section{Experiments}

\subsection{Settings}

\paragraphtitle{Implementation.}
We use pretrained D4RT~\cite{zhang2026efficiently} as a frozen backbone, and train the lightweight Gaussian head on unlabeled videos using rendering loss with $\lambda_\text{SSIM} = 0.2$ and $\lambda_\text{LPIPS} = 0.8$ for only $1{,}000$ iterations.
Each training iteration processes a $16$-frame video clip per GPU, rendered from $3$ context and $8$ target views for supervision.
Training is performed on $8$ NVIDIA RTX PRO 6000 Blackwell GPUs, taking approximately an hour in total, while inference is performed on a single GPU of the same type.

\paragraphtitle{Datasets.}
We use OVIS~\cite{qi2022occluded}, HoloAssist~\cite{wang2023holoassist}, and SA-V~\cite{ravi2025sam} for training and ADT~\cite{pan2023aria}, DAVIS~\cite{pont20172017}, DyCheck~\cite{gao2022monocular}, HyperNeRF~\cite{park2021hypernerf}, N3DVS~\cite{li2022neural}, Nerfies~\cite{park2021nerfies}, NVIDIA~\cite{yoon2020novel}, and TUM~\cite{sturm2012benchmark} for testing.
No test data is seen during training by either D4RT or our decoders.

\paragraphtitle{Baselines.}
We compare with a total of $16$ feed-forward dynamic NVS models.
Among them, $11$ are FF4DGS methods, which produce Gaussians in a feed-forward manner from the video and directly rasterize them to obtain renderings, including 4DGT~\cite{xu20254dgt}, StreamSplat~\cite{wu2026streamsplat}, MoVieS~\cite{lin2026movies}, Lyra~\cite{bahmani2026lyra}, NeoVerse~\cite{yang2026neoverse}, UFO-4D~\cite{hur2026ufo}, FSM-LRM~\cite{ma2026fast}, TokenGS~\cite{ren2026tokengs}, NoPo4D~\cite{balice2026no}, T4GS~\cite{kim2026learning}, and AEON~\cite{zhang2026aeon}.
Another $5$ baselines are latent NVS methods FL4N~\cite{hong2026fl4n} and FSM-LVSM~\cite{ma2026fast}, which synthesize novel views from latent features without explicit scene representations, and post-hoc diffusion refinement methods applied in~\cite{kim2026learning,yang2026neoverse}.

\input{figures/broom}
\input{figures/highres_quantitative}

\paragraphtitle{Metrics.}
To assess the quality of novel view synthesis, we use PSNR, SSIM, and LPIPS-VGG metrics.
Additionally, to evaluate efficiency, we also report inference time, peak GPU memory, and number of Gaussians per scene.

\paragraphtitle{Protocols.}
By default, the renderings are evaluated at a unified resolution of $512$ pixels on the longer edge while preserving the original aspect ratio.
As each baseline relies on its own input resizing scheme, we follow each method's published preprocessing pipeline when downsampling native-resolution inputs, and resize all renderings back to the shared evaluation resolution for a fair comparison.
We evaluate on sequences of $32$ context frames with stride $2$ and render $31$ intermediate held-out target views at the midpoint timestamps between context frames, except on NVIDIA, which has $12$ context frames and is evaluated on its context timestamps from a fixed target view.

\subsection{Results}

\paragraphtitle{Quantitative results.}
\Cref{tab:main} compares our method against feed-forward dynamic NVS baselines.
Our model achieves the best performance unanimously across every dataset and rendering metric, outperforming the second best by $6.0$dB in PSNR.
This quality leap comes with great efficiency, as our model reconstructs and renders a sequence in $1.8$s using only $8.0$GiB memory and $2.6$M Gaussians on average.

\paragraphtitle{Qualitative results.}
\Cref{fig:broom} shows a challenging scenario where the camera and the dynamic object in the scene are both rapidly moving.
Existing baselines struggle, showing extremely blurry or duplicated broom handles.
In contrast, our approach cleanly captures the dynamics, preserving the shape of the handle and background gravel that matches the ground truth.
See more qualitative figures in~\cref{sec:qualitative}.

\input{tables/static}

\paragraphtitle{High-resolution rendering.}
\Cref{fig:highres_quantitative} evaluates methods at the native resolutions of the test datasets.
For each baseline, we incrementally scale the input resolution (measured by the longer edge in pixels) by integer multiples of its default resolution until reaching the dataset's native resolution or encountering an out-of-memory failure.
As shown, feeding higher-resolution inputs to existing baselines either fails to improve (and often degrades) rendering quality, or rapidly exhausts GPU memory.
In contrast, our method, which directly samples queries from native-resolution images, can preserve complete appearance information and bypass the encoder's spatial resolution bottleneck, achieving the highest PSNR across all the benchmarks.
\Cref{fig:highres_qualitative} shows qualitative high-resolution renderings, with each baseline running on its optimal input resolution from~\cref{fig:highres_quantitative}.
Our approach yields significantly sharper reconstructions of fine-grained details compared to the baselines.

\input{figures/highres_qualitative}
\input{tables/perscene}

\paragraphtitle{Static-scene rendering.}
We also evaluate our method on three static NVS datasets in~\cref{tab:static}.
Compared to other feed-forward 3D/4D Gaussian methods, we achieve considerably better performance across all metrics and even outperform specialized FF3DGS models in PSNR across all three benchmarks, demonstrating that our representation is not restricted to dynamic scenes but naturally generalizes to static ones even without explicitly training on static data.

\input{figures/long}

\paragraphtitle{Per-scene optimization.}
\Cref{tab:perscene} compares our approach against several per-scene optimization baselines on the NVIDIA dataset.
This is the most challenging benchmark for feed-forward models in general as shown in~\cref{tab:main}, where per-scene optimization methods provide more accurate renderings than direct feed-forward networks.
However, with under a minute of test-time optimization applied to the Gaussians predicted by our feed-forward network, we achieve the best overall rendering quality while running orders of magnitude faster than per-scene optimization.

\paragraphtitle{Long-sequence rendering.}
\Cref{fig:long} compares FF4DGS methods across sequence lengths from $16$ to $256$ frames on three long-sequence datasets.
Across the sequence lengths, our method consistently achieves the best performance, outperforming baselines by a large margin.

\paragraphtitle{Query deduplication ablation.}
We compare different query strategies in~\cref{tab:deduplication}.
Dense querying spawns a trajectory from every pixel across all frames, making rendering prohibitively slow while overcrowding the scene with redundant primitives that degrade rendering quality.
Spatial query deduplication via photometric saturation rejection and adaptive block queries cuts the inference time from $345.6$s to $9.3$s, while improving the renderings.
Without temporal deduplication, the model must still decode every trajectory at all target timestamps, incurring redundant computation and per-frame track jitter.
By further incorporating selective temporal decoding, inference is accelerated to $1.8$s while the rendering quality is further enhanced.

\input{tables/deduplication}
\input{figures/frequency}

\paragraphtitle{Sampling frequency prediction.}
Using the predicted sampling frequency maps shown in~\cref{fig:frequency}, our model queries only the discrete time steps needed to accurately represent each trajectory.
In particular, fast-moving regions, such as the dog's tail, the driver's arms, and the person's fingers, are identified as frequently moving, and the model determines that more knots are needed to represent their trajectories.
In contrast, the static and slow-moving objects in the scene have lower sampling frequency, meaning that fewer knots are necessary to describe their motions.

\paragraphtitle{Gaussian persistency.}
\Cref{fig:lifespan} compares the Gaussian lifespans of various FF4DGS methods, where lifespan is defined as the time a Gaussian has opacity above $0.5$.
We plot the survival function curves of lifespan, showing the proportion of Gaussians with lifespan exceeding every threshold.
Our approach produces generally more persistent Gaussians than most of the prior works.
The only two prior methods that provide relatively persistent Gaussians are TokenGS and T4GS, both of which adopt a non-pixel-aligned design; however, due to the lack of pixel-level correspondence, their rendering performance is generally weaker than that of other baselines, as shown in~\cref{tab:main}.

\paragraphtitle{Object-centric reconstruction.}
Our query-based formulation enables object-driven reconstruction.
Specifically, we can employ an off-the-shelf segmentation model~\cite{carion2026sam} to obtain object masks from text prompts (e.g., ``teddy bear'' and ``dog'' in~\cref{fig:objects}).
Queries are then placed exclusively within masked regions, spawning Gaussians only for the specified target object.
This is more efficient than reconstructing dense Gaussians across the entire scene followed by post-hoc pruning, particularly when downstream applications only require specific objects of interest.

\input{figures/lifespan}
\input{figures/objects}

\section{Conclusion}

We present on-demand feed-forward 4D Gaussian splatting, decoding persistent, non-pixel-aligned Gaussian trajectories from videos with spatiotemporal queries.
Queries are allocated adaptively across spacetime according to the photometric, geometric, and motion complexity of the scene, spawning non-redundant Gaussians only where and when necessary on-the-fly.
Across eight dynamic novel view synthesis benchmarks, we achieve state-of-the-art rendering quality over all baselines, while also excelling in high-resolution, static, long-term, and object-centric rendering.

% \paragraphtitle{Limitations.}
% Despite its strong performance, our method does not currently support temporal extrapolation beyond the observed time interval.
% In addition, it operates offline rather than on streaming inputs and partially relies on the tracking accuracy of the underlying backbone.
% Addressing these limitations is a promising direction for future work.

% \newpage

% \section*{LLM Usage Statement}
% Gemini was used for grammatical refinement, typographical corrections, and code debugging.
% The authors reviewed all content and take full responsibility for the scientific claims, assessments, and decisions.

%% file: figures/teaser.tex
\begin{figure}[t]
    \centering
    \includegraphics[width=\linewidth]{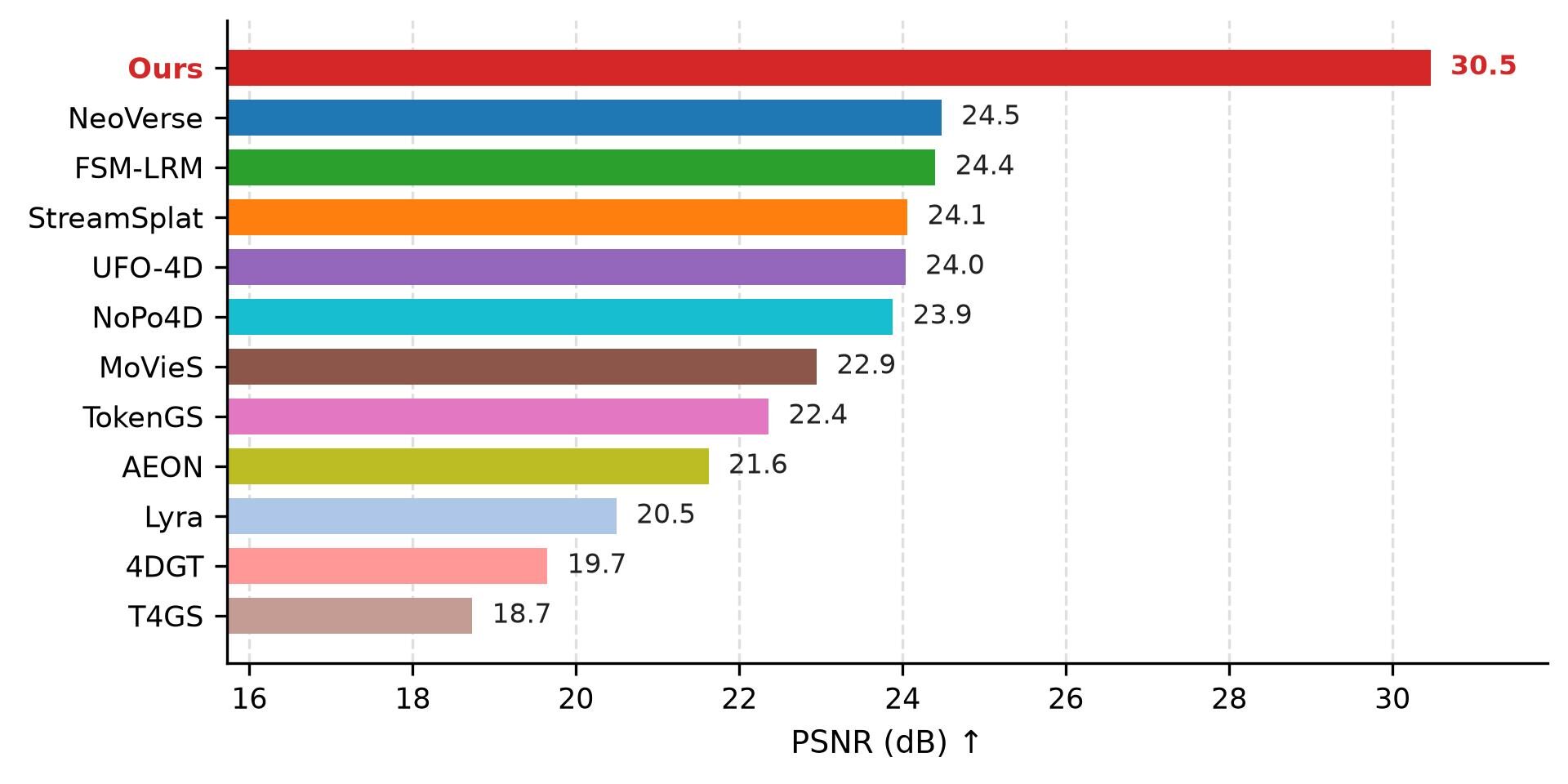}
    \vspace{-8mm}
    \caption{
        Average rendering PSNR on $8$ dynamic NVS datasets.
    }
    \label{fig:teaser}
\end{figure}

%% file: figures/method.tex
\begin{figure*}[t]
    \centering
    \includegraphics[width=0.94\linewidth]{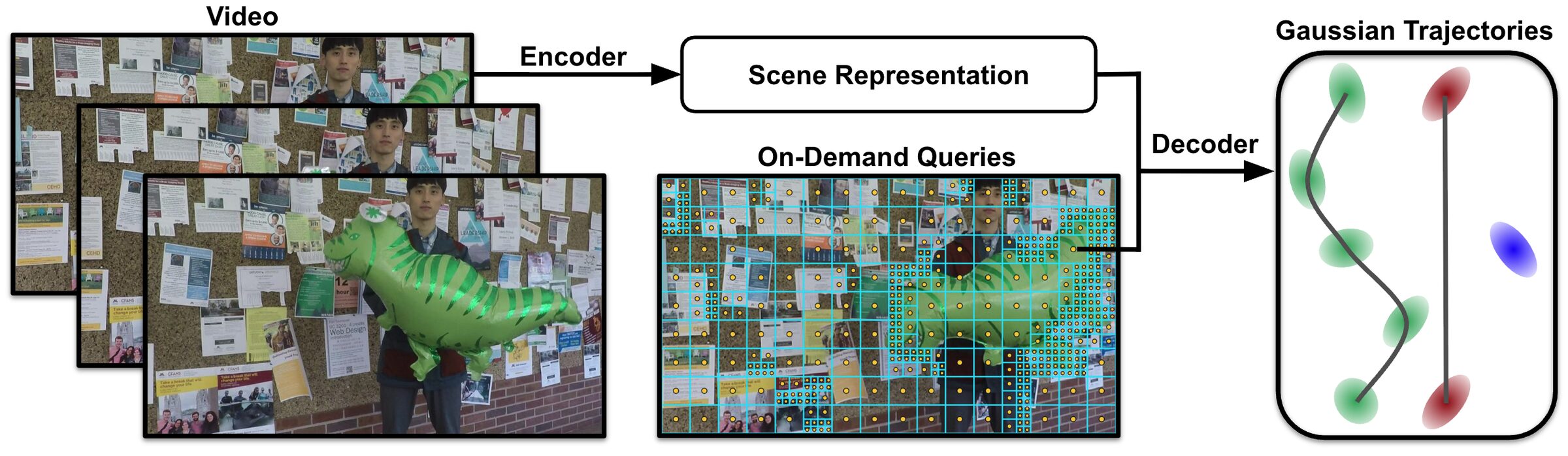}
    \vspace{-4mm}
    \caption{
        On-demand feed-forward 4D Gaussian splatting.
        Given a video, the encoder extracts a global scene representation, to which each query cross-attends to decode its Gaussian trajectory.
        Queries are allocated adaptively across spacetime to spawn Gaussians only where and when necessary, avoiding redundancy.
        Various numbers of temporal knots per trajectory naturally capture diverse motion complexities, from single-knot static primitives (blue) and two-knot linear motions (red) to multi-knot splines for complex nonlinear curves (green).
    }
    \label{fig:method}
\end{figure*}

%% file: algorithms/spatial.tex
\begin{algorithm}[t]
\caption{Spatial Gaussian Spawning}
\label{alg:spatial}
\begin{algorithmic}[1]
\Require Video $V = \{I_t\}_{t \in [T]}$, cameras $\{K_t, P_t\}_{t \in [T]}$, error tolerance $\delta_r > 0$, opacity threshold $\delta_\alpha \in [0, 1]$.
\Ensure Gaussian trajectory set $\G$.
\State $\G \gets \varnothing$ \Comment{Initialize Gaussian trajectory set}
\State $\V \gets \mathbf{0}^{T \times H \times W}$ \Comment{Initialize binary visited mask}
\For{$\tsrc = 0$ \textbf{to} $T-1$}
    \State $\U_{\tsrc} \gets \{ (u, v) \mid \V[\tsrc, v, u] = 0 \}$ \Comment{Unvisited pixels}
    \State $\G \gets \G \cup \Call{Spawn}{\U_{\tsrc}, \tsrc}$ \Comment{Spawn new trajectories}
    \If{$\tsrc < T - 1$}
        \State $\ttgt \gets \tsrc + 1$ \Comment{Examine immediate next frame}
        \State $\hat{I}_{\ttgt}, \hat{A}_{\ttgt} \gets \Call{Rasterize}{\G, \ttgt, K_{\ttgt}, P_{\ttgt}}$ \Comment{Render}
        \State $E_{\ttgt} \gets |I_{\ttgt} - \hat{I}_{\ttgt}| \in \mathbb{R}^{H \times W}$ \Comment{Photometric error}
        \State $\V[\ttgt] \gets (E_{\ttgt} < \delta_r) \land (\hat{A}_{\ttgt} > \delta_\alpha)$ \Comment{Visit pixels}
    \EndIf
\EndFor
\State \Return $\G$
\end{algorithmic}
\end{algorithm}

%% file: figures/spatial.tex
\begin{figure}[t]
    \centering
    \includegraphics[width=\linewidth]{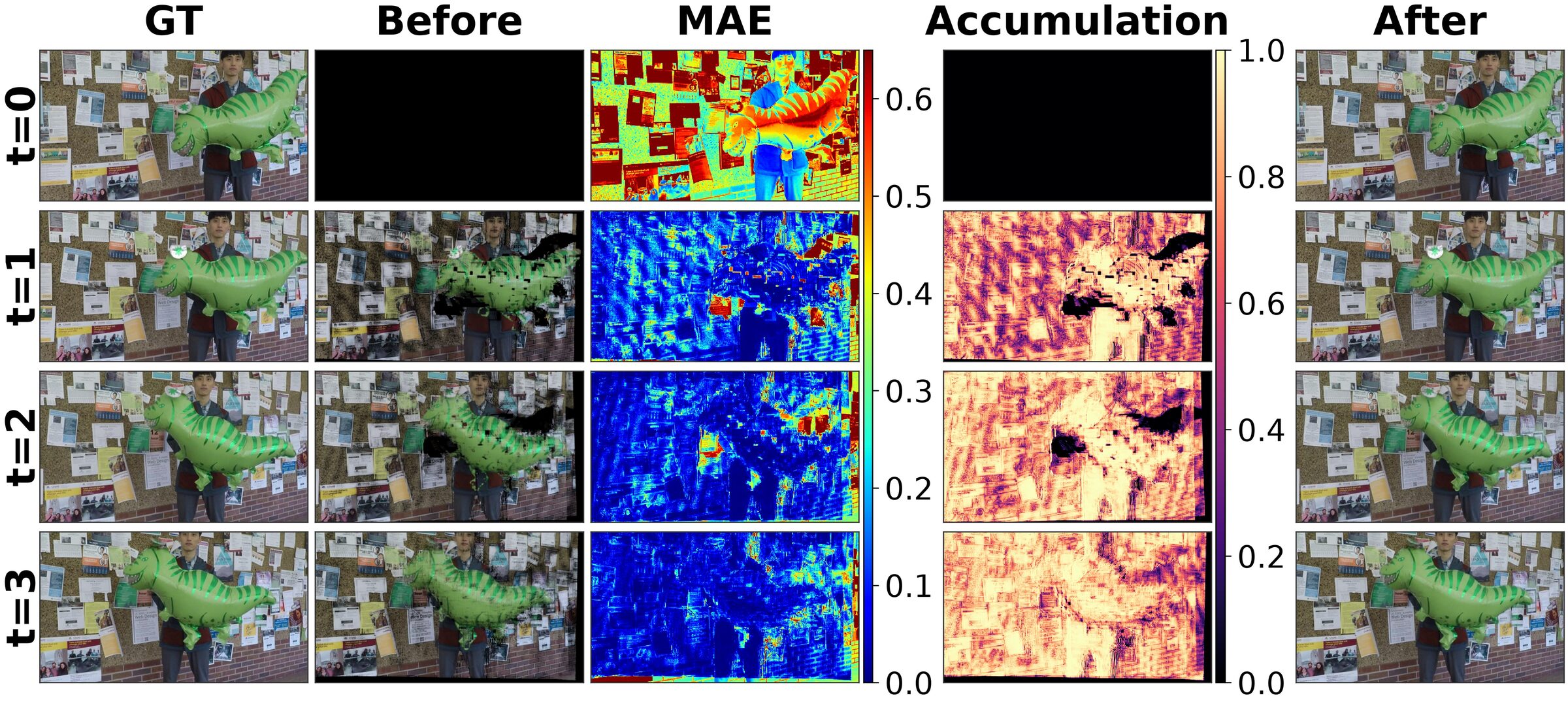}
    \vspace{-7mm}
    \caption{
        Incremental trajectory generation driven by error and accumulation maps.
        \textbf{Before}/\textbf{After}: renderings at frame $t$ before/after spawning Gaussians from unvisited pixels at this frame.
    }
    \label{fig:spatial}
\end{figure}

%% file: tables/main.tex
\begin{table*}[t]
    \caption{Quantitative evaluation of feed-forward dynamic NVS methods across $8$ datasets, reporting rendering quality (PSNR, SSIM, LPIPS-VGG) and efficiency (time, memory, number of Gaussians) metrics. The best numbers are in \textbf{bold} and second-best are \underline{underlined}. \textbf{CF}: camera-free (requires no camera intrinsics or extrinsics); \textbf{NPA}: non-pixel-aligned (Gaussians are not produced per input pixel).}
    \vspace{-3mm}
    \centering
    \setlength{\tabcolsep}{0.5\tabcolsep}
    \newlength{\metricw}\settowidth{\metricw}{M(GiB)}
    \newcolumntype{M}{>{\centering\arraybackslash}p{\metricw}}
    \providecommand{\colhdr}[1]{\ooalign{\hfil#1\hfil\cr\hfil\raisebox{-\dp\strutbox}[0pt][0pt]{\rule{\dimexpr 3\metricw + 4\tabcolsep\relax}{\cmidrulewidth}}\hfil\cr}}
    \resizebox{\textwidth}{!}{
    \begin{tabular}{l c c | *{5}{MMM}}
    \toprule
        & & & \multicolumn{3}{c}{\colhdr{ADT~\cite{pan2023aria}}} & \multicolumn{3}{c}{\colhdr{DAVIS~\cite{pont20172017}}} & \multicolumn{3}{c}{\colhdr{DyCheck~\cite{gao2022monocular}}} & \multicolumn{3}{c}{\colhdr{HyperNeRF~\cite{park2021hypernerf}}} & \multicolumn{3}{c}{\colhdr{N3DVS~\cite{li2022neural}}}
        \\[\aboverulesep]
        Method & CF & NPA
        & PSNR$\uparrow$ & SSIM$\uparrow$ & LPIPS$\downarrow$ & PSNR$\uparrow$ & SSIM$\uparrow$ & LPIPS$\downarrow$ & PSNR$\uparrow$ & SSIM$\uparrow$ & LPIPS$\downarrow$ & PSNR$\uparrow$ & SSIM$\uparrow$ & LPIPS$\downarrow$ & PSNR$\uparrow$ & SSIM$\uparrow$ & LPIPS$\downarrow$
        \\
    \midrule
        \multicolumn{18}{l}{\textit{Latent NVS \& Post-Hoc Diffusion}} \\
        T4GS-Diffusion~\cite{kim2026learning} & \cmark & \cmark
        & 17.739 & 0.542 & 0.488
        & 14.934 & 0.388 & 0.521
        & 14.405 & 0.365 & 0.484
        & 14.132 & 0.398 & 0.571
        & 26.727 & 0.895 & 0.145
        \\
        FL4N-Unposed~\cite{hong2026fl4n} & \cmark & 
        & 25.238 & 0.777 & 0.220
        & 19.163 & 0.501 & 0.372
        & 20.131 & 0.510 & 0.263
        & 21.516 & 0.590 & 0.267
        & 30.105 & 0.900 & 0.099
        \\
        FL4N-Posed~\cite{hong2026fl4n} & \xmark & 
        & 28.285 & 0.857 & 0.152
        & 21.585 & 0.612 & 0.240
        & 22.511 & 0.624 & 0.210
        & 24.709 & 0.720 & 0.187
        & 30.338 & 0.903 & 0.097
        \\
        NeoVerse-Diffusion~\cite{yang2026neoverse} & \cmark & \xmark
        & 31.269 & 0.905 & \underline{0.129}
        & 24.051 & 0.730 & 0.212
        & 24.212 & 0.702 & 0.192
        & 24.927 & 0.734 & 0.197
        & \underline{33.188} & \underline{0.956} & \underline{0.073}
        \\
        FSM-LVSM~\cite{ma2026fast} & \xmark & 
        & \underline{33.175} & \underline{0.919} & 0.185
        & \underline{24.524} & \underline{0.734} & 0.212
        & \underline{25.583} & \underline{0.724} & 0.222
        & \underline{26.680} & \underline{0.772} & 0.194
        & 31.761 & 0.920 & 0.148
        \\
    \midrule
        \multicolumn{18}{l}{\textit{Direct Gaussian Rasterization}} \\
        T4GS~\cite{kim2026learning} & \cmark & \cmark
        & 19.166 & 0.608 & 0.504
        & 15.563 & 0.393 & 0.617
        & 18.735 & 0.465 & 0.502
        & 16.666 & 0.477 & 0.573
        & 24.777 & 0.747 & 0.344
        \\
        4DGT~\cite{xu20254dgt} & \xmark & \xmark
        & 27.519 & 0.859 & 0.242
        & 17.415 & 0.499 & 0.493
        & 20.407 & 0.583 & 0.353
        & 17.938 & 0.519 & 0.451
        & 25.234 & 0.860 & 0.229
        \\
        Lyra~\cite{bahmani2026lyra} & \xmark & \xmark
        & 24.659 & 0.775 & 0.362
        & 20.403 & 0.602 & 0.351
        & 20.143 & 0.541 & 0.440
        & 19.400 & 0.552 & 0.515
        & 23.857 & 0.754 & 0.286
        \\
        AEON~\cite{zhang2026aeon} & \cmark & \xmark
        & 24.405 & 0.755 & 0.297
        & 19.763 & 0.539 & 0.349
        & 20.496 & 0.532 & 0.341
        & 20.020 & 0.555 & 0.400
        & 26.989 & 0.850 & 0.171
        \\
        TokenGS~\cite{ren2026tokengs} & \xmark & \cmark
        & 24.794 & 0.829 & 0.335
        & 20.094 & 0.575 & 0.516
        & 20.790 & 0.590 & 0.452
        & 21.834 & 0.655 & 0.474
        & 27.606 & 0.849 & 0.253
        \\
        MoVieS~\cite{lin2026movies} & \xmark & \xmark
        & 27.176 & 0.835 & 0.174
        & 20.751 & 0.647 & 0.271
        & 21.289 & 0.664 & 0.232
        & 21.565 & 0.672 & 0.281
        & 31.728 & \underline{0.956} & 0.082
        \\
        NoPo4D~\cite{balice2026no} & \cmark & \xmark
        & 27.148 & 0.841 & 0.231
        & 21.143 & 0.600 & 0.333
        & 24.029 & 0.715 & 0.225
        & 23.410 & 0.702 & 0.290
        & 31.165 & 0.925 & 0.127
        \\
        UFO-4D~\cite{hur2026ufo} & \cmark & \xmark
        & 30.341 & 0.886 & 0.136
        & 23.975 & 0.724 & \underline{0.159}
        & 23.795 & 0.696 & \underline{0.168}
        & 24.540 & 0.717 & \underline{0.170}
        & 27.270 & 0.840 & 0.117
        \\
        StreamSplat~\cite{wu2026streamsplat} & \cmark & \xmark
        & 30.816 & 0.878 & 0.198
        & 23.858 & 0.683 & 0.256
        & 22.764 & 0.612 & 0.339
        & 23.262 & 0.650 & 0.333
        & 31.749 & 0.919 & 0.162
        \\
        FSM-LRM~\cite{ma2026fast} & \xmark & \xmark
        & 29.371 & 0.873 & 0.279
        & 20.785 & 0.559 & 0.446
        & 23.724 & 0.674 & 0.337
        & 23.738 & 0.685 & 0.376
        & 31.418 & 0.914 & 0.178
        \\
        NeoVerse~\cite{yang2026neoverse} & \cmark & \xmark
        & 28.173 & 0.869 & 0.209
        & 22.969 & 0.686 & 0.245
        & 24.298 & 0.719 & 0.229
        & 25.651 & 0.759 & 0.217
        & 31.357 & 0.932 & 0.132
        \\
        \textbf{Ours} & \cmark & \cmark
        & \textbf{36.324} & \textbf{0.953} & \textbf{0.099}
        & \textbf{27.104} & \textbf{0.846} & \textbf{0.141}
        & \textbf{28.609} & \textbf{0.869} & \textbf{0.119}
        & \textbf{30.513} & \textbf{0.903} & \textbf{0.100}
        & \textbf{42.937} & \textbf{0.985} & \textbf{0.038}
        \\
    \midrule
        & & & \multicolumn{3}{c}{\colhdr{Nerfies~\cite{park2021nerfies}}} & \multicolumn{3}{c}{\colhdr{NVIDIA~\cite{yoon2020novel}}} & \multicolumn{3}{c}{\colhdr{TUM~\cite{sturm2012benchmark}}} & \multicolumn{3}{c}{\colhdr{\textbf{Average Quality}}} & \multicolumn{3}{c}{\colhdr{\textbf{Average Efficiency}}}
        \\[\aboverulesep]
        Method & CF & NPA
        & PSNR$\uparrow$ & SSIM$\uparrow$ & LPIPS$\downarrow$ & PSNR$\uparrow$ & SSIM$\uparrow$ & LPIPS$\downarrow$ & PSNR$\uparrow$ & SSIM$\uparrow$ & LPIPS$\downarrow$ & PSNR$\uparrow$ & SSIM$\uparrow$ & LPIPS$\downarrow$ & T(s)$\downarrow$ & M(GiB)$\downarrow$ & \#GS
        \\
    \midrule
        \multicolumn{18}{l}{\textit{Latent NVS \& Post-Hoc Diffusion}} \\
        T4GS-Diffusion~\cite{kim2026learning} & \cmark & \cmark
        & 17.085 & 0.287 & 0.607
        & 15.925 & 0.352 & 0.501
        & 13.536 & 0.376 & 0.475
        & 16.810 & 0.450 & 0.474
        & 328.98 & 40.14 & 2.0K
        \\
        FL4N-Unposed~\cite{hong2026fl4n} & \cmark & 
        & 22.313 & 0.364 & 0.385
        & \underline{22.782} & 0.632 & \underline{0.189}
        & 19.010 & 0.610 & 0.246
        & 22.532 & 0.611 & 0.255
        & 6.53 & 20.99 & --
        \\
        FL4N-Posed~\cite{hong2026fl4n} & \xmark & 
        & 24.149 & 0.458 & 0.322
        & 22.622 & \underline{0.643} & 0.198
        & 20.387 & 0.681 & 0.207
        & 24.323 & 0.687 & 0.202
        & 5.53 & 15.61 & --
        \\
        NeoVerse-Diffusion~\cite{yang2026neoverse} & \cmark & \xmark
        & 23.284 & 0.443 & 0.348
        & 19.199 & 0.494 & 0.270
        & \underline{24.742} & \underline{0.834} & \underline{0.158}
        & 25.609 & 0.725 & 0.197
        & 13.24 & 51.43 & 6.71M
        \\
        FSM-LVSM~\cite{ma2026fast} & \xmark & 
        & \underline{24.891} & 0.506 & 0.333
        & 21.652 & 0.587 & 0.246
        & 23.438 & 0.781 & 0.189
        & \underline{26.463} & \underline{0.743} & 0.216
        & 1.28 & 5.70 & --
        \\
    \midrule
        \multicolumn{18}{l}{\textit{Direct Gaussian Rasterization}} \\
        T4GS~\cite{kim2026learning} & \cmark & \cmark
        & 20.390 & 0.339 & 0.668
        & 19.490 & 0.433 & 0.516
        & 15.059 & 0.426 & 0.532
        & 18.731 & 0.486 & 0.532
        & 1.46 & 6.16 & 2.0K
        \\
        4DGT~\cite{xu20254dgt} & \xmark & \xmark
        & 14.845 & 0.298 & 0.484
        & 14.135 & 0.285 & 0.582
        & 19.709 & 0.653 & 0.343
        & 19.650 & 0.570 & 0.397
        & \underline{0.75} & \underline{4.18} & 349.5K
        \\
        Lyra~\cite{bahmani2026lyra} & \xmark & \xmark
        & 19.992 & 0.325 & 0.638
        & 16.073 & 0.361 & 0.478
        & 19.443 & 0.642 & 0.354
        & 20.496 & 0.569 & 0.428
        & 55.41 & 14.79 & 2.10M
        \\
        AEON~\cite{zhang2026aeon} & \cmark & \xmark
        & 21.885 & 0.357 & 0.455
        & 19.850 & 0.502 & 0.371
        & 19.586 & 0.666 & 0.294
        & 21.624 & 0.595 & 0.335
        & 4.08 & 15.43 & 1.46M
        \\
        TokenGS~\cite{ren2026tokengs} & \xmark & \cmark
        & 22.622 & 0.428 & 0.604
        & 21.730 & 0.570 & 0.447
        & 19.406 & 0.640 & 0.402
        & 22.359 & 0.642 & 0.435
        & \textbf{0.11} & \textbf{2.49} & 81.9K
        \\
        MoVieS~\cite{lin2026movies} & \xmark & \xmark
        & 21.782 & 0.445 & 0.397
        & 19.118 & 0.535 & 0.292
        & 20.183 & 0.705 & 0.251
        & 22.949 & 0.682 & 0.248
        & 5.56 & 14.28 & 4.97M
        \\
        NoPo4D~\cite{balice2026no} & \cmark & \xmark
        & 23.547 & 0.460 & 0.418
        & 17.842 & 0.498 & 0.363
        & 22.779 & 0.779 & 0.218
        & 23.883 & 0.690 & 0.276
        & 1.41 & 11.65 & 3.70M
        \\
        UFO-4D~\cite{hur2026ufo} & \cmark & \xmark
        & 23.113 & 0.427 & \underline{0.267}
        & 15.780 & 0.399 & 0.338
        & 23.468 & 0.808 & 0.176
        & 24.035 & 0.687 & \underline{0.191}
        & 1.49 & 8.64 & 10.28M
        \\
        StreamSplat~\cite{wu2026streamsplat} & \cmark & \xmark
        & 22.742 & 0.381 & 0.520
        & 14.950 & 0.279 & 0.551
        & 22.349 & 0.733 & 0.236
        & 24.061 & 0.642 & 0.324
        & 2.62 & 8.37 & 2.06M
        \\
        FSM-LRM~\cite{ma2026fast} & \xmark & \xmark
        & 24.278 & 0.506 & 0.490
        & 19.861 & 0.492 & 0.420
        & 22.042 & 0.727 & 0.293
        & 24.402 & 0.679 & 0.352
        & 1.76 & 5.65 & 2.84M
        \\
        NeoVerse~\cite{yang2026neoverse} & \cmark & \xmark
        & 24.528 & \underline{0.563} & 0.294
        & 15.555 & 0.472 & 0.371
        & 23.276 & 0.792 & 0.230
        & 24.476 & 0.724 & 0.241
        & 1.72 & 16.95 & 6.32M
        \\
        \textbf{Ours} & \cmark & \cmark
        & \textbf{27.494} & \textbf{0.748} & \textbf{0.197}
        & \textbf{23.452} & \textbf{0.716} & \textbf{0.171}
        & \textbf{27.304} & \textbf{0.886} & \textbf{0.133}
        & \textbf{30.467} & \textbf{0.863} & \textbf{0.125}
        & 1.84 & 8.02 & 2.58M
        \\
    \bottomrule
    \end{tabular}
    }
    \label{tab:main}
\end{table*}

%% file: figures/broom.tex
\begin{figure*}[t]
    \centering
    \includegraphics[width=0.9\linewidth]{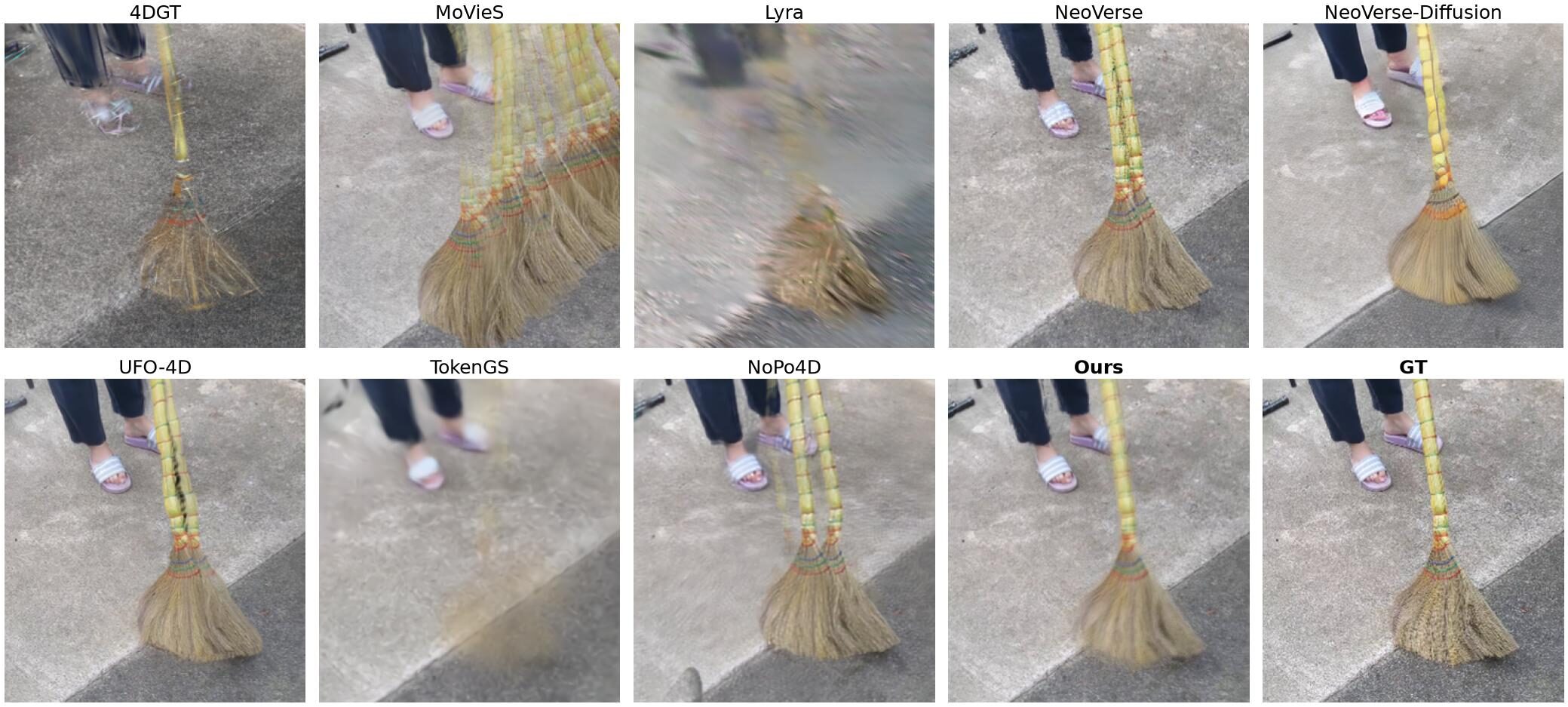}
    \vspace{-3mm}
    \caption{
        Qualitative renderings from various feed-forward dynamic NVS methods on a fast-moving object.
    }
    \label{fig:broom}
\end{figure*}

%% file: figures/highres_quantitative.tex
\begin{figure}[t]
    \centering
    \includegraphics[width=\linewidth]{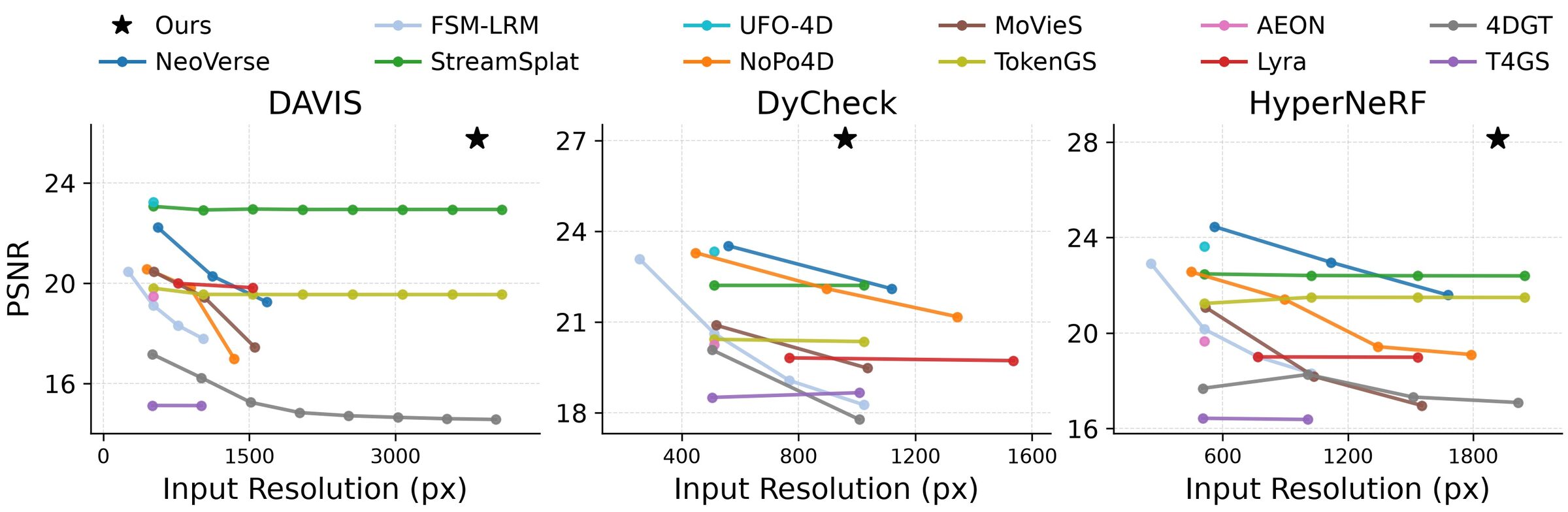}
    \vspace{-6mm}
    \caption{
        Quantitative comparison with varying input resolutions.
    }
    \label{fig:highres_quantitative}
\end{figure}

%% file: tables/static.tex
\begin{table}[t]
    \caption{Quantitative evaluation on static NVS.}
    \vspace{-3mm}
    \centering
    \label{tab:static}
    \resizebox{\linewidth}{!}{
    \begin{tabular}{l | *{9}{c}}
    \toprule
        & \multicolumn{3}{c}{ACID~\cite{liu2021infinite}} & \multicolumn{3}{c}{RE10K~\cite{zhou2018stereo}} & \multicolumn{3}{c}{DTU~\cite{jensen2014large}} \\
        \cmidrule(lr){2-4} \cmidrule(lr){5-7} \cmidrule(lr){8-10}
        Method & PSNR$\uparrow$ & SSIM$\uparrow$ & LPIPS$\downarrow$ & PSNR$\uparrow$ & SSIM$\uparrow$ & LPIPS$\downarrow$ & PSNR$\uparrow$ & SSIM$\uparrow$ & LPIPS$\downarrow$ \\
    \midrule
        \multicolumn{10}{l}{\textit{Feed-Forward 3D Gaussian Splatting (FF3DGS)}} \\
        WorldMirror~\cite{liu2025worldmirror} & 26.877 & 0.819 & 0.203 & 25.848 & 0.868 & 0.173 & 20.012 & 0.671 & 0.419 \\
        MVSplat~\cite{chen2024mvsplat} & 29.987 & 0.895 & 0.134 & 29.066 & 0.917 & 0.121 & 15.815 & 0.539 & 0.500 \\
        AnySplat~\cite{jiang2025anysplat} & 28.060 & 0.848 & 0.174 & 26.546 & 0.879 & 0.155 & 20.704 & 0.679 & 0.361 \\
        pixelSplat~\cite{charatan2024pixelsplat} & 30.940 & 0.907 & 0.119 & 29.737 & 0.922 & 0.110 & 19.342 & 0.620 & 0.481 \\
        DepthSplat~\cite{xu2025depthsplat} & \underline{33.219} & \underline{0.941} & 0.081 & \underline{32.422} & \underline{0.954} & 0.079 & 21.667 & 0.755 & \underline{0.335} \\
        TokenGS-3D~\cite{ren2026tokengs} & 31.312 & 0.898 & 0.188 & 31.876 & 0.936 & 0.130 & \underline{25.376} & \underline{0.799} & 0.404 \\
    \midrule
        \multicolumn{10}{l}{\textit{Feed-Forward 4D Gaussian Splatting (FF4DGS)}} \\
        4DGT~\cite{xu20254dgt} & 15.507 & 0.469 & 0.488 & 14.883 & 0.567 & 0.394 & 14.814 & 0.524 & 0.602 \\
        MoVieS~\cite{lin2026movies} & 25.362 & 0.811 & 0.181 & 23.385 & 0.801 & 0.197 & 14.484 & 0.471 & 0.530 \\
        NoPo4D~\cite{balice2026no} & 27.856 & 0.832 & 0.173 & 27.039 & 0.878 & 0.149 & 16.046 & 0.546 & 0.516 \\
        NeoVerse~\cite{yang2026neoverse} & 28.076 & 0.868 & 0.138 & 28.754 & 0.905 & 0.128 & 18.330 & 0.568 & 0.439 \\
        FSM-LRM~\cite{ma2026fast} & 28.701 & 0.828 & 0.233 & 27.642 & 0.866 & 0.188 & 19.651 & 0.630 & 0.533 \\
        UFO-4D~\cite{hur2026ufo} & 31.077 & 0.914 & \underline{0.068} & 29.067 & 0.917 & \underline{0.078} & 17.824 & 0.571 & 0.398 \\
        StreamSplat~\cite{wu2026streamsplat} & 31.682 & 0.907 & 0.118 & 32.234 & 0.938 & 0.091 & 19.053 & 0.626 & 0.460 \\
        \textbf{Ours} & \textbf{35.534} & \textbf{0.963} & \textbf{0.058} & \textbf{35.106} & \textbf{0.966} & \textbf{0.061} & \textbf{25.685} & \textbf{0.821} & \textbf{0.274} \\
    \bottomrule
    \end{tabular}
    }
\end{table}

%% file: figures/highres_qualitative.tex
\begin{figure*}[t]
    \centering
    \includegraphics[width=\linewidth]{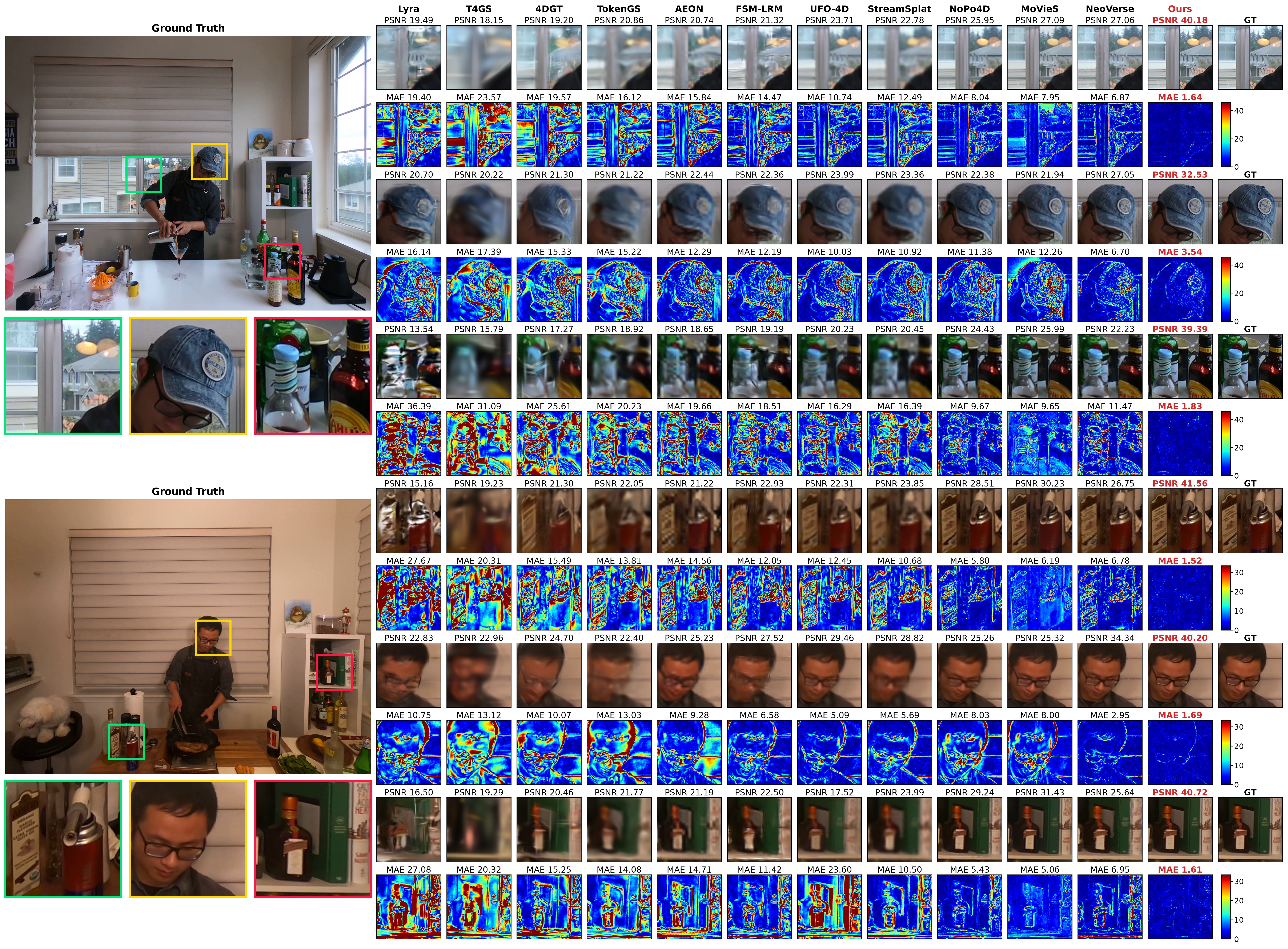}
    \vspace{-8mm}
    \caption{
        Qualitative comparison of FF4DGS methods, showing cropped renderings and their error maps.
        Zoom in to inspect the details.
    }
    \label{fig:highres_qualitative}
\end{figure*}

%% file: tables/perscene.tex
\begin{table}[t]
    \caption{Quantitative comparison against per-scene optimization methods on all scenes of NVIDIA. \textbf{TTO}: test-time optimization.}
    \vspace{-3mm}
    \centering
    \label{tab:perscene}
    \setlength{\tabcolsep}{0.85\tabcolsep}
    \resizebox{\columnwidth}{!}{
    \begin{tabular}{l | cccc}
    \toprule
        Method & PSNR$\uparrow$ & SSIM$\uparrow$ & LPIPS$\downarrow$ & Time (s)$\downarrow$ \\
    \midrule
        Deformable 3DGS~\cite{yang2024deformable} & 23.17 & 0.721 & 0.194 & 1322 \\
        4DGS~\cite{wu20244d} & 23.32 & 0.756 & 0.204 & 736 \\
        MoDec-GS~\cite{kwak2025modec} & 24.15 & 0.797 & 0.175 & 4081 \\
        HiMoR~\cite{liang2025himor} & 24.55 & 0.853 & 0.132 & 1515 \\
        Shape of Motion~\cite{wang2025shape} & 24.67 & 0.853 & 0.129 & 717 \\
        SE3BSplineGS~\cite{zhang2026learning} & 25.51 & 0.856 & 0.128 & 3206 \\
        WorldTree~\cite{wang2026worldtree} & 25.53 & 0.859 & 0.113 & 800 \\
        MoSca~\cite{lei2025mosca} & 25.65 & 0.858 & 0.115 & 1520 \\
        RiGS~\cite{wu2026rigs} & 25.67 & 0.858 & 0.123 & 2120 \\
    \midrule
        \textbf{Ours} & 23.45 & 0.716 & 0.171 & \textbf{0.48} \\
        \textbf{Ours + TTO 1K iters} & \underline{27.36} & \underline{0.879} & \textbf{0.090} & \underline{22} \\
        \textbf{Ours + TTO 2K iters} & \textbf{27.69} & \textbf{0.881} & \textbf{0.090} & 40 \\
    \bottomrule
    \end{tabular}
    }
\end{table}

%% file: figures/long.tex
\begin{figure}[t]
    \centering
    \includegraphics[width=\linewidth]{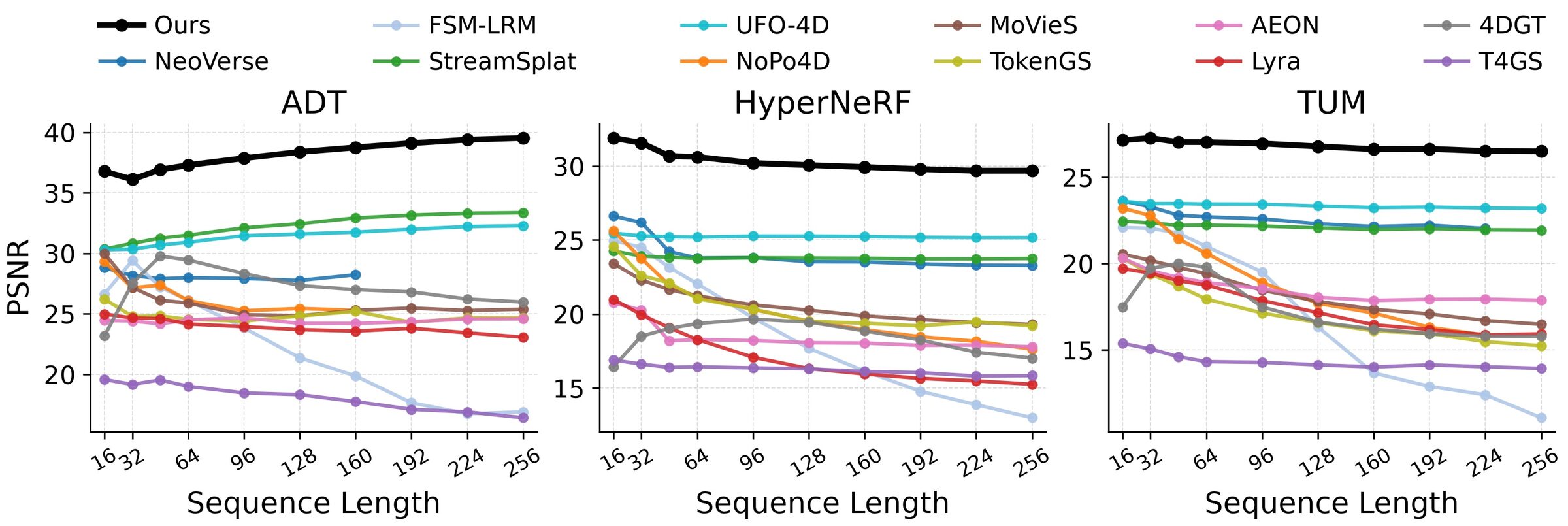}
    \vspace{-6mm}
    \caption{
        Quantitative comparison with varying sequence lengths.
    }
    \label{fig:long}
\end{figure}

%% file: tables/deduplication.tex
\begin{table}[t]
    \caption{Ablation on spatiotemporal query deduplication.}
    \vspace{-3mm}
    \centering
    \label{tab:deduplication}
    \resizebox{\columnwidth}{!}{
    \begin{tabular}{l | ccc | cc}
    \toprule
        Configuration & PSNR$\uparrow$ & SSIM$\uparrow$ & LPIPS$\downarrow$ & T(s)$\downarrow$ & M(GiB)$\downarrow$ \\
    \midrule
        Dense Gaussians & 29.005 & 0.843 & 0.156 & 345.63 & 18.45 \\
        + Spatial (Rendering Dedup) & 29.426 & 0.850 & 0.144 & 154.62 & 11.18 \\
        + Spatial (Block Queries) & 30.052 & 0.859 & 0.127 & 10.54 & 15.17 \\
        + Spatial (Both) & 30.144 & 0.860 & 0.128 & 9.33 & 10.34 \\
        + Temporal & 30.277 & 0.862 & \textbf{0.125} & 14.85 & 17.15 \\
        + Spatial + Temporal & \textbf{30.467} & \textbf{0.863} & \textbf{0.125} & \textbf{1.84} & \textbf{8.02} \\
    \bottomrule
    \end{tabular}%
    }
\end{table}

%% file: figures/frequency.tex
\begin{figure}[t]
    \centering
    \includegraphics[width=\linewidth]{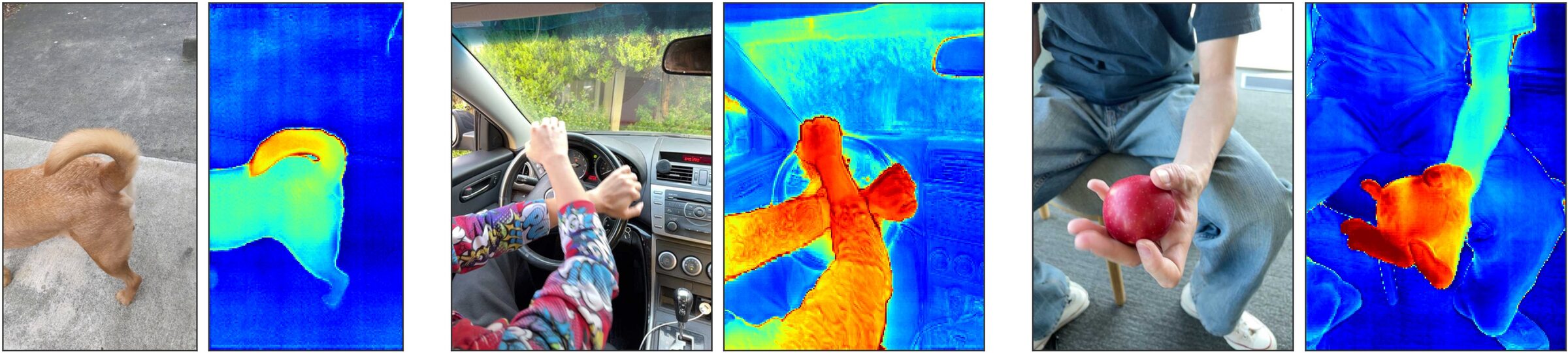}
    \vspace{-6mm}
    \caption{
        Three example images and their predicted sampling frequency maps.
        The predictor estimates the sampling frequency needed to represent each Gaussian trajectory.
    }
    \label{fig:frequency}
\end{figure}

%% file: figures/lifespan.tex
\begin{figure}[t]
    \centering
    \includegraphics[width=\linewidth]{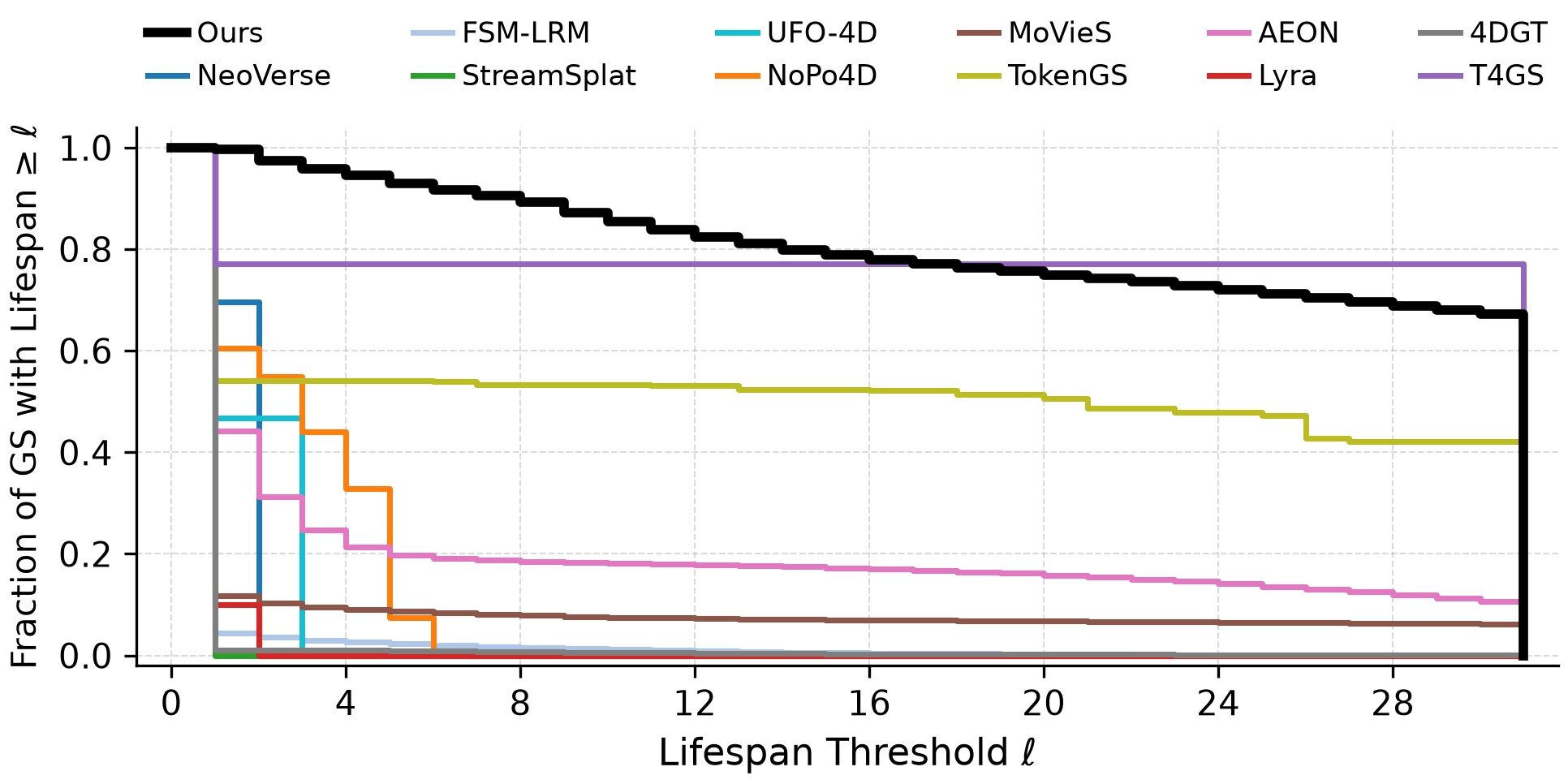}
    \vspace{-7mm}
    \caption{
        Survival function curves of Gaussian lifespan (time with opacity $> 0.5$) across FF4DGS methods on $32$-frame benchmarks, showing the fraction of Gaussians active for at least $\ell$ frames.
    }
    \label{fig:lifespan}
\end{figure}

%% file: figures/objects.tex
\begin{figure}[t]
    \centering
    \includegraphics[width=\linewidth]{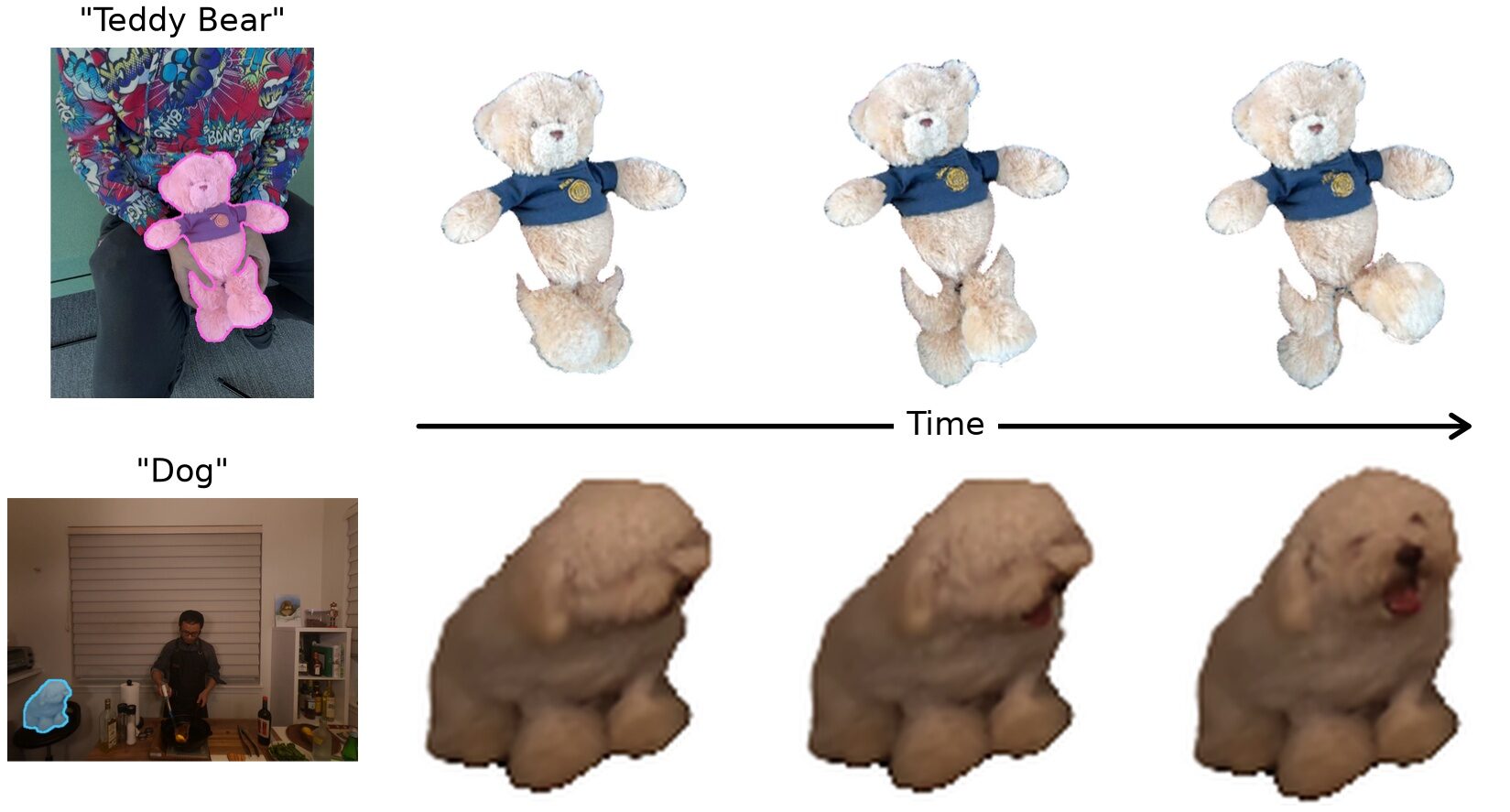}
    \vspace{-7mm}
    \caption{
        Object-centric reconstruction from language prompts.
    }
    \label{fig:objects}
\end{figure}

%% file: sections/supp.tex
\appendix

\maketitlesupplementary

\input{figures/architecture}

\section{Method Details}

\subsection{Model Architecture}
\label{sec:architecture}

\Cref{fig:architecture} illustrates the overall model architecture with three components: D4RT backbone, Gaussian decoder, and motion frequency predictor.
The D4RT backbone, consisting of a video encoder and a point decoder, is kept frozen.

\paragraphtitle{Video encoding.}
The video encoder $\E$ maps the input video into a global scene representation.
A monocular video $V \in \R^{T \times 3 \times H \times W}$ of $T$ frames is first resized to a resolution of $256 \times 256$ and then projected into patch tokens.
These patch tokens are concatenated with an aspect ratio token (linearly projected from the original aspect ratio $\frac{W}{H}$) and register tokens, and summed with positional embeddings.
The resulting tokens are then processed by $20$ encoder blocks, with alternating frame-wise and global self-attention layers, to yield the global scene representation $\E(V) \in \R^{T \times N \times d}$.

\paragraphtitle{Query formulation.}
Each query is defined as $\boldsymbol{q} = (u, v, \tsrc, \ttgt, \tcam)$, where $(u, v) \in [0, 1]^2$ denotes a continuous 2D coordinate in the source image and $\tsrc, \ttgt, \tcam \in [T]$ denote the discrete source, target, and camera frame indices, respectively.
The Fourier feature embedding of $(u, v)$ is first extracted and passed through a linear projection, while a $9 \times 9$ local RGB patch centered at $(u, v)$ in frame $\tsrc$ is projected into another embedding to provide local appearance details.
To encode the discrete timestamps $(\tsrc, \ttgt, \tcam)$, the global scene representation tokens in $\E(V)$ are first averaged per frame to obtain $\overline{\E}(V) \in \R^{T \times d}$.
A learnable $d$-dimensional offset is then added to each token in $\overline{\E}(V)$, which is passed to three separate linear layers to produce source, target, and camera frame embedding tables.
The corresponding timestamp embeddings are then retrieved from these tables with indices $\tsrc$, $\ttgt$, and $\tcam$.
Finally, the coordinate embedding, local patch embedding, and three timestamp embeddings are summed and fed into a query MLP to produce the final query token.
Unlike the fixed-frame setup in the initial version of~\cite{zhang2026efficiently}, we adopt this subsequent variable-frame D4RT released by the authors, accommodating arbitrary input sequence lengths.

\paragraphtitle{Point decoding.}
The global scene representation $\E(V)$ is linearly projected into key and value tokens, which are passed together with the query token into an $8$-layer cross-attention point decoder $\Dp$.
The resulting query feature is then linearly projected to $\boldsymbol{x} \in \R^3$, representing the 3D location of the queried coordinate $(u, v)$ from source frame $\tsrc$ at target time $\ttgt$ in the camera coordinate of frame $\tcam$.
The query subscripts on the outputs are omitted for simplicity.

\paragraphtitle{Camera estimation.}
From the decoded 3D points, both the camera intrinsics $K_t \in \R^{3 \times 3}$ and extrinsics $P_t \in \SE(3)$ can be derived for all $t \in [T]$.
Assuming a centered principal point $(0.5, 0.5)$ in normalized image coordinates, the focal lengths of frame $t$ are computed as $f_x = \frac{z(u - 0.5)}{x}$ and $f_y = \frac{z(v - 0.5)}{y}$, where $\boldsymbol{x} = (x, y, z)$ is the predicted point for a query $(u, v, t, t, t)$.
The queries are sampled on a uniform $13 \times 13$ grid in each frame (clamped slightly away from $0.5$ to avoid division by zero), and the median estimates of $f_x$ and $f_y$ across the grid are used to form $K_t$ at each frame $t$.
To estimate the camera-to-world pose $P_t$ relative to the first frame, the same grid is queried for frame $0$ in every camera coordinate frame $t > 0$, \ie, with $(u, v, 0, 0, t)$, obtaining 3D points and their predicted confidences.
With the $70\%$ most confident points per frame $t > 0$, each frame's points are aligned to the first frame's reference points via rigid Procrustes alignment to obtain $P_t$.

\paragraphtitle{Gaussian decoding.}
The Gaussian decoder $\Dg$ is a lightweight module with two cross-attention blocks that takes the query, key, and value tokens to predict the Gaussian attributes: mean offset $\Delta\boldsymbol{x} \in \R^3$, scale factor $\Delta\boldsymbol{s} \in \R^3_{+}$, local rotation unit quaternion $\tilde{\boldsymbol{r}} \in \S^3$, opacity $\alpha \in [0, 1]$, and color offset $\Delta\boldsymbol{c} \in [-1, 1]^3$.
Combining these predictions with the D4RT-predicted 3D point $\boldsymbol{x}$, the base block color $\boldsymbol{c}_0$ (the average pixel color within the leaf block from which the query is spawned), and the base scale $s_0$ (derived from the block size and the predicted depth $z$ of the point) yields the local Gaussian mean $\tilde{\boldsymbol{\mu}} = \boldsymbol{x} + \Delta\boldsymbol{x}$, scale $\boldsymbol{s} = s_0 \cdot \Delta\boldsymbol{s}$, and color $\boldsymbol{c} = \text{Clip}(\boldsymbol{c}_0 + \Delta\boldsymbol{c}; 0, 1)$.
Unlike other feed-forward 4D reconstruction models that decode dense points from all pixels at all timestamps simultaneously, D4RT's unique query mechanism allows us to probe the Gaussian splatting status of any source-frame block at any selected target timestamp, enabling scene-adaptive, non-redundant, and non-pixel-aligned Gaussian decoding.

\paragraphtitle{Gaussian coordinate unification.}
Setting $\tcam = \tsrc$, the decoded Gaussian attributes are expressed in each primitive's own source camera coordinate frame.
To jointly render Gaussians spawned across different source frames, we transform every Gaussian's local mean $\tilde{\boldsymbol{\mu}}$ and rotation $\tilde{\boldsymbol{r}}$ into the shared reference coordinate system, \ie, the first frame's camera coordinate, using the estimated camera-to-world poses $P_{\tsrc}$, allowing all Gaussians to be rendered together from any target pose.
We thus define $(\boldsymbol{\mu}, \boldsymbol{s}, \boldsymbol{r}, \alpha, \boldsymbol{c})$ as the Gaussian in the reference coordinate, where $\boldsymbol{\mu} \in \R^3$ and $\boldsymbol{r} \in \S^3$ denote the transformed mean and rotation.
An alternative is to set $\tcam = 0$ directly for all queries; however, we empirically observe that this yields inferior performance compared to predicting attributes in each source frame's local coordinate system and unifying them afterward via the estimated poses, as estimating points in the local camera frame is inherently easier than predicting points directly in another camera's coordinate system.

\paragraphtitle{Motion frequency prediction.}
The motion frequency predictor is a two-layer MLP attached to the point decoder, taking the final decoder feature of each query with $\ttgt = \tsrc$ to predict the sampling frequency $\hat{f}$ needed to approximate this trajectory.
More details are provided in~\cref{sec:frequency}.

\subsection{Gaussian Interpolation}
\label{sec:interpolation}

We now subscript each Gaussian attribute with the target time, writing $\G_{\ttgt} = (\boldsymbol{\mu}_{\ttgt}, \boldsymbol{s}_{\ttgt}, \boldsymbol{r}_{\ttgt}, \alpha_{\ttgt}, \boldsymbol{c}_{\ttgt})$ to denote the parameters of a 3D Gaussian at time $\ttgt$.
We also extend the range of $\ttgt$ from the discrete set $[T]$ to the interval $[0, T-1]$.

Since Gaussians are decoded only at discrete context timestamps $\ttgt \in [T]$, before interpolation, only a discrete set of 3D Gaussians is available as $\{\G_{\ttgt}\}_{\ttgt \in [T]}$.
Therefore, temporal interpolation is required to obtain Gaussians at arbitrary continuous target time $\ttgt \in [0, T-1]$.
We apply different interpolation schemes for different Gaussian attributes.
For any non-integer time $\ttgt \in [0, T-1] \setminus [T]$, let $k = \lfloor \ttgt \rfloor$ and $t = \ttgt - k \in (0, 1)$.

The Gaussian mean $\boldsymbol{\mu}_{\ttgt}$ at the non-integer time $\ttgt$ is interpolated via a Catmull-Rom spline as
{
\setlength{\arraycolsep}{2pt}
\begin{align}
    \label{eq:interp_spline}
    \boldsymbol{\mu}_{\ttgt}
    &= \mathcal{I}_\text{spline}(
        \boldsymbol{\mu}_{k-1},
        \boldsymbol{\mu}_{k},
        \boldsymbol{\mu}_{k+1},
        \boldsymbol{\mu}_{k+2};
        \ttgt
    ) \nonumber
    \\
    &= \frac{1}{2}
    \begin{bmatrix}
        1 & t & t^2 & t^3
    \end{bmatrix}
    \begin{bmatrix}
         0 &  2 &  0 &  0 \\
        -1 &  0 &  1 &  0 \\
         2 & -5 &  4 & -1 \\
        -1 &  3 & -3 &  1
    \end{bmatrix}
    \begin{bmatrix}
        \boldsymbol{\mu}_{k-1} \\
        \boldsymbol{\mu}_k \\
        \boldsymbol{\mu}_{k+1} \\
        \boldsymbol{\mu}_{k+2}
    \end{bmatrix},
\end{align}%
}%
with $\boldsymbol{\mu}_{-1} = 2 \boldsymbol{\mu}_{0} - \boldsymbol{\mu}_1$ and $\boldsymbol{\mu}_{T} = 2 \boldsymbol{\mu}_{T-1} - \boldsymbol{\mu}_{T-2}$ being the phantom points.
Different from piecewise linear functions that introduce velocity discontinuities at integer timestamps, Catmull-Rom splines produce $C^1$-continuous trajectories, maintaining continuous velocity everywhere while traversing every predicted position at integer timestamps.

For rotation $\boldsymbol{r}_{\ttgt} \in \mathbb{S}^3$ and each remaining Gaussian attribute $\boldsymbol{v}_{\ttgt} \in \{\boldsymbol{s}_{\ttgt}, \alpha_{\ttgt}, \boldsymbol{c}_{\ttgt}\}$ at non-integer time $\ttgt$, their values are interpolated via spherical linear interpolation (slerp) and linear interpolation (lerp) respectively as
\begin{align}
    \label{eq:interp_slerp}
    \boldsymbol{r}_{\ttgt}
    &= \mathcal{I}_\text{slerp}(\boldsymbol{r}_k, \boldsymbol{r}_{k+1}; \ttgt)
    = \boldsymbol{r}_k (\boldsymbol{r}_k^{-1} \boldsymbol{r}'_{k+1})^t,
    \\
    \label{eq:interp_lerp}
    \boldsymbol{v}_{\ttgt}
    &= \mathcal{I}_\text{lerp}(\boldsymbol{v}_k, \boldsymbol{v}_{k+1}; \ttgt)
    = (1 - t)\boldsymbol{v}_k + t\boldsymbol{v}_{k+1},
\end{align}
where $\boldsymbol{r}'_{k+1} = \pm \boldsymbol{r}_{k+1}$ is potentially sign-flipped to the same hemisphere as $\boldsymbol{r}_k$ with $\langle \boldsymbol{r}_k, \boldsymbol{r}'_{k+1} \rangle \ge 0$, ensuring shortest-path interpolation.

Evaluating $\G_{\ttgt}$ at arbitrary $\ttgt \in [0, T-1]$ defines a continuous 4D Gaussian trajectory $\{\G_{\ttgt}\}_{\ttgt \in [0, T-1]}$ over the time interval $[0, T-1]$ covered by the input context frames.

\paragraphtitle{Generalized interpolation for irregular timestamps.}
The formulations in~\cref{eq:interp_spline,eq:interp_slerp,eq:interp_lerp} assume unit-spaced knots, \ie, a decoded Gaussian state at every integer timestamp.
Generally, due to either irregularly sampled videos or uneven intervals produced by temporal deduplication near clip boundaries, we consider $K$ decoded Gaussians $\{\G_{t_k}\}_{k \in [K]}$ at arbitrary strictly increasing physical timestamps $t_0 < t_1 < \dots < t_{K-1}$, where $t_k \in \R$ for $k \in [K]$.
For each $k \in [K-1]$, let $h_k = t_{k+1} - t_k$ denote the interval length; for any $\ttgt \in (t_k, t_{k+1})$, let $t = \frac{\ttgt - t_k}{h_k} \in (0, 1)$.

For irregularly spaced knots, the timestamps $\{t_k\}$ must be known, \eg, from the capture timestamps of the input video or the knot indices selected by the motion probe, as inferring continuous motion without known timestamps is an inherently ambiguous and ill-posed problem.
The network itself operates only on discrete frame indices and never consumes timestamps; the timestamps are used only for Gaussian interpolation at any real-valued target time.

As slerp and lerp depend only on the two endpoints of an interval $(t_k, t_{k+1})$, \cref{eq:interp_slerp,eq:interp_lerp} generalize to
\begin{align}
    \boldsymbol{r}_{\ttgt}
    &= \boldsymbol{r}_{t_k} \bigl(\boldsymbol{r}_{t_k}^{-1} \boldsymbol{r}'_{t_{k+1}}\bigr)^{t},
    \\
    \boldsymbol{v}_{\ttgt}
    &= (1 - t)\boldsymbol{v}_{t_k} + t\boldsymbol{v}_{t_{k+1}}.
\end{align}

For the Gaussian mean, we generalize~\cref{eq:interp_spline} using a cubic Hermite spline as
\begin{align}
    \boldsymbol{\mu}_{\ttgt}
    = &h_{00}(t) \boldsymbol{\mu}_{t_k}
    + h_{10}(t) h_k \boldsymbol{m}_k
    \nonumber
    \\
    + &h_{01}(t) \boldsymbol{\mu}_{t_{k+1}}
    + h_{11}(t) h_k \boldsymbol{m}_{k+1},
\end{align}
where
$h_{00}(t) = 2t^3 - 3t^2 + 1$,
$h_{10}(t) = t^3 - 2t^2 + t$,
$h_{01}(t) = -2t^3 + 3t^2$,
and $h_{11}(t) = t^3 - t^2$
are Hermite basis functions, and $\boldsymbol{m}_k$ is the velocity at knot $\boldsymbol{\mu}_{t_k}$.
We estimate $\boldsymbol{m}_k$ by the finite-difference formulation as
\begin{equation}
    \boldsymbol{m}_k = \frac{1}{2}\left(
        \frac{\boldsymbol{\mu}_{t_{k+1}} - \boldsymbol{\mu}_{t_k}}{h_k}
        + \frac{\boldsymbol{\mu}_{t_k} - \boldsymbol{\mu}_{t_{k-1}}}{h_{k-1}}
    \right).
\end{equation}
We set auxiliary boundary timestamps to $t_{-1} = 2t_0 - t_1$ and $t_K = 2t_{K-1} - t_{K-2}$, with phantom points $\boldsymbol{\mu}_{t_{-1}} = 2 \boldsymbol{\mu}_{t_0} - \boldsymbol{\mu}_{t_1}$ and $\boldsymbol{\mu}_{t_K} = 2 \boldsymbol{\mu}_{t_{K-1}} - \boldsymbol{\mu}_{t_{K-2}}$.
This generalized cubic Hermite spline is continuously differentiable everywhere, which reduces to~\cref{eq:interp_spline} when $h_k = 1$ for all $k \in [K-1]$.

Evaluating $\G_{\ttgt}$ at arbitrary $\ttgt \in [t_0, t_{K-1}]$ defines a continuous 4D Gaussian trajectory $\{\G_{\ttgt}\}_{\ttgt \in [t_0, t_{K-1}]}$ over the time interval $[t_0, t_{K-1}]$ covered by the input context frames.

\input{algorithms/spawn}

\subsection{Temporal Sampling Frequency}
\label{sec:frequency}

The sampling frequency $f$ in our context represents the number of knots per frame needed to accurately approximate a trajectory via spline interpolation.
For instance, $f = 1$ means a knot is needed at every frame, whereas $f = 0.5$ means a knot every $2$ frames suffices.
In general, for $f > 0$, the ideal continuous stride is $\frac{1}{f}$.

For a video clip and a selected coordinate from a source frame, we always decode its Gaussian at its own source time $\tsrc$.
Apart from that knot, the remaining samples needed depend on the complexity of the trajectory.
A static point does not move in space across time and therefore requires only that single knot, corresponding to $f = 0$.
In practice, for a video of $T$ frames, any predicted frequency $\hat{f} < \frac{1}{T - 1}$, corresponding to a stride exceeding the clip span $T - 1$, implies that no second knot is needed within the clip beyond the one sampled at source time.
In this case, we write the trajectory's target sampling knot set as $\T = \{\tsrc\}$.

For dynamic points with $\hat{f} \geq \frac{1}{T - 1}$, we quantize the sampling stride to a positive integer $S = \max (1, \lfloor \frac{1}{\hat{f}} \rfloor)$.
In this case, the target timestamps to sample are then determined as $\T = \{\tsrc + m S \in [T] \mid m \in \mathbb{Z} \} \cup \{0, T - 1\}$, \ie, timestamps spaced by multiples of $S$ from the source frame together with the first and last frames to avoid temporal extrapolation.
Accordingly, when we spawn a Gaussian trajectory, we first query its source-time state via $\boldsymbol{q} = (u, v, \tsrc, \tsrc, \tsrc)$; the motion frequency predictor $\Df$ predicts its frequency $\hat{f}$, from which the set of all target timestamps to sample is derived.
\Cref{alg:spawn} details this process.

\input{algorithms/partition}

\paragraphtitle{Motion frequency predictor.}
We implement the motion frequency predictor $\Df$ as a two-layer MLP attached to the point decoder, taking the final decoder feature at $\ttgt = \tsrc$ to predict the sampling frequency $\hat{f}$ for that trajectory.
We train $\Df$ on frozen D4RT predictions in a self-supervised manner without ground-truth point tracks.
For each sampled pixel $(u, v)$ at source time $\tsrc$ in a training video, we first densely decode its 3D points $\{\boldsymbol{x}_t\}_{t \in [T]}$ across all timestamps with D4RT.
Given a candidate knot subset $\T \subset [T]$, let $\hat{\boldsymbol{x}}_t$ denote the point at frame $t$ reconstructed via spline interpolation over $\T$ (with $\hat{\boldsymbol{x}}_t = \boldsymbol{x}_{\tsrc}$ when $|\T| = 1$).
We regard $\T$ as sufficient to approximate the trajectory if its maximum depth-normalized reconstruction error satisfies $\max_{t \in [T]} \frac{\|\hat{\boldsymbol{x}}_t - \boldsymbol{x}_t\|}{z_{\tsrc}} \leq 0.01$, ensuring that the approximated trajectory never deviates from the original one by more than $1\%$ of the source point depth $z_{\tsrc}$ at any knot of $[T]$.
For each point, the target sampling frequency $f$ is selected as the minimum frequency whose induced knot subset $\T$ satisfies this criterion, and is then used to supervise $\Df$.

\subsection{Algorithm Details}
\label{sec:algorithm}

\paragraphtitle{Trajectory spawning.}
\Cref{alg:spawn} details the trajectory spawning procedure used in Algorithm~1.
Given unvisited pixels $\U_{\tsrc}$ at source frame $\tsrc$, it partitions the source image $I_{\tsrc}$ into quadtree leaf blocks $\B$ covering $\U_{\tsrc}$.
For each leaf block $\beta \in \B$ with center $(u, v)$, a query $\boldsymbol{q} = (u, v, \tsrc, \tsrc, \tsrc)$ decodes the source-time Gaussian $\G_{\tsrc}$ and its predicted motion frequency $\hat{f}$.
If $\hat{f} < \frac{1}{T - 1}$, the trajectory is treated as static and assigned $\T = \{\tsrc\}$; otherwise, we derive the temporal sampling stride $S$ from the predicted frequency, form the target timestamp set $\T = \{\tsrc + mS \in [T] \mid m \in \mathbb{Z}\} \cup \{0, T - 1\}$, and query $\boldsymbol{q} = (u, v, \tsrc, \ttgt, \tsrc)$ for each $\ttgt \in \T \setminus \{\tsrc\}$ to decode the dynamic trajectory $\{\G_t\}_{t \in \T}$.

\paragraphtitle{Block partitioning.}
\Cref{alg:partition} outlines the block partitioning process.
Starting from an initial grid of $B \times B$ blocks over $I_{\tsrc}$, any block disjoint from $\U_{\tsrc}$ is skipped since it is fully visited, while single-pixel blocks are accepted as leaf blocks since they cannot be further subdivided.
For larger blocks, we first evaluate the block's pixel color variance directly using $I_{\tsrc}$; if it reaches the threshold, the block is immediately subdivided into four sub-blocks without invoking point decoding.
Only when a block passes the color check do we perform the depth check, using the depth variance across neighboring blocks as a lightweight proxy for depth discontinuities and subdividing the block if it reaches the threshold.
Blocks that pass both checks are retained as leaf blocks.
In practice, most geometric boundaries already exhibit appearance variations caught by the color check, so the depth check mainly serves as a conservative fallback for textureless boundary regions.

\subsection{Model Training and Hyperparameters}
\label{sec:training}

\paragraphtitle{Frame sampling.}
Both training stages (for the motion probe and the Gaussian head) draw frames from unlabeled monocular videos using the same sampling scheme.
For each clip, we sample integer strides from $S \in \{2, \dots, 8\}$: with $50\%$ probability we apply a uniform stride across the clip, and with $50\%$ probability we sample a varying stride between each pair of consecutive frames.
The frame indices of the sampled context and target frames serve as their timestamps for Gaussian interpolation, assuming a constant frame rate in the source video.

\paragraphtitle{Motion probe.}
We train the motion frequency predictor $\Df$ on video clips of varying lengths $T \in \{8, \dots, 32\}$, supervised by the target frequencies $f$ from~\cref{sec:frequency}.
Training on mixed uniform and varying strides teaches $\Df$ to allocate denser knots whenever the sampled motion becomes irregular, so that, once frozen, it does not under-allocate knots for the Gaussian decoder in the second stage.
We optimize $\Df$ with an $\ell_2$ regression loss for $1{,}000$ iterations with a batch size of $16{,}384$ queried points on a single GPU, using AdamW optimizer with a learning rate of $10^{-3}$.

\paragraphtitle{Gaussian head.}
With the motion probe $\Df$ frozen, we train the Gaussian decoder on $16$-frame context clips, randomly drawing $8$ interleaved target frames between consecutive context frames, together with $3$ context frames, for photometric supervision.
To enable training on unposed videos, we adopt the two-pass pose-alignment strategy in~\cref{sec:protocols}, estimating context poses from D4RT and deriving target poses via a second pass followed by pose alignment.
We set $\lambda_\text{SSIM} = 0.2$ and $\lambda_\text{LPIPS} = 0.8$ in the rendering objective and train the Gaussian head for $1{,}000$ iterations using AdamW with a learning rate of $10^{-4}$ and gradient norm clipping at $1.0$ across $8$ GPUs, with a batch size of one video per GPU.

\paragraphtitle{Hyperparameters.}
We set the rendering error threshold to $\delta_r = 0.01$ and the opacity accumulation threshold to $\delta_\alpha = 0.95$, and configure quadtree block partitioning with initial block size $B = 8$, color threshold $\tau_c = 10^{-5}$, and depth threshold $\tau_z = 0.3$.
Sensitivity analyses of these hyperparameters are provided in~\cref{sec:sensitivity}.

\input{tables/datasets}

\section{Datasets and Evaluation Protocols}

\subsection{Datasets}

We provide the training data statistics and sampling ratios in~\cref{tab:datasets_train}.
For the $8$ main evaluation datasets used in Tab.~1, we provide the details as follows.

\paragraphtitle{ADT}~\cite{pan2023aria}.
We test on the undistorted images from $4$ selected sequences following~\cite{xu20254dgt}:
\begin{itemize}
  \item \seq{Apartment_release_meal_skeleton_seq135_M1292}
  \item \seq{Apartment_release_multiuser_cook_seq141_M1292}
  \item \seq{Apartment_release_multiskeleton_party_seq114_M1292}
  \item \seq{Apartment_release_work_skeleton_seq137_M1292}
\end{itemize}

\paragraphtitle{DAVIS}~\cite{pont20172017}.
We include all the $30$ validation sequences of DAVIS 2017 dataset~\cite{pont20172017} for evaluation.

\paragraphtitle{DyCheck}~\cite{gao2022monocular}.
We use images from the first camera, and test on $7$ sequences including \seq{apple}, \seq{block}, \seq{paper-windmill}, \seq{space-out}, \seq{spin}, \seq{teddy}, and \seq{wheel} following~\cite{wu2026streamsplat}.

\paragraphtitle{HyperNeRF}~\cite{park2021hypernerf}.
We use all its $17$ sequences for testing.

\paragraphtitle{N3DVS}~\cite{li2022neural}.
We adopt the first camera of all its $6$ scenes.

\paragraphtitle{Nerfies}~\cite{park2021nerfies}.
We test on the \texttt{left1} videos of all the $4$ sequences of its released validation rig dataset.

\paragraphtitle{NVIDIA}~\cite{yoon2020novel}.
We test on $9$ scenes including \seq{Balloon1}, \seq{Balloon2}, \seq{DynamicFace}, \seq{Jumping}, \seq{Playground}, \seq{Skating}, \seq{Teadybear}, \seq{Truck}, and \seq{Umbrella}.

\paragraphtitle{TUM}~\cite{sturm2012benchmark}.
The $8$ undistorted \texttt{freiburg3} sequences of the Dynamic Objects category are included for evaluation.

For the additional static-scene and autonomous-driving evaluations, we use another $8$ datasets in the following way.

\paragraphtitle{ACID/RE10K.}
We randomly sample $50$ scenes from the test split of each dataset for evaluation.

\paragraphtitle{DTU.}
We evaluate on the $15$ test scans from~\cite{yariv2020multiview}.

\paragraphtitle{Waymo/nuScenes/Argoverse 2.}
We evaluate on $15$ validation sequences from each dataset using the front camera.

\paragraphtitle{KITTI.}
We use $8$ validation drives with sufficient length.

\paragraphtitle{KITTI-360.}
We randomly sample $10$ non-overlapping sequences across the dataset from the left perspective camera.

\input{tables/deformation}
\input{tables/deviation}

\subsection{Evaluation Protocols}
\label{sec:protocols}

\paragraphtitle{Sequence sampling.}
The default evaluation setup used in Tab. 1 starts from the first frame, uses $32$ frames sampled with stride $2$ as input context views in each video, and tests on the remaining $31$ frames in between them for evaluation.
There are three exceptions:
For ADT, where dynamic objects may appear later in the video, we instead select the starting frame so that the context views capture the dynamic objects.
For NVIDIA, where $12$ synchronized cameras capture images at distinct timestamps, we follow~\cite{gao2021dynamic,lin2026movies} and sample $12$ input views in a round-robin style, taking the $i$-th camera's image at the $i$-th timestamp for $i \in \{1, \dots, 12\}$ and evaluating on the first camera across all timestamps.
For the $15$ sequences ($14$ from DAVIS and $1$ from Nerfies) that contain fewer than $63$ frames ($34$--$60$ frames), we use the maximum number of context frames permitted by the sequence length under a stride of $2$, and evaluate on the interleaved frames in between.

\paragraphtitle{Evaluation resolution.}
The evaluation resolution is standardized to a longer edge of $512$ pixels by default, preserving the aspect ratio.
For KITTI and KITTI-360, we instead set the longer edge to $1024$ pixels due to their wide aspect ratios, preventing excessive vertical downsampling.
Each model processes inputs at its own configured resolution and produces renderings, which are then resized to the unified resolution on each dataset for fair evaluation.

\paragraphtitle{Camera parameters of DAVIS.}
Since DAVIS does not provide camera intrinsics or extrinsics, we use the D4RT-estimated camera parameters and convert them into each pose-dependent baseline's format to enable their inference.

\paragraphtitle{Pose alignment.}
To compute rendering metrics for camera-free methods, we need to render their predicted Gaussians from appropriate target camera poses.
We follow the two-pass pose alignment strategy adopted in~\cite{jiang2025anysplat,liu2025worldmirror,balice2026no}.
In the first pass, we feed only the context images into the model to obtain the context camera poses and the reconstructed Gaussians.
In the second pass, we feed the context images together with the target ones to estimate camera poses for all views.
Then Umeyama alignment is applied to align the context poses from the second pass to those from the first pass, yielding the aligned target poses used to render the Gaussians.
Both the second pass and the pose alignment step are excluded from runtime and memory measurements, as they are performed solely for metric computation.

\input{tables/sampler}

\input{figures/sensitivity_delta}
\input{figures/sensitivity_tau}

\section{Additional Results}

\subsection{Ablation and Sensitivity Studies}
\label{sec:sensitivity}

\paragraphtitle{Deformable Gaussian attributes.}
In Eq. (2), Gaussian attributes are decoded per target time $\ttgt$ via the query $\boldsymbol{q}$.
An alternative design is to decode some attributes only at the source time $\ttgt = \tsrc$ and keep them static along the entire trajectory, assuming they do not change over time.
We ablate this choice in~\cref{tab:deformation}, showing the averaged rendering metrics on the $8$ datasets in Tab. 1.
Starting from the baseline where only the Gaussian mean and rotation deform to model dynamic objects while scale, opacity, and color remain fixed to their source-time values, we incrementally enable temporal deformation for scale, opacity, and color.
The results demonstrate that all metrics improve at every step, showing that allowing all the Gaussian attributes to deform over time yields the strongest performance overall.

\paragraphtitle{Residual Gaussian mean and color.}
As shown in~\cref{tab:deviation}, with the scale, rotation, and opacity predicted by our Gaussian head alongside our spatiotemporal query sampling scheme, anchoring on D4RT-predicted points and input pixel colors already achieves strong performance without offsets.
However, as D4RT is optimized for geometric point tracking rather than volumetric rendering, its predicted surface points can still be suboptimal as Gaussian centers.
In Eq.~(2), additionally predicting $\Delta \boldsymbol{x}_{\boldsymbol{q}}$ enables the head to refine primitive placement directly for photometric rendering, while $\Delta \boldsymbol{c}_{\boldsymbol{q}}$ adjusts each Gaussian's color beyond the discrete input pixel sample to account for spatial offsets, improving all the rendering metrics.

\input{tables/driving}
\input{figures/sensitivity_b}

\paragraphtitle{Rendering error and accumulation thresholds.}
Algorithm 1 uses two criteria to mark future-frame pixels as visited: a rendering error threshold $\delta_r$ and an accumulation threshold $\delta_\alpha$.
A pixel is marked as visited if existing Gaussians yield a rendering MAE below $\delta_r$ and an accumulated opacity above $\delta_\alpha$.
We provide the ablation and sensitivity analyses of both thresholds in~\cref{fig:sensitivity_delta}.
Setting $\delta_r = 0$ or $\delta_\alpha = 1$ prevents any pixel from satisfying the error or accumulation condition, disabling spatial query deduplication entirely and leading to redundant Gaussians while degrading renderings.
Conversely, setting $\delta_r = \infty$ or $\delta_\alpha = 0$ disables the corresponding criterion individually, reducing the deduplication to purely accumulation-based or purely error-based, respectively.
As shown in~\cref{fig:sensitivity_delta}, removing the error check ($\delta_r = \infty$) causes a severe quality drop, whereas $\delta_r = 0.01$ achieves the best quality in general.
Once the error threshold is tight, rendering quality is largely insensitive to $\delta_\alpha$ for $\delta_\alpha \le 0.99$, because regions that lack opaque Gaussians blend towards the black background, which already fails the error check.
Nevertheless, retaining the accumulation criterion ($\delta_\alpha > 0$) remains crucial in principle: if a scene contains dark or black objects that require Gaussians to represent, an empty region without Gaussians can give black renderings and falsely pass the error test, preventing Gaussians from being generated.
Therefore, we adopt $\delta_r = 0.01$ and $\delta_\alpha = 0.95$ as the default setup.

\paragraphtitle{Color and depth thresholds and initial block size.}
In block-level queries, three hyperparameters govern quadtree subdivision: the color threshold $\tau_c$, the depth threshold $\tau_z$, and the initial block size $B$.
In~\cref{fig:sensitivity_tau}, we fix $B = 8$ and evaluate performance sensitivity to $\tau_c$ and $\tau_z$.
Setting $\tau_c = 0$ or $\tau_z = 0$ prevents the photometric or geometric smoothness criteria from ever being satisfied, reducing subdivision to per-pixel trajectory spawning.
Conversely, setting $\tau_c = 0.25$ (the maximum possible RGB variance) or $\tau_z = \infty$ disables the corresponding check, making subdivision rely purely on depth or purely on color, respectively.
The results show that merging smooth pixels into a single block Gaussian slightly improves both rendering quality and inference speed over per-pixel decoding, as a single larger Gaussian represents a locally smooth region more accurately than multiple individual per-pixel Gaussians.
Once $\tau_c > 0$ is enabled, performance is largely insensitive to $\tau_z$, as object boundaries and geometrically complex regions typically exhibit high color variance and already fail the photometric check.
Nonetheless, we retain the depth criterion ($\tau_z > 0$) to handle cases where foreground and background share similar colors but require different queries to obtain distinct Gaussians to represent them.
Thus, we adopt $\tau_c = 10^{-5}$ and $\tau_z = 0.3$ as default values.
Using this pair, we sweep the initial block size $B$ in~\cref{fig:sensitivity_b}, confirming that $B = 8$ gives the best overall quality and efficiency.

\subsection{Alternative Designs}

\paragraphtitle{Spatial query sampling.}
We compare three spatial query sampling strategies in~\cref{tab:sampler}.
Our default sampler uses a quadtree to partition each frame into square blocks and assigns one query per block.
An extension of this formulation is rectangle-based partitioning, relaxing square blocks into rectangles to better represent object boundaries and fine structures.
While yielding a slight improvement in rendering quality, the gain is marginal relative to the nearly $2\times$ runtime overhead caused by the finer subdivision and increased query count.
Another alternative is entropy-based sampling~\cite{zhang2026sparsesplat,ye2026anchor3dgs}, which allocates queries according to the local RGB Shannon entropy.
Although it produces fewer Gaussians and slightly faster inference, its reconstruction quality slightly trails quadtree sampling.
This experiment demonstrates that our framework is relatively agnostic to the specific choice of spatial sampler, and the quadtree is adopted here as a balanced option between quality and efficiency.
Exploring more expressive and efficient sampling strategies can be a promising future direction.

\paragraphtitle{Point-based trajectory deduplication.}
D4RT~\cite{zhang2026efficiently} proposes a trajectory deduplication strategy that marks a pixel as visited whenever an earlier point track lands on it with positive predicted visibility, avoiding generation of redundant point trajectories.
However, in our rendering-oriented task, this approach degrades rendering quality.
In Tab. 4, while dense Gaussians achieve $\text{PSNR}=29.005$, $\text{SSIM}=0.843$, and $\text{LPIPS}=0.156$, D4RT's own trajectory deduplication drops performance to $28.369 / 0.830 / 0.172$.
This occurs because a single visible 3D point track does not guarantee that the existing Gaussians can adequately cover or accurately render that pixel.
In contrast, our strategy in Algorithm~1 based on rendering error and accumulation improves the renderings after removing redundant trajectories.

\subsection{Additional Quantitative Results}

\paragraphtitle{Comparison to driving specialists.}
Another line of FF4DGS methods is trained predominantly on driving data.
While Tab. 1 compares our method against general-scene baselines, we further evaluate our generalization to dynamic driving scenes against these domain specialists.
As shown in~\cref{tab:quantitative_driving}, our method consistently outperforms prior specialist models across all driving benchmarks.

\input{figures/stride}
\paragraphtitle{Results with longer strides.}
While our default setup uses a stride of $2$ and evaluates on the interleaved target frames, we extend this analysis to larger strides in~\cref{fig:stride}.
For each stride, we fix the number of context views at $32$, sampling frames at that stride as context and evaluating on all intermediate target frames between every pair of adjacent context views.
DAVIS and NVIDIA are excluded due to their short sequence lengths, and we evaluate on the remaining six datasets by increasing the stride up to the maximum supported by each dataset.
Across all datasets and strides, our method consistently outperforms all baselines, demonstrating robustness to coarser temporal sampling.

\input{tables/cross_camera}
\paragraphtitle{Cross-camera rendering.}
We additionally render the same reconstructions from held-out cameras of DyCheck and Nerfies in~\cref{tab:quantitative_cross_camera}.
For DyCheck, we evaluate within the provided covisibility masks; since these masks are derived from the full sequence rather than the $32$ context frames, they are supersets of the truly observed regions.
Nerfies provides neither covisibility masks nor dense depth, so metrics are computed over full images.
All methods suffer degraded performance under viewpoint shifts and severe disocclusions of cross-camera rendering, yet our method still achieves the best results across all metrics.
The smaller gaps reflect this shared degradation, as held-out views contain regions never observed in the monocular input that no reconstruction method can recover, compressing differences when evaluated over full images.
Even within DyCheck's covisibility masks, regions absent from the $32$ context frames limit the attainable fidelity for all methods.

\subsection{Additional Qualitative Results}
\label{sec:qualitative}

\paragraphtitle{Gaussian trajectories.}
\Cref{fig:tracks} presents our renderings, where Gaussians predicted across multiple timestamps are aggregated with their trajectories overlaid.
Our spline parameterization yields smooth, temporally coherent trajectories that capture object motions across various scenarios.

\paragraphtitle{Failure cases.}
\Cref{fig:failure} illustrates three example failure cases.
Severe motion blur in the input frames can propagate into the reconstructed dynamic subjects (top).
Extremely thin structures such as kite lines can be difficult to accurately track (middle).
For ephemeral effects such as muzzle flashes and smoke that appear for only a brief instant before vanishing, their presence and temporal evolution can be ambiguous between context views (bottom).

\paragraphtitle{Qualitative comparisons.}
While Tab.~1 reports quantitative results, here we qualitatively compare all methods in~\crefrange{fig:qualitative_start}{fig:qualitative_end} with rendered views and error maps, covering all $11$ FF4DGS baselines and the $5$ latent NVS and post-hoc diffusion methods.
These comparisons visually demonstrate that our approach consistently yields renderings of the highest fidelity and lowest errors across datasets.

\clearpage

\input{figures/tracks}
\input{figures/failure}
\input{figures/qualitative}

%% file: figures/architecture.tex
\begin{strip}
    \centering
    \vspace{-12mm}
    \includegraphics[width=\linewidth]{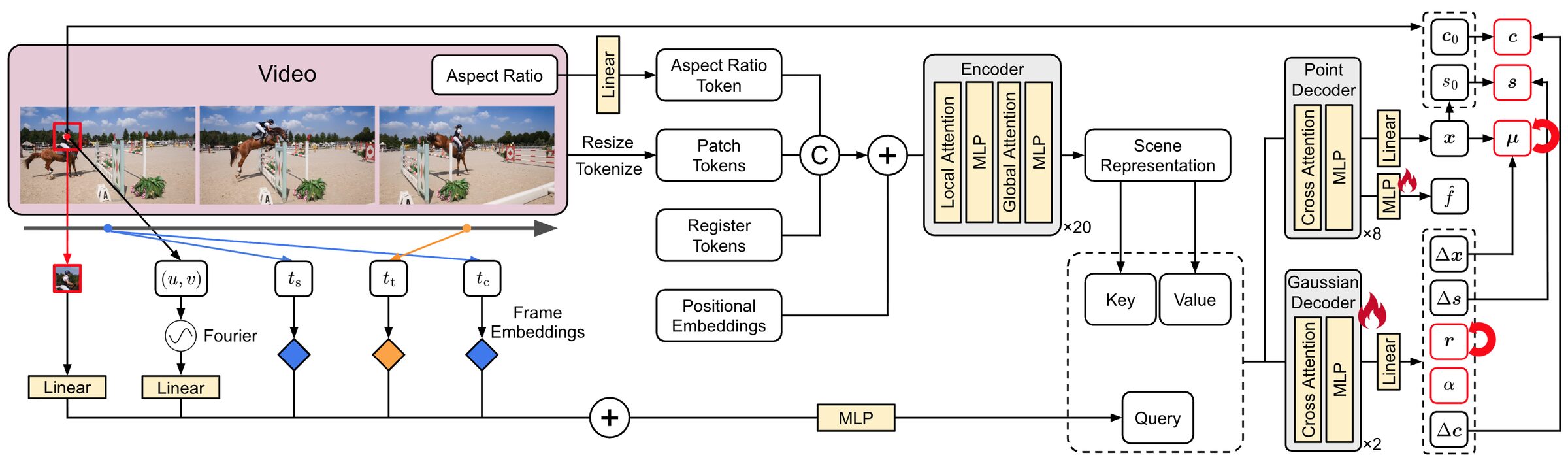}
    \vspace{-8mm}
    \captionof{figure}{
        Model architecture overview.
        A video is encoded into a global scene representation, which is queried to decode the 3D point $\boldsymbol{x}$, Gaussian attributes (highlighted in red), and motion sampling frequency $\hat{f}$ corresponding to the query pixel.
        \circledplus{} and \circledC{} denote addition and concatenation, respectively.
        Flame icons on the Gaussian decoder and motion MLP indicate trainable modules, and the red arrows on Gaussian mean $\boldsymbol{\mu}$ and rotation $\boldsymbol{r}$ denote transformation into the reference frame coordinate after they are predicted by the network.
    }
    \label{fig:architecture}
\end{strip}

%% file: algorithms/spawn.tex
\begin{algorithm}[t]
\caption{$\textsc{Spawn}(\U_{\tsrc}, \tsrc)$: Trajectory Spawning}
\label{alg:spawn}
\begin{algorithmic}[1]
\Require Unvisited pixels $\U_{\tsrc}$ at source time $\tsrc$.
\Ensure Gaussian trajectories $\G^{(\tsrc)}$ spawned from frame $\tsrc$.
\State $\G^{(\tsrc)} \leftarrow \varnothing$ \Comment{Initialize trajectory set}
\State $\B \leftarrow \textsc{Partition}(\U_{\tsrc}, I_{\tsrc})$ \Comment{Block partitioning}
\For{each leaf block $\beta \in \mathcal{B}$ with center $(u, v)$}
    \State Query at $\boldsymbol{q} = (u, v, \tsrc, \tsrc, \tsrc)$ to decode $\G_{\tsrc}$ and $\hat{f}$
    \If{$\hat{f} < \frac{1}{T - 1}$} \Comment{Static trajectory}
        \State $\T \leftarrow \{\tsrc\}$
    \Else \Comment{Dynamic trajectory}
        \State $S \leftarrow \max\left(1, \left\lfloor \frac{1}{\hat{f}} \right\rfloor\right)$
        \State $\T \leftarrow \{\tsrc + m S \in [T] \mid m \in \mathbb{Z}\} \cup \{0, T - 1\}$
        \For{$\ttgt \in \T \setminus \{\tsrc\}$}
            \State Query at $\boldsymbol{q} = (u, v, \tsrc, \ttgt, \tsrc)$ to decode $\G_{\ttgt}$
        \EndFor
    \EndIf
    \State $\G^{(\tsrc)} \leftarrow \G^{(\tsrc)} \cup \bigl\{\{\G_t\}_{t \in \T}\bigr\}$ \Comment{Add trajectory}
\EndFor
\State \Return $\G^{(\tsrc)}$
\end{algorithmic}
\end{algorithm}

%% file: algorithms/partition.tex
\begin{algorithm}[t]
\caption{$\textsc{Partition}(\U_{\tsrc}, I_{\tsrc})$: Block Partitioning}
\label{alg:partition}
\begin{algorithmic}[1]
\Require Unvisited pixels $\U_{\tsrc}$, source image $I_{\tsrc}$, initial block size $B$, color threshold $\tau_c$, depth threshold $\tau_z$.
\Ensure Quadtree leaf blocks $\B$ covering $\U_{\tsrc}$.
\State $\B \leftarrow \varnothing$ \Comment{Initialize leaf block set}
\State $\Q \leftarrow$ $B \times B$ blocks of $I_{\tsrc}$ \Comment{Initialize block queue}
\While{$|\Q| > 0$}
    \State Pop $\beta$ from $\Q$ \Comment{Retrieve block}
    \If{$\beta \cap \U_{\tsrc} = \varnothing$}
        \State \textbf{continue} \Comment{Skip fully visited block}
    \EndIf
    \If{$\operatorname{size}(\beta) = 1$}
        \State $\B \leftarrow \B \cup \{\beta\}$; \textbf{continue} \Comment{Add pixel}
    \EndIf
    \If{$\operatorname{Var}_c(I_{\tsrc}, \beta) \geq \tau_c$} \Comment{Color check}
        \State Push four sub-blocks of $\beta$ to $\Q$
    \ElsIf{$\operatorname{Var}_z(I_{\tsrc}, \beta) \geq \tau_z$} \Comment{Depth check}
        \State Push four sub-blocks of $\beta$ to $\Q$
    \Else
        \State $\B \leftarrow \B \cup \{\beta\}$ \Comment{Add leaf block}
    \EndIf
\EndWhile
\State \Return $\B$
\end{algorithmic}
\end{algorithm}

%% file: tables/datasets.tex
\begin{table}[t]
    \centering
    \caption{Training dataset statistics and sampling ratios.}
    \vspace{-3mm}
    \label{tab:datasets_train}
    \resizebox{\columnwidth}{!}{
    \begin{tabular}{l | rrrr}
        \toprule
        Dataset & \#Videos & Avg. Length & \#Frames & Ratio \\
        \midrule
        HoloAssist~\cite{wang2023holoassist} & 2,111 & 7,958.9 & 16,801,262 & 1/3 \\
        OVIS~\cite{qi2022occluded} & 607 & 69.4 & 42,149 & 1/3 \\
        SA-V~\cite{ravi2025sam} & 917 & 82.7 & 75,801 & 1/3 \\
        \bottomrule
    \end{tabular}
    }
\end{table}

%% file: tables/deformation.tex
\begin{table}[t]
    \centering
    \caption{Ablation on deformable Gaussian attributes.}
    \vspace{-3mm}
    \label{tab:deformation}
    \resizebox{\columnwidth}{!}{
    \centering
    \begin{tabular}{l|ccc}
    \toprule
    Deformable Attributes & PSNR$\uparrow$ & SSIM$\uparrow$ & LPIPS$\downarrow$ \\
    \midrule
    Mean + Rotation & 24.848 & 0.784 & 0.209 \\
    Mean + Rotation + Scale & 24.997 & 0.786 & 0.207 \\
    Mean + Rotation + Scale + Opacity & 29.156 & 0.850 & 0.140 \\
    Mean + Rotation + Scale + Opacity + Color & \textbf{30.467} & \textbf{0.863} & \textbf{0.125} \\
    \bottomrule
    \end{tabular}
    }
\end{table}

%% file: tables/deviation.tex
\begin{table}[t]
    \centering
    \caption{Ablation on Gaussian mean and color offsets.}
    \vspace{-3mm}
    \label{tab:deviation}
    \resizebox{\columnwidth}{!}{
    \centering
    \begin{tabular}{l|ccc}
    \toprule
    Configuration & PSNR$\uparrow$ & SSIM$\uparrow$ & LPIPS$\downarrow$ \\
    \midrule
    No Offset & 30.417 & 0.862 & 0.130 \\
    + Color Offset & 30.408 & 0.862 & 0.126 \\
    + Mean Offset & 30.462 & \textbf{0.863} & 0.128 \\
    + Color Offset + Mean Offset & \textbf{30.467} & \textbf{0.863} & \textbf{0.125} \\
    \bottomrule
    \end{tabular}
    }
\end{table}

%% file: tables/sampler.tex
\begin{table}[t]
    \centering
    \caption{Comparison of different spatial query samplers.}
    \vspace{-3mm}
    \label{tab:sampler}
    \resizebox{\columnwidth}{!}{
    \begin{tabular}{l|ccc|cc}
    \toprule
    Sampler & PSNR$\uparrow$ & SSIM$\uparrow$ & LPIPS$\downarrow$ & Time (s)$\downarrow$ & \#GS \\
    \midrule
    Quadtree Partitioning & 30.467 & 0.863 & 0.125 & 1.84 & 2.58M \\
    Rectangle Partitioning & \textbf{30.485} & \textbf{0.864} & \textbf{0.124} & 3.34 & 2.65M \\
    Entropy Sampling & 30.441 & 0.862 & 0.128 & \textbf{1.77} & 1.73M \\
    \bottomrule
    \end{tabular}
    }
\end{table}

%% file: figures/sensitivity_delta.tex
\begin{figure*}[t]
    \centering
    \includegraphics[width=\linewidth]{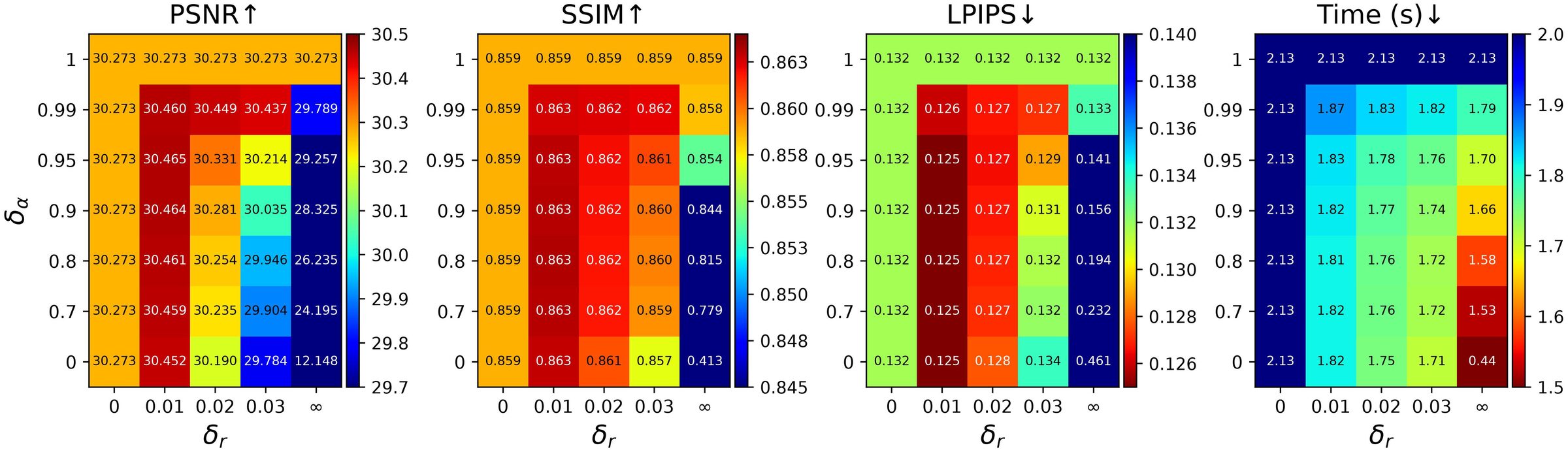}
    \vspace{-6mm}
    \caption{
        Performance sensitivity on rendering error threshold $\delta_r$ and accumulation threshold $\delta_\alpha$ for spatial query deduplication.
    }
    \label{fig:sensitivity_delta}
\end{figure*}

%% file: figures/sensitivity_tau.tex
\begin{figure*}[t]
    \centering
    \includegraphics[width=\linewidth]{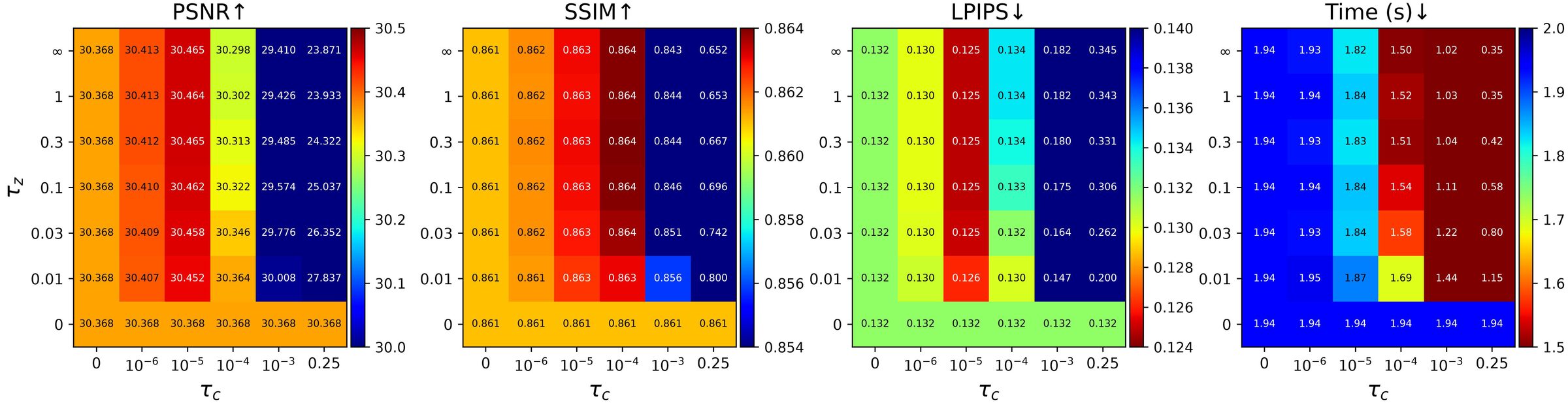}
    \vspace{-6mm}
    \caption{
        Performance sensitivity on color threshold $\tau_c$ and depth threshold $\tau_z$ for block subdivision.
    }
    \label{fig:sensitivity_tau}
\end{figure*}

%% file: tables/driving.tex
\begin{table*}[t]
    \caption{Quantitative comparison against driving specialist models on driving benchmarks.}
    \vspace{-3mm}
    \centering
    \setlength{\tabcolsep}{0.5\tabcolsep}
    \newlength{\thismetricw}\settowidth{\thismetricw}{LPIPS$\downarrow$}
    \newcolumntype{M}{>{\centering\arraybackslash}p{\thismetricw}}
    \providecommand{\colhdr}[1]{\ooalign{\hfil#1\hfil\cr\hfil\raisebox{-\dp\strutbox}[0pt][0pt]{\rule{\dimexpr 3\thismetricw + 4\tabcolsep\relax}{\cmidrulewidth}}\hfil\cr}}
    \resizebox{\textwidth}{!}{
    \begin{tabular}{l | *{6}{MMM}}
    \toprule
       & \multicolumn{3}{c}{\colhdr{Waymo~\cite{sun2020scalability}}} & \multicolumn{3}{c}{\colhdr{nuScenes~\cite{caesar2020nuscenes}}} & \multicolumn{3}{c}{\colhdr{Argoverse 2~\cite{wilson2023argoverse}}} & \multicolumn{3}{c}{\colhdr{KITTI~\cite{geiger2013vision}}} & \multicolumn{3}{c}{\colhdr{KITTI-360~\cite{liao2022kitti}}} & \multicolumn{3}{c}{\colhdr{\textbf{Average}}}
        \\[\aboverulesep]
        Method
        & PSNR$\uparrow$ & SSIM$\uparrow$ & LPIPS$\downarrow$ & PSNR$\uparrow$ & SSIM$\uparrow$ & LPIPS$\downarrow$ & PSNR$\uparrow$ & SSIM$\uparrow$ & LPIPS$\downarrow$ & PSNR$\uparrow$ & SSIM$\uparrow$ & LPIPS$\downarrow$ & PSNR$\uparrow$ & SSIM$\uparrow$ & LPIPS$\downarrow$ & PSNR$\uparrow$ & SSIM$\uparrow$ & LPIPS$\downarrow$
        \\
    \midrule
        Ground4D~\cite{wang2026ground4d}
        & 21.692 & 0.719 & 0.444
        & 21.766 & 0.690 & 0.420
        & 17.260 & 0.649 & 0.479
        & 16.236 & 0.504 & 0.533
        & 15.645 & 0.483 & 0.541
        & 18.520 & 0.609 & 0.483
        \\
        FRUC~\cite{tao2026fruc}
        & 22.079 & 0.754 & 0.371
        & 21.346 & 0.730 & 0.361
        & 17.953 & 0.690 & 0.424
        & 17.375 & 0.526 & 0.481
        & 16.363 & 0.493 & 0.494
        & 19.023 & 0.639 & 0.426
        \\
        DGGT~\cite{chen2026dggt}
        & 23.864 & 0.812 & 0.288
        & 21.873 & 0.722 & 0.341
        & 15.974 & 0.612 & 0.443
        & 18.539 & 0.566 & 0.455
        & 17.238 & 0.518 & 0.481
        & 19.497 & 0.646 & 0.402
        \\
        StreetForward~\cite{yu2026streetforward}
        & 24.773 & 0.768 & 0.295
        & 22.779 & 0.699 & 0.335
        & 17.631 & 0.693 & 0.361
        & 16.175 & 0.469 & 0.480
        & 16.619 & 0.499 & 0.485
        & 19.595 & 0.626 & 0.391
        \\
        ReconDrive~\cite{yu2026recondrive}
        & 23.620 & 0.790 & 0.316
        & \underline{27.569} & \underline{0.873} & \underline{0.187}
        & 18.731 & 0.611 & 0.460
        & 20.876 & 0.660 & \underline{0.353}
        & 17.754 & 0.534 & \underline{0.435}
        & 21.710 & 0.694 & 0.350
        \\
        Envision4D~\cite{song2026envision4d}
        & 26.565 & 0.849 & \underline{0.183}
        & 24.610 & 0.787 & 0.223
        & 23.064 & 0.748 & \underline{0.256}
        & 18.730 & 0.552 & 0.395
        & 16.995 & 0.510 & 0.469
        & 21.993 & 0.689 & \underline{0.305}
        \\
        Drive2Gauss~\cite{zhao2026drive2gauss}
        & 26.814 & 0.815 & 0.327
        & 27.467 & 0.813 & 0.280
        & 22.251 & 0.770 & 0.371
        & 19.090 & 0.581 & 0.456
        & 17.574 & 0.539 & 0.499
        & 22.639 & 0.704 & 0.386
        \\
        EVolSplat4D~\cite{miao2026evolsplat4d}
        & \underline{27.994} & \underline{0.863} & 0.285
        & 27.534 & 0.838 & 0.299
        & \underline{24.316} & \underline{0.834} & 0.314
        & \underline{20.964} & \underline{0.671} & 0.416
        & \underline{20.050} & \underline{0.637} & 0.461
        & \underline{24.172} & \underline{0.768} & 0.355
        \\
        \textbf{Ours}
        & \textbf{31.240} & \textbf{0.901} & \textbf{0.127}
        & \textbf{32.123} & \textbf{0.900} & \textbf{0.127}
        & \textbf{30.775} & \textbf{0.901} & \textbf{0.132}
        & \textbf{24.926} & \textbf{0.805} & \textbf{0.183}
        & \textbf{20.498} & \textbf{0.667} & \textbf{0.276}
        & \textbf{27.912} & \textbf{0.835} & \textbf{0.169}
        \\
    \bottomrule
    \end{tabular}
    }
    \label{tab:quantitative_driving}
\end{table*}

%% file: figures/sensitivity_b.tex
\begin{figure*}[t]
    \centering
    \includegraphics[width=\linewidth]{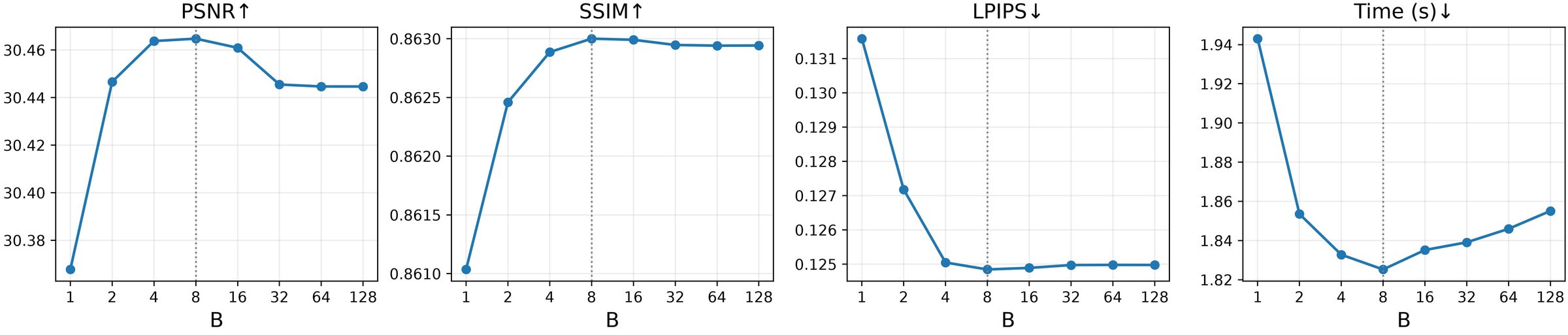}
    \vspace{-7mm}
    \caption{
        Performance sensitivity on the initial block size $B$.
    }
    \label{fig:sensitivity_b}
\end{figure*}

%% file: figures/stride.tex
\begin{figure*}[t]
    \centering
    \includegraphics[width=\linewidth]{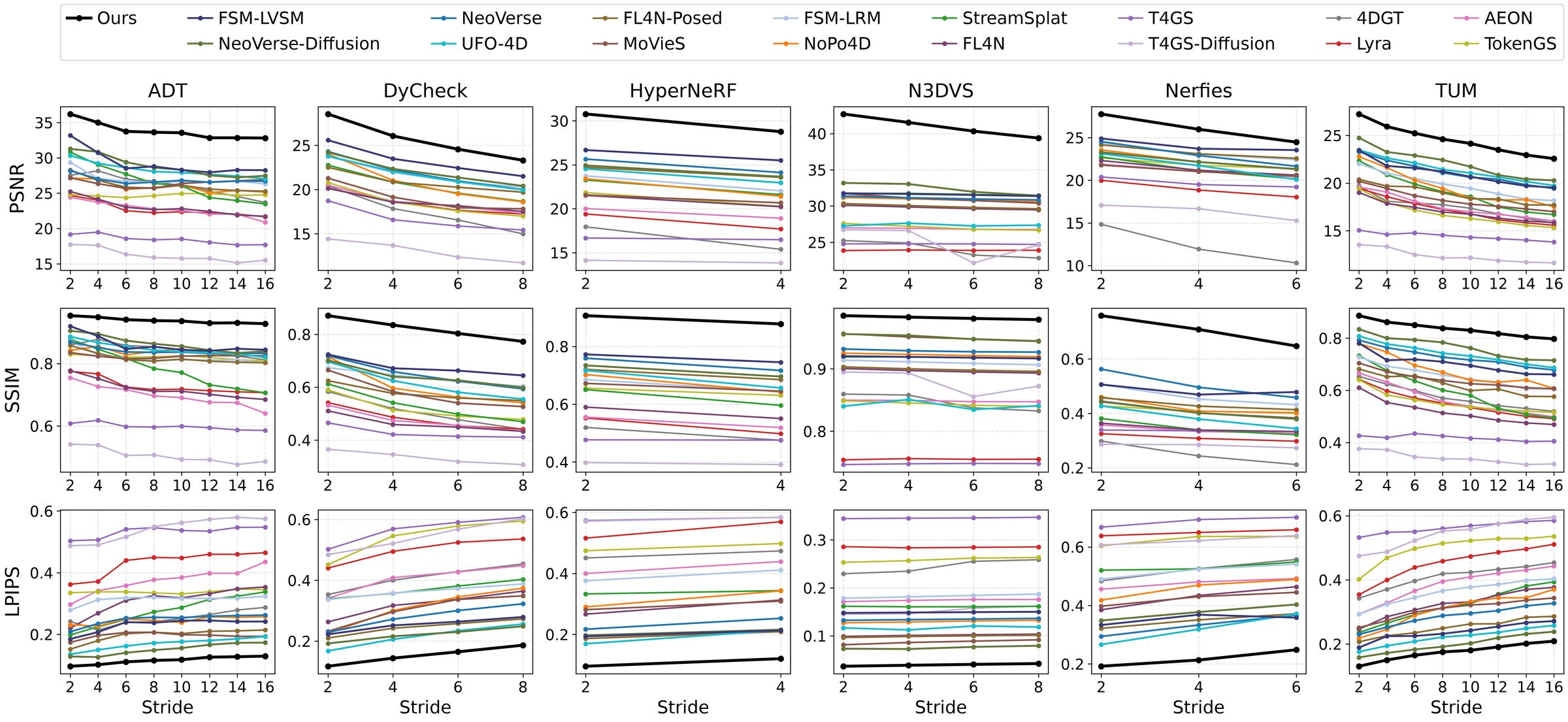}
    \vspace{-7mm}
    \caption{
        Quantitative comparison with different strides.
    }
    \label{fig:stride}
\end{figure*}

%% file: tables/cross_camera.tex
\begin{table}[t]
    \caption{Additional cross-camera evaluation.}
    \vspace{-3mm}
    \centering
    \setlength{\tabcolsep}{0.45\tabcolsep}
    \newlength{\ccmetricw}\settowidth{\ccmetricw}{LPIPS$\downarrow$}
    \newcolumntype{M}{>{\centering\arraybackslash}p{\ccmetricw}}
    \providecommand{\colhdr}[1]{\ooalign{\hfil#1\hfil\cr\hfil\raisebox{-\dp\strutbox}[0pt][0pt]{\rule{\dimexpr 3\ccmetricw + 4\tabcolsep\relax}{\cmidrulewidth}}\hfil\cr}}
    \resizebox{\columnwidth}{!}{
    \begin{tabular}{l | *{2}{MMM}}
    \toprule
        & \multicolumn{3}{c}{\colhdr{DyCheck~\cite{gao2022monocular}}} & \multicolumn{3}{c}{\colhdr{Nerfies~\cite{park2021nerfies}}}
        \\[\aboverulesep]
        Method
        & PSNR$\uparrow$ & SSIM$\uparrow$ & LPIPS$\downarrow$ & PSNR$\uparrow$ & SSIM$\uparrow$ & LPIPS$\downarrow$
        \\
    \midrule
        StreamSplat~\cite{wu2026streamsplat}
        & 10.226 & 0.308 & 0.610
        & 15.749 & 0.326 & 0.608
        \\
        T4GS-Diffusion~\cite{kim2026learning}
        & 11.004 & 0.312 & 0.578
        & 15.128 & 0.293 & 0.624
        \\
        4DGT~\cite{xu20254dgt}
        & 14.663 & 0.400 & 0.519
        & 14.978 & 0.283 & 0.563
        \\
        FL4N-Unposed~\cite{hong2026fl4n}
        & 12.960 & 0.391 & 0.588
        & 17.264 & 0.359 & 0.554
        \\
        NeoVerse-Diffusion~\cite{yang2026neoverse}
        & 14.029 & 0.393 & 0.408
        & 16.491 & 0.314 & 0.502
        \\
        NeoVerse~\cite{yang2026neoverse}
        & 13.891 & 0.386 & 0.434
        & 17.102 & 0.411 & 0.436
        \\
        UFO-4D~\cite{hur2026ufo}
        & 13.874 & 0.379 & 0.466
        & 17.610 & 0.316 & 0.486
        \\
        Lyra~\cite{bahmani2026lyra}
        & 14.480 & 0.392 & 0.522
        & 17.482 & 0.330 & 0.652
        \\
        NoPo4D~\cite{balice2026no}
        & 14.692 & \underline{0.481} & 0.392
        & 18.886 & \underline{0.490} & 0.446
        \\
        FSM-LVSM~\cite{ma2026fast}
        & 14.598 & 0.396 & 0.488
        & 19.033 & 0.397 & 0.452
        \\
        AEON~\cite{zhang2026aeon}
        & 15.042 & 0.414 & 0.492
        & 19.353 & 0.387 & 0.476
        \\
        T4GS~\cite{kim2026learning}
        & 15.823 & 0.448 & 0.546
        & 19.644 & 0.407 & 0.627
        \\
        MoVieS~\cite{lin2026movies}
        & \underline{16.237} & 0.476 & \underline{0.363}
        & 19.328 & 0.427 & 0.432
        \\
        TokenGS~\cite{ren2026tokengs}
        & 15.663 & 0.465 & 0.519
        & 20.325 & 0.476 & 0.582
        \\
        FL4N-Posed~\cite{hong2026fl4n}
        & 16.231 & 0.439 & 0.434
        & 19.772 & 0.391 & \underline{0.414}
        \\
        FSM-LRM~\cite{ma2026fast}
        & 15.119 & 0.441 & 0.537
        & \underline{20.934} & 0.485 & 0.531
        \\
        \textbf{Ours}
        & \textbf{16.943} & \textbf{0.530} & \textbf{0.328}
        & \textbf{22.460} & \textbf{0.628} & \textbf{0.282}
        \\
    \bottomrule
    \end{tabular}
    }
    \label{tab:quantitative_cross_camera}
\end{table}

%% file: figures/tracks.tex
\begin{figure*}[t]
    \centering
    \includegraphics[width=\linewidth]{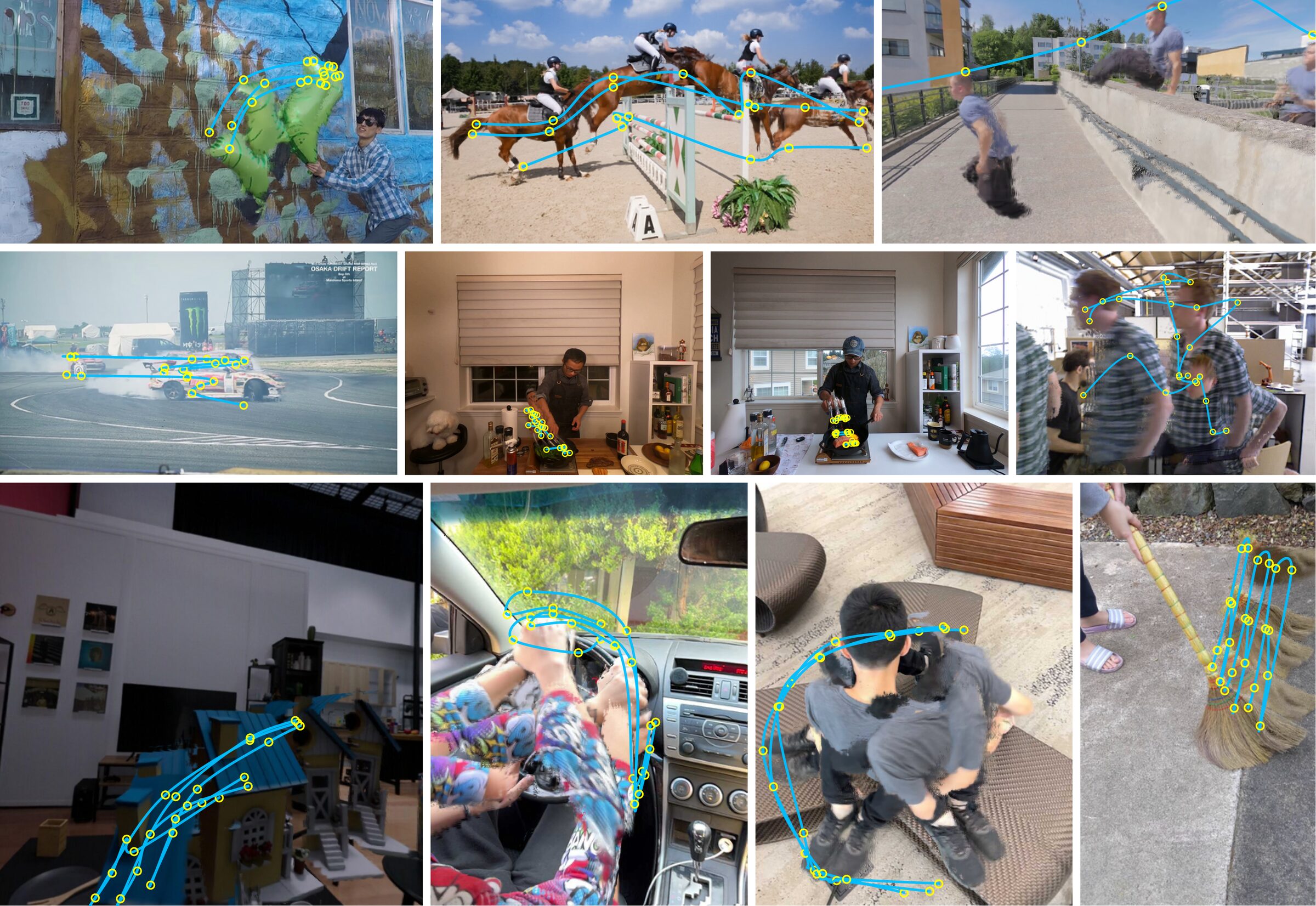}
    \vspace{-7mm}
    \caption{
        Qualitative renderings with Gaussians from multiple timestamps and their trajectories.
    }
    \label{fig:tracks}
\end{figure*}

%% file: figures/failure.tex
\begin{figure*}[t]
    \centering
    \includegraphics[width=\linewidth]{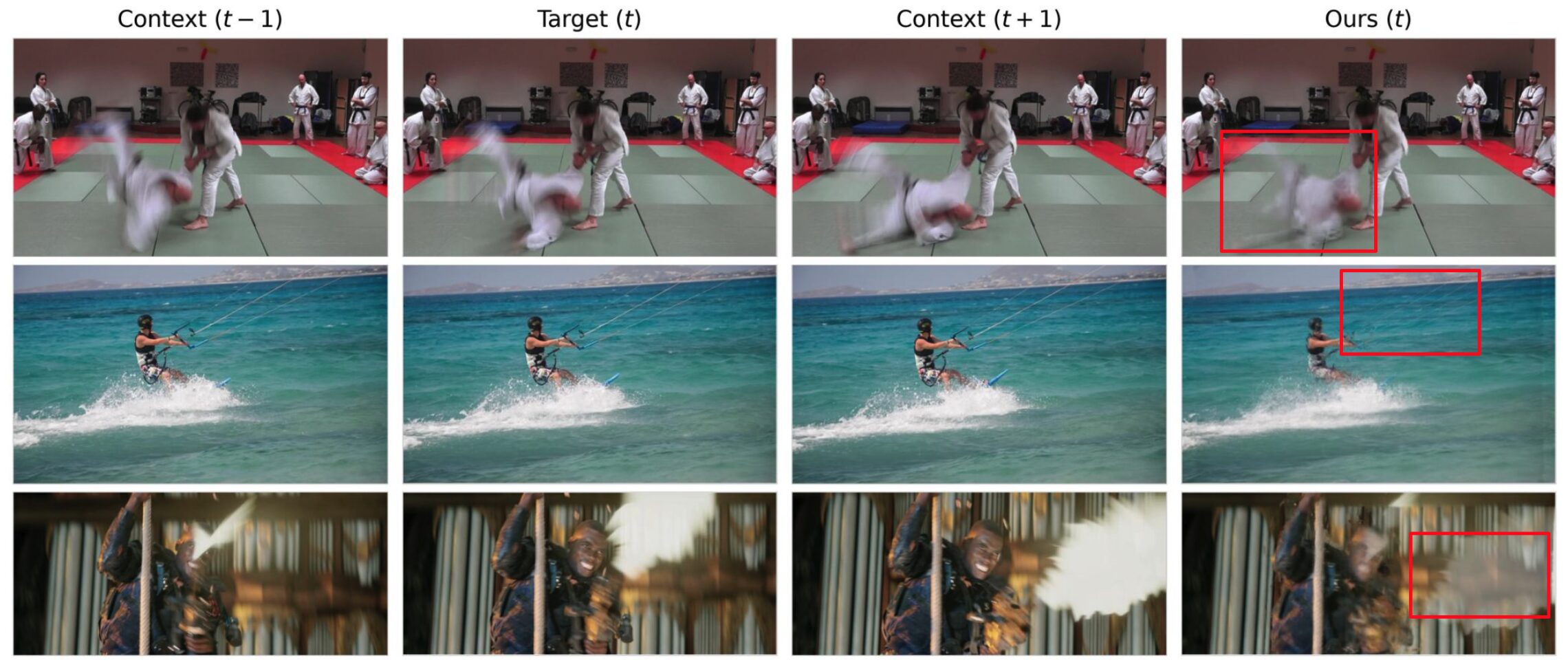}
    \vspace{-8mm}
    \caption{
        Failure cases.
        The method is relatively weak at motion blur (top), thin objects (middle), and ephemeral effects (bottom).
    }
    \label{fig:failure}
\end{figure*}

%% file: figures/qualitative.tex
\begin{figure*}[t]
    \centering
    \includegraphics[width=1.0\textwidth,height=0.98\textheight,keepaspectratio]{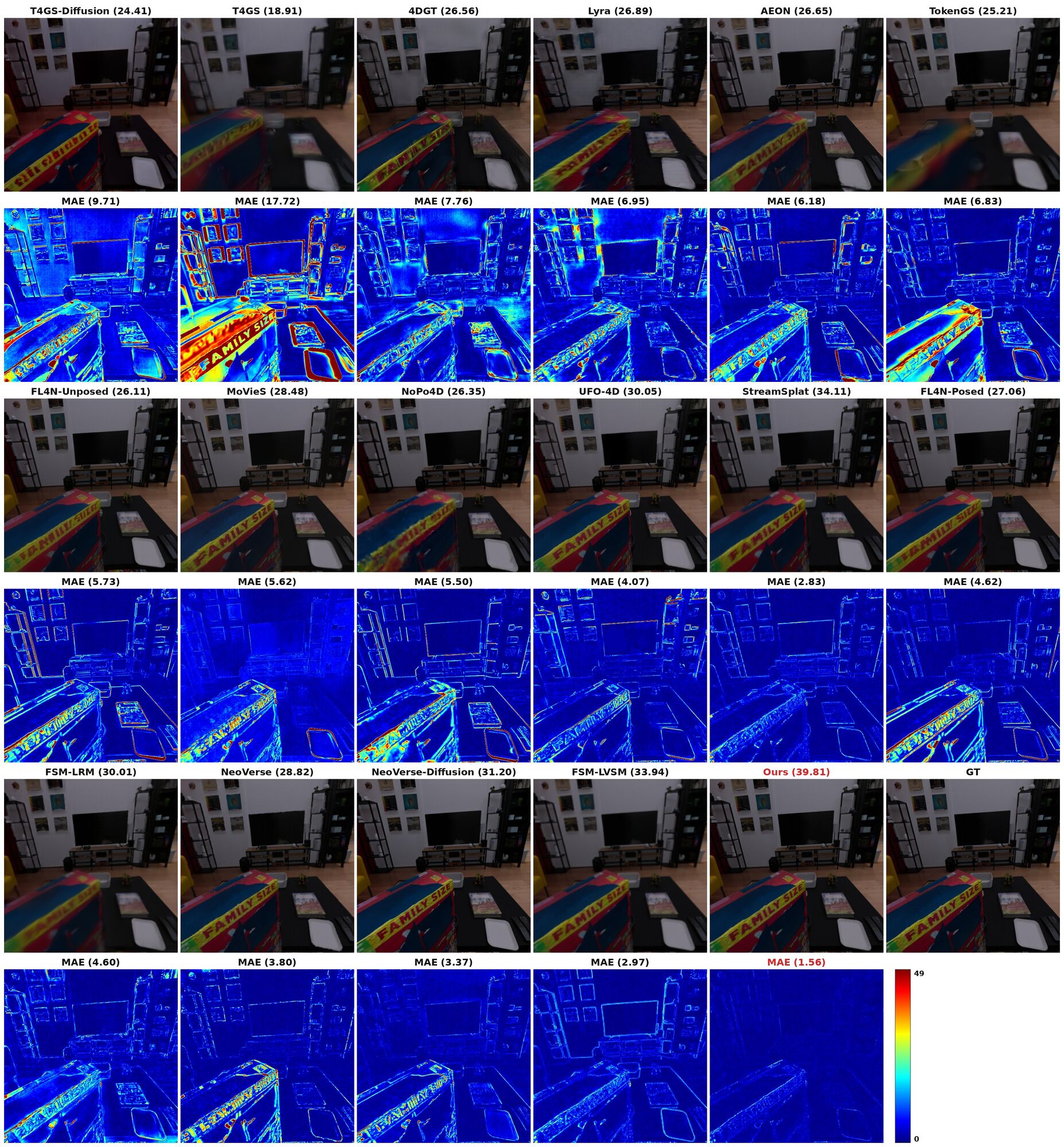}
    \caption{Qualitative renderings of all methods.}
    \label{fig:qualitative_start}
\end{figure*}

\begin{figure*}[t]
    \centering
    \includegraphics[width=1.0\textwidth,height=0.98\textheight,keepaspectratio]{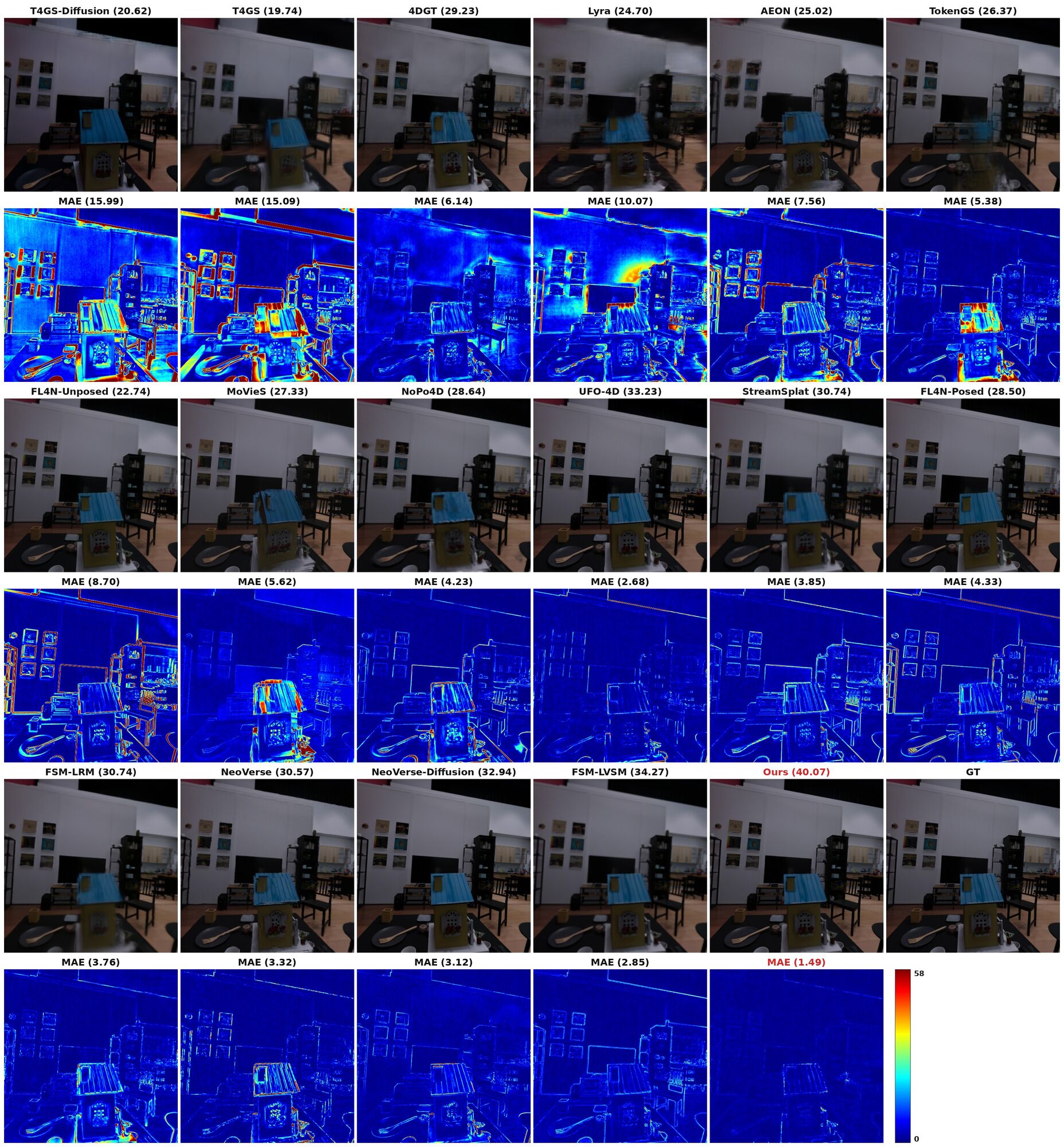}
    \caption{Qualitative renderings of all methods.}
\end{figure*}

\begin{figure*}[t]
    \centering
    \includegraphics[width=1.0\textwidth,height=0.98\textheight,keepaspectratio]{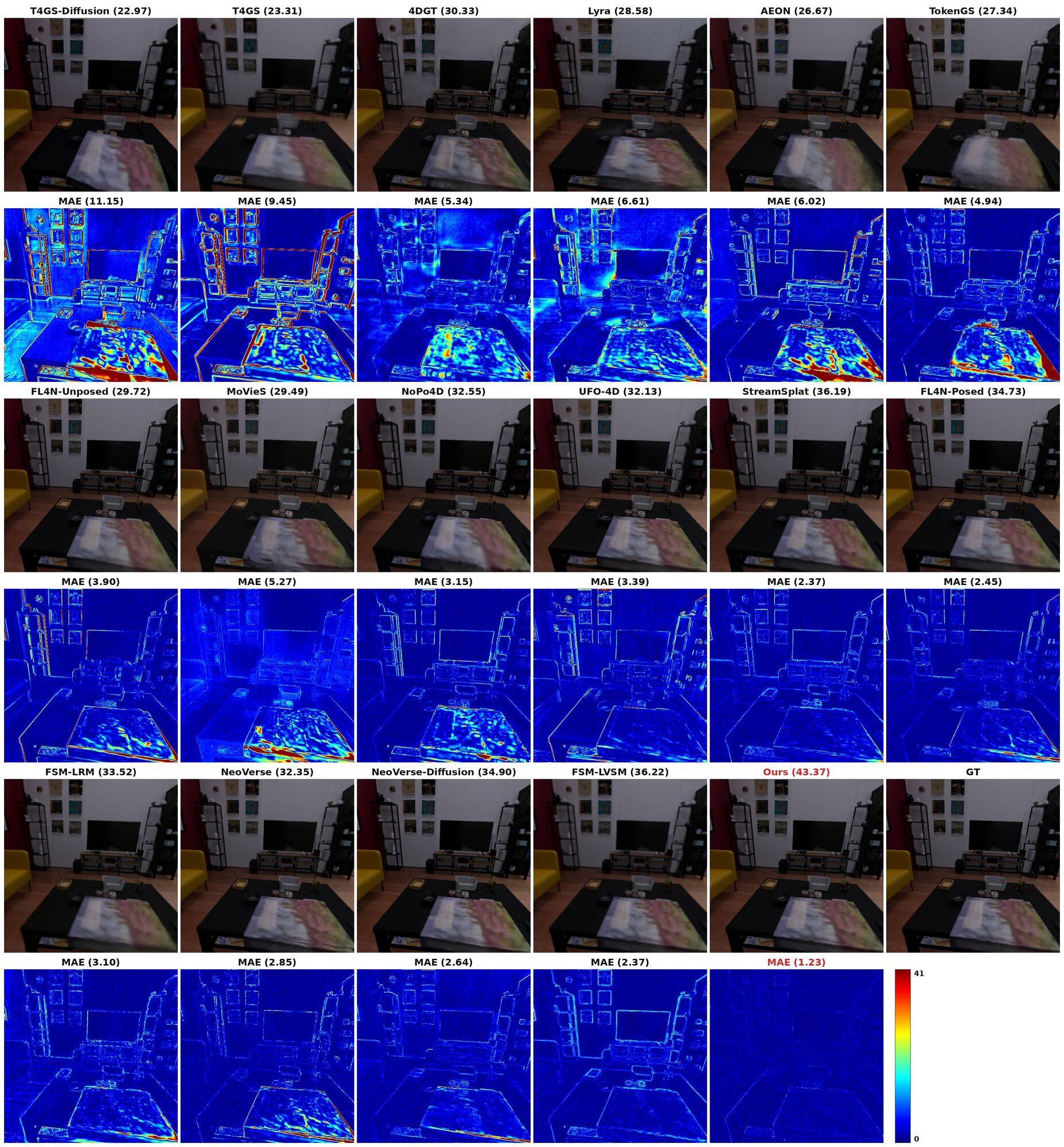}
    \caption{Qualitative renderings of all methods.}
\end{figure*}

\begin{figure*}[t]
    \centering
    \includegraphics[width=1.0\textwidth,height=0.98\textheight,keepaspectratio]{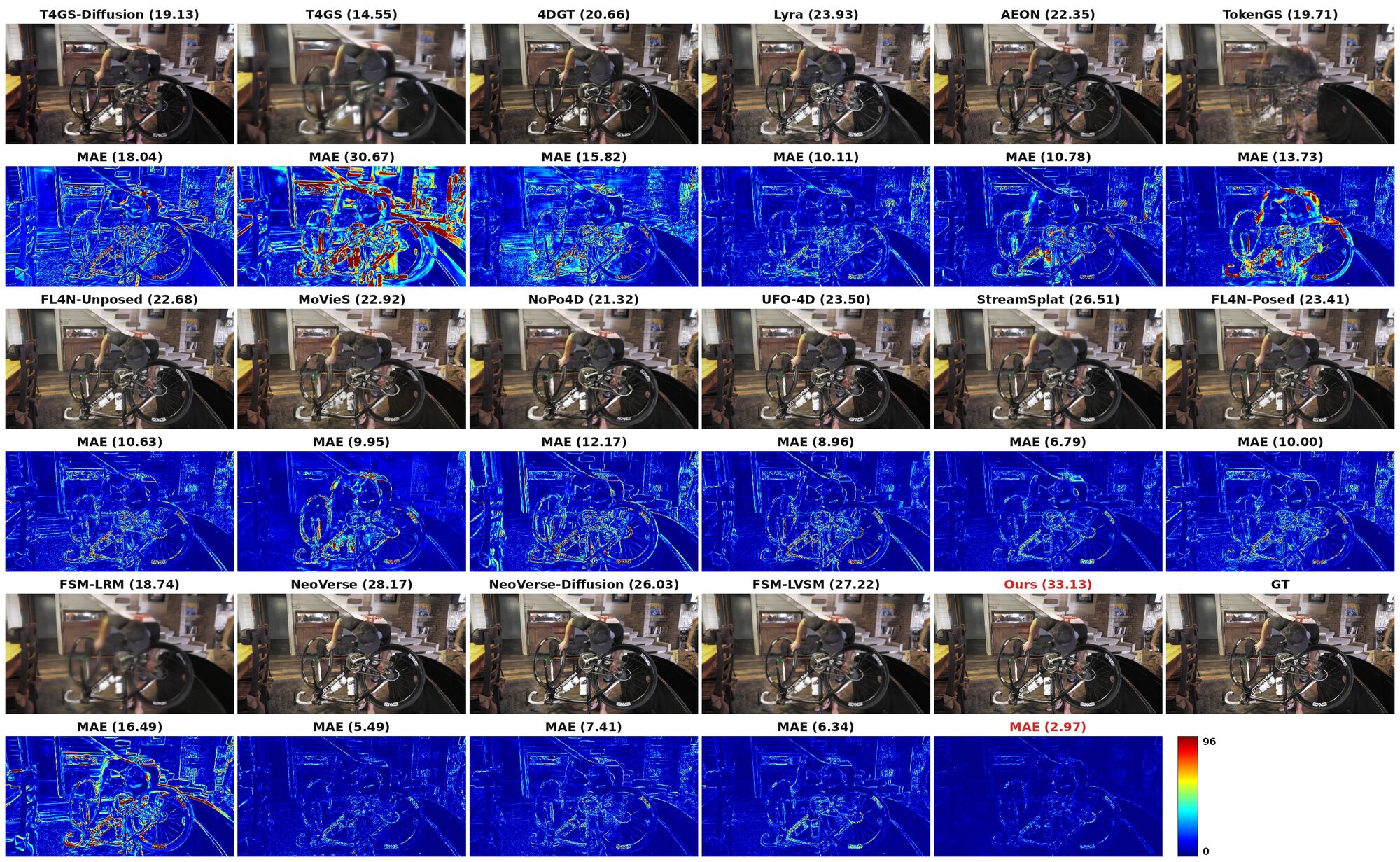}
    \caption{Qualitative renderings of all methods.}
\end{figure*}

\begin{figure*}[t]
    \centering
    \includegraphics[width=1.0\textwidth,height=0.98\textheight,keepaspectratio]{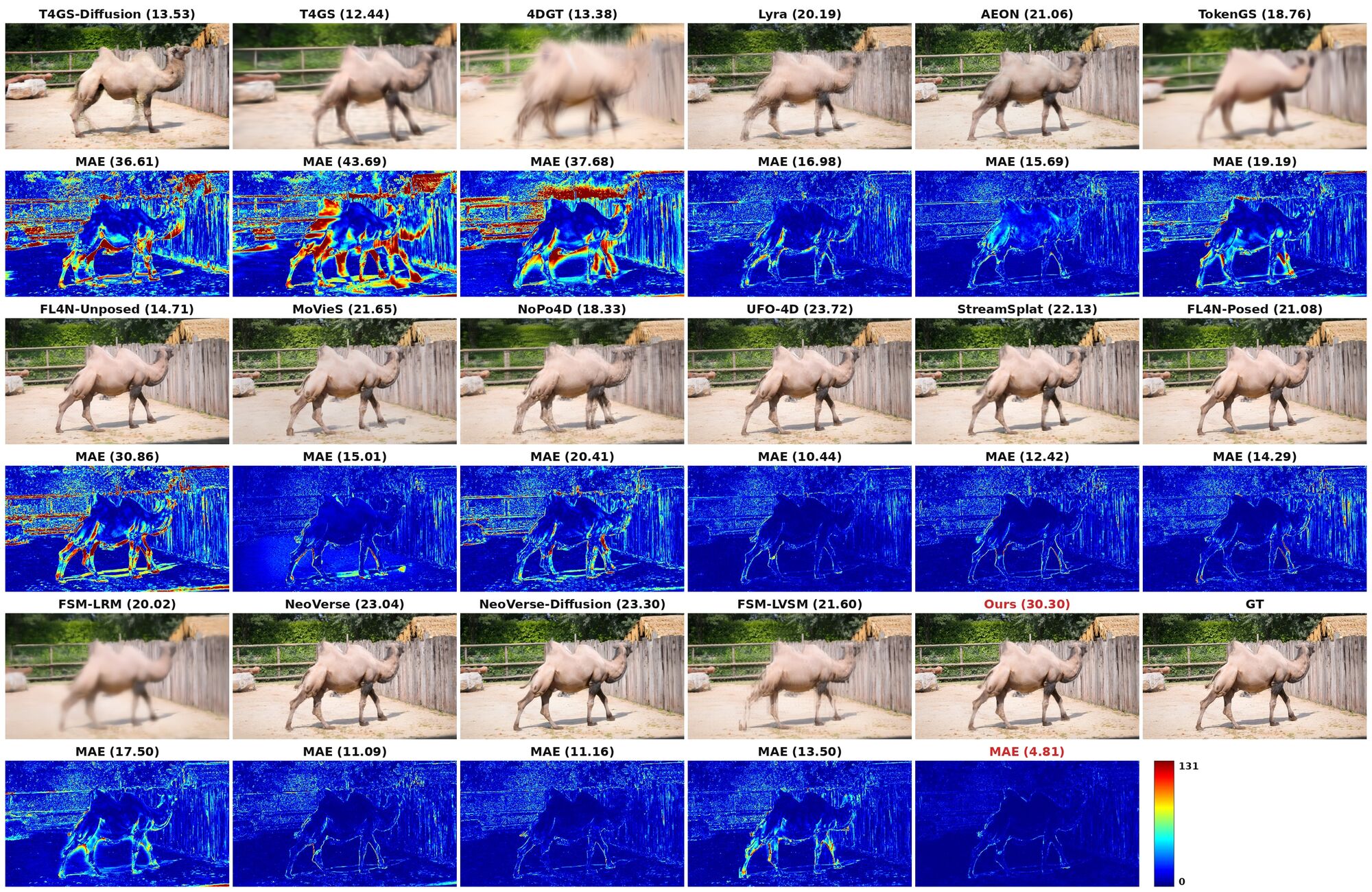}
    \caption{Qualitative renderings of all methods.}
\end{figure*}

\begin{figure*}[t]
    \centering
    \includegraphics[width=1.0\textwidth,height=0.98\textheight,keepaspectratio]{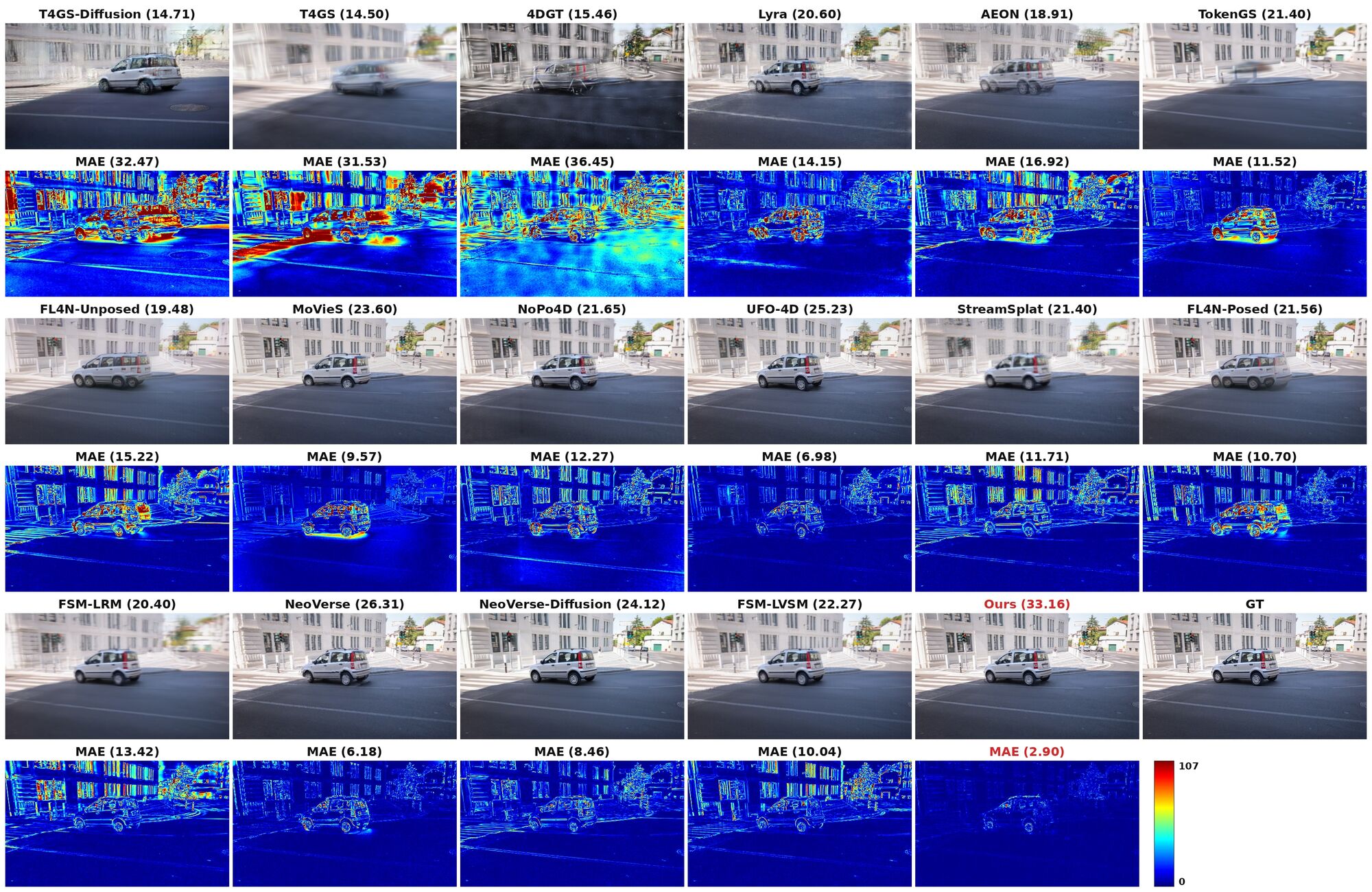}
    \caption{Qualitative renderings of all methods.}
\end{figure*}

\begin{figure*}[t]
    \centering
    \includegraphics[width=1.0\textwidth,height=0.98\textheight,keepaspectratio]{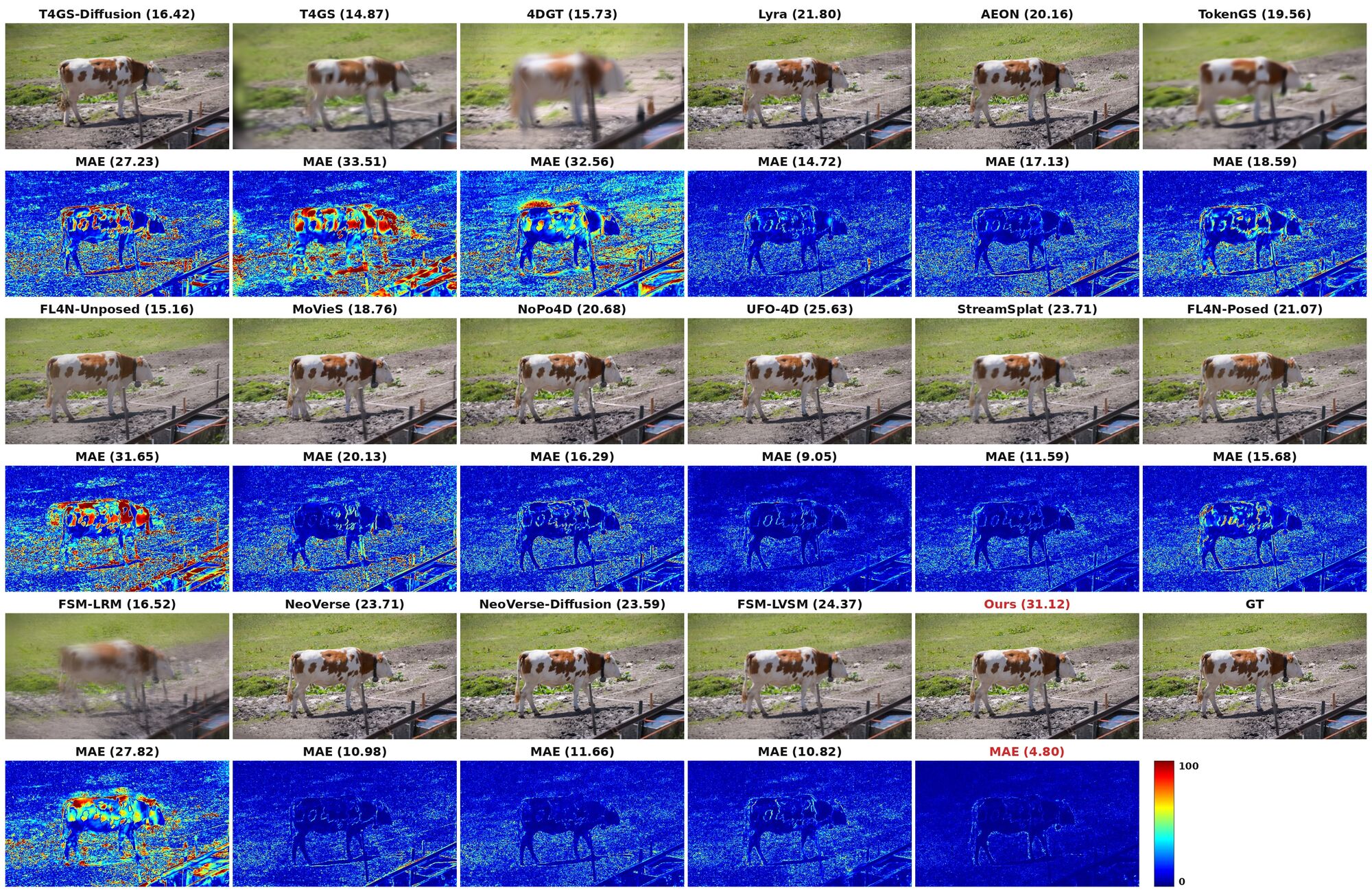}
    \caption{Qualitative renderings of all methods.}
\end{figure*}

\begin{figure*}[t]
    \centering
    \includegraphics[width=1.0\textwidth,height=0.98\textheight,keepaspectratio]{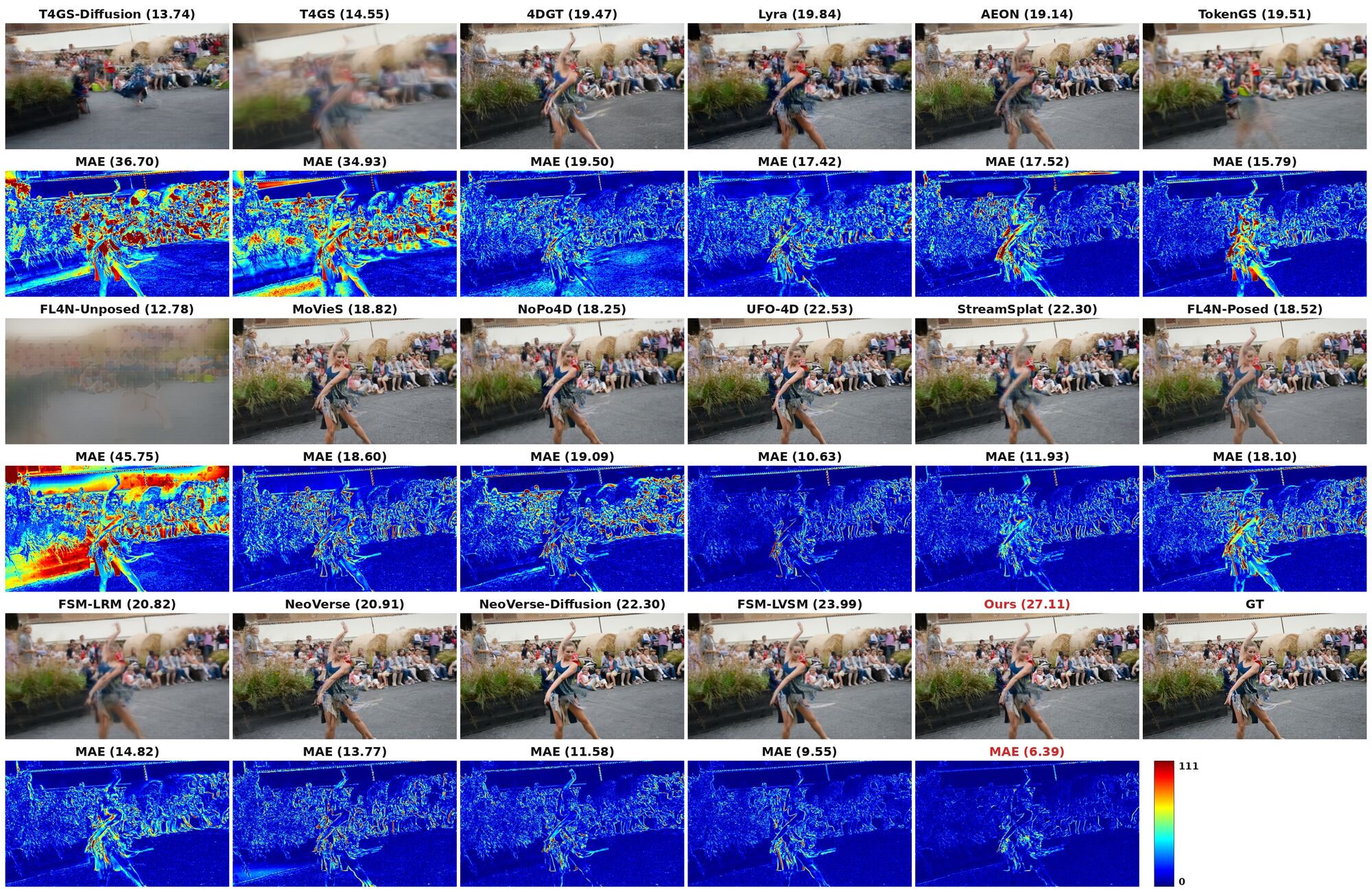}
    \caption{Qualitative renderings of all methods.}
\end{figure*}

\begin{figure*}[t]
    \centering
    \includegraphics[width=1.0\textwidth,height=0.98\textheight,keepaspectratio]{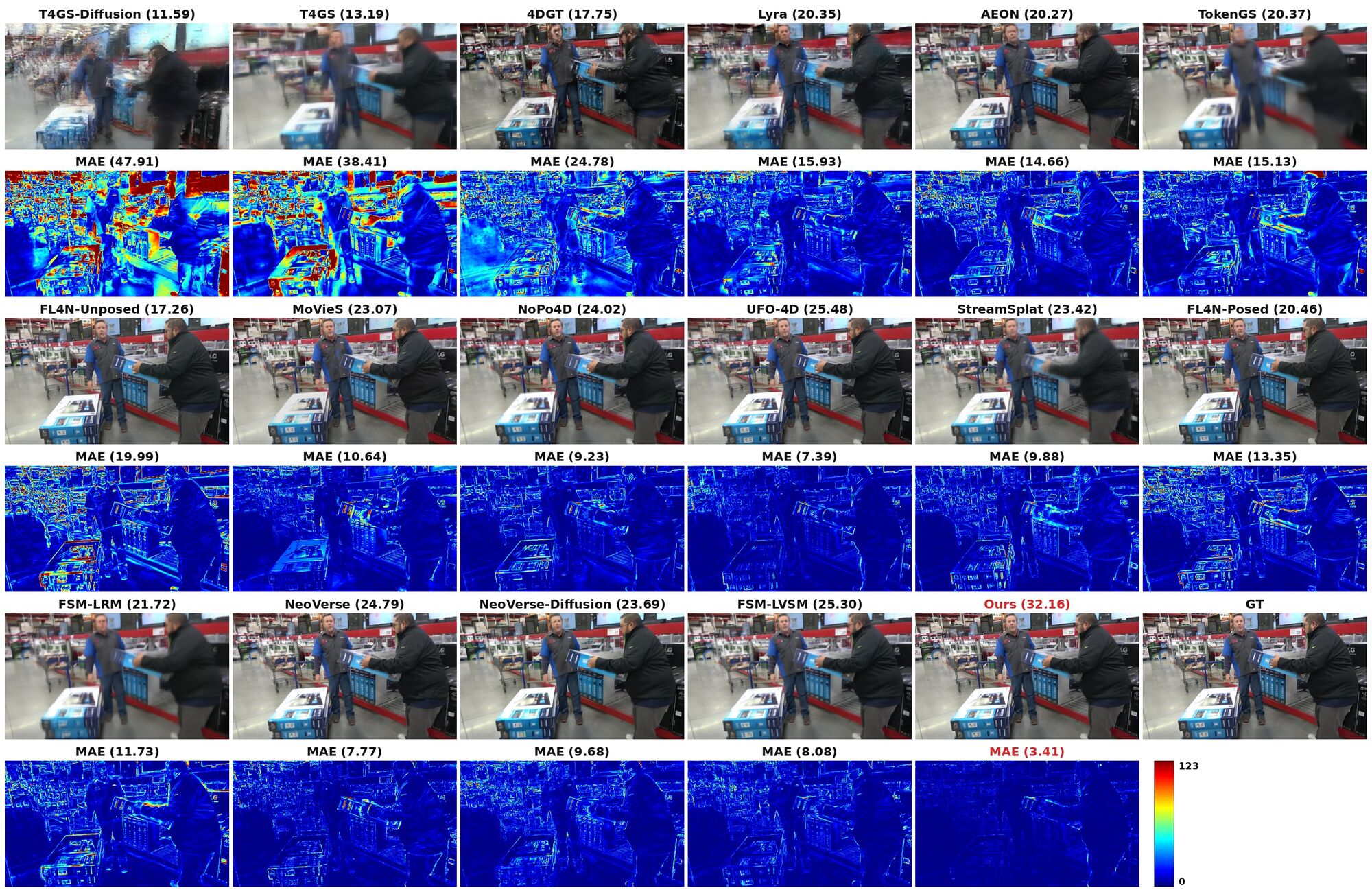}
    \caption{Qualitative renderings of all methods.}
\end{figure*}

\begin{figure*}[t]
    \centering
    \includegraphics[width=1.0\textwidth,height=0.98\textheight,keepaspectratio]{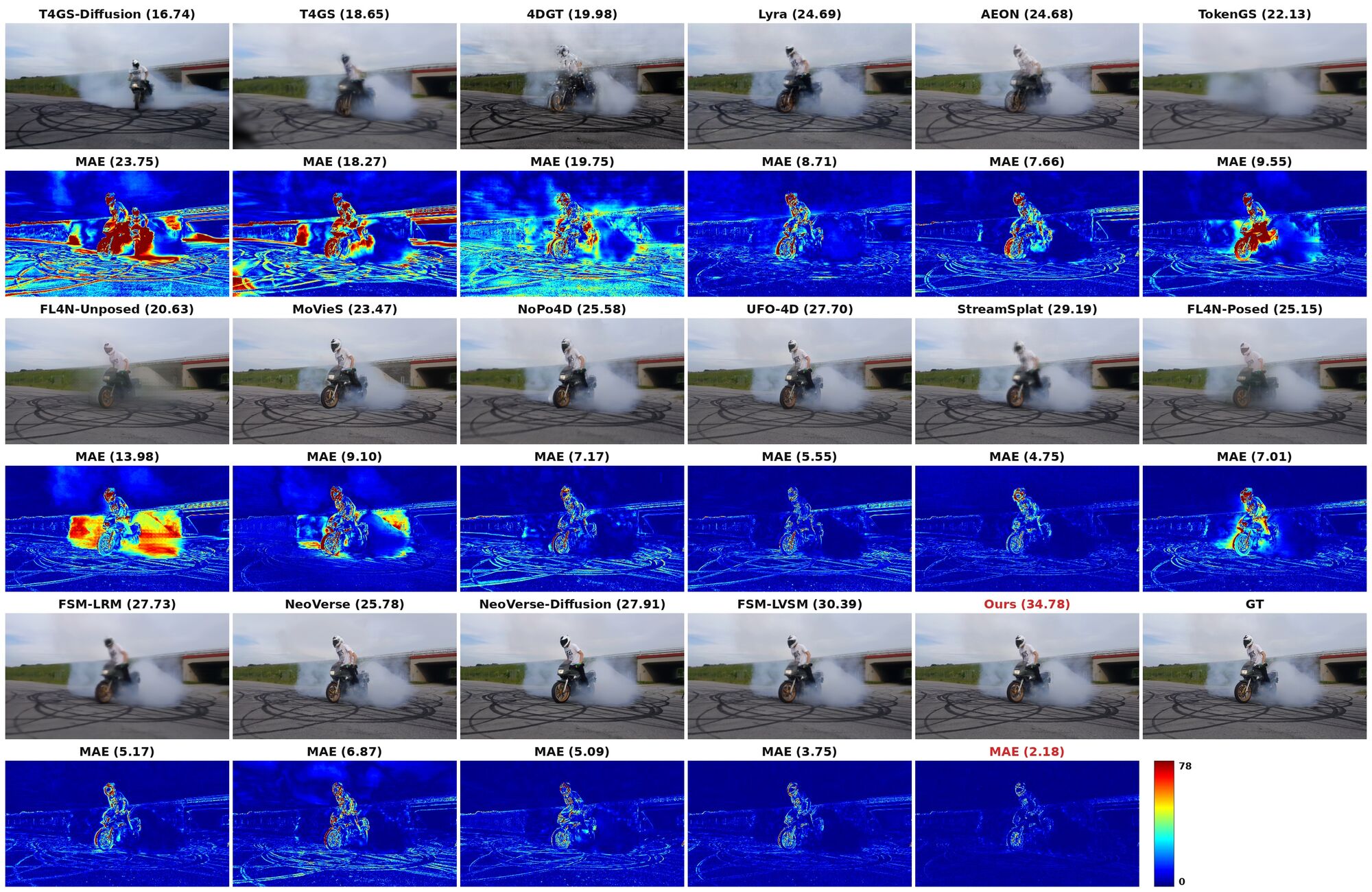}
    \caption{Qualitative renderings of all methods.}
\end{figure*}

\begin{figure*}[t]
    \centering
    \includegraphics[width=1.0\textwidth,height=0.98\textheight,keepaspectratio]{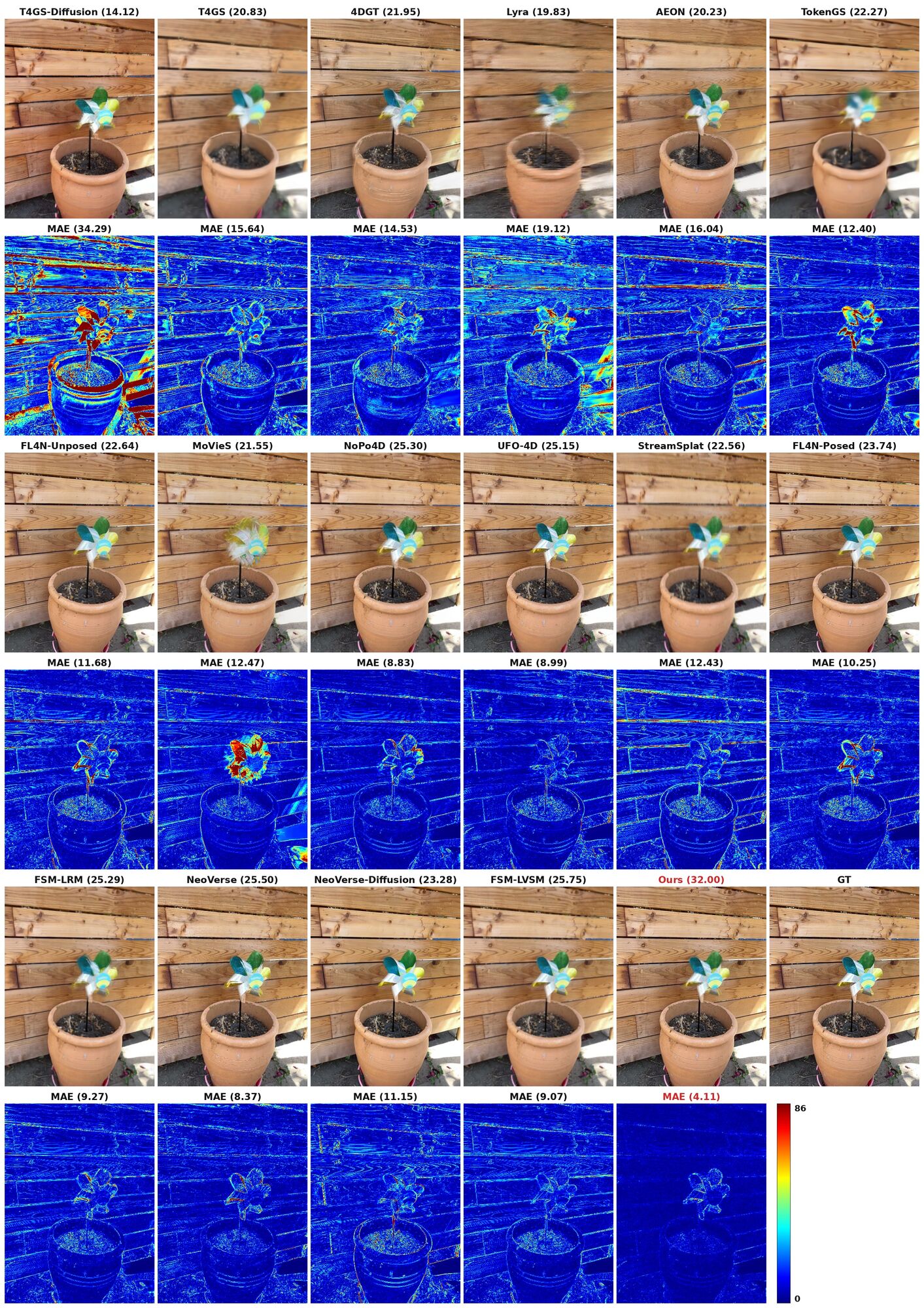}
    \caption{Qualitative renderings of all methods.}
\end{figure*}

\begin{figure*}[t]
    \centering
    \includegraphics[width=1.0\textwidth,height=0.98\textheight,keepaspectratio]{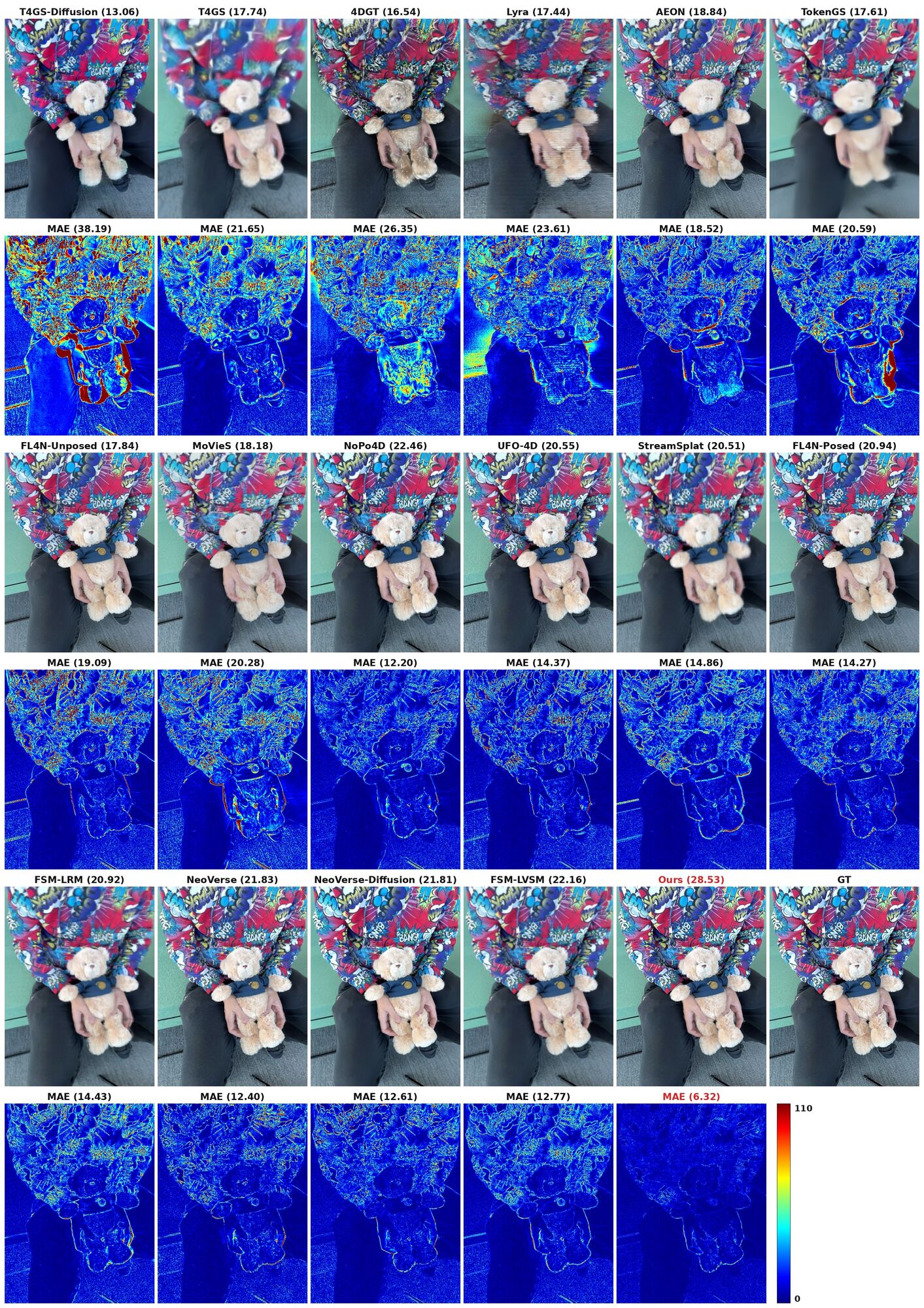}
    \caption{Qualitative renderings of all methods.}
\end{figure*}

\begin{figure*}[t]
    \centering
    \includegraphics[width=1.0\textwidth,height=0.98\textheight,keepaspectratio]{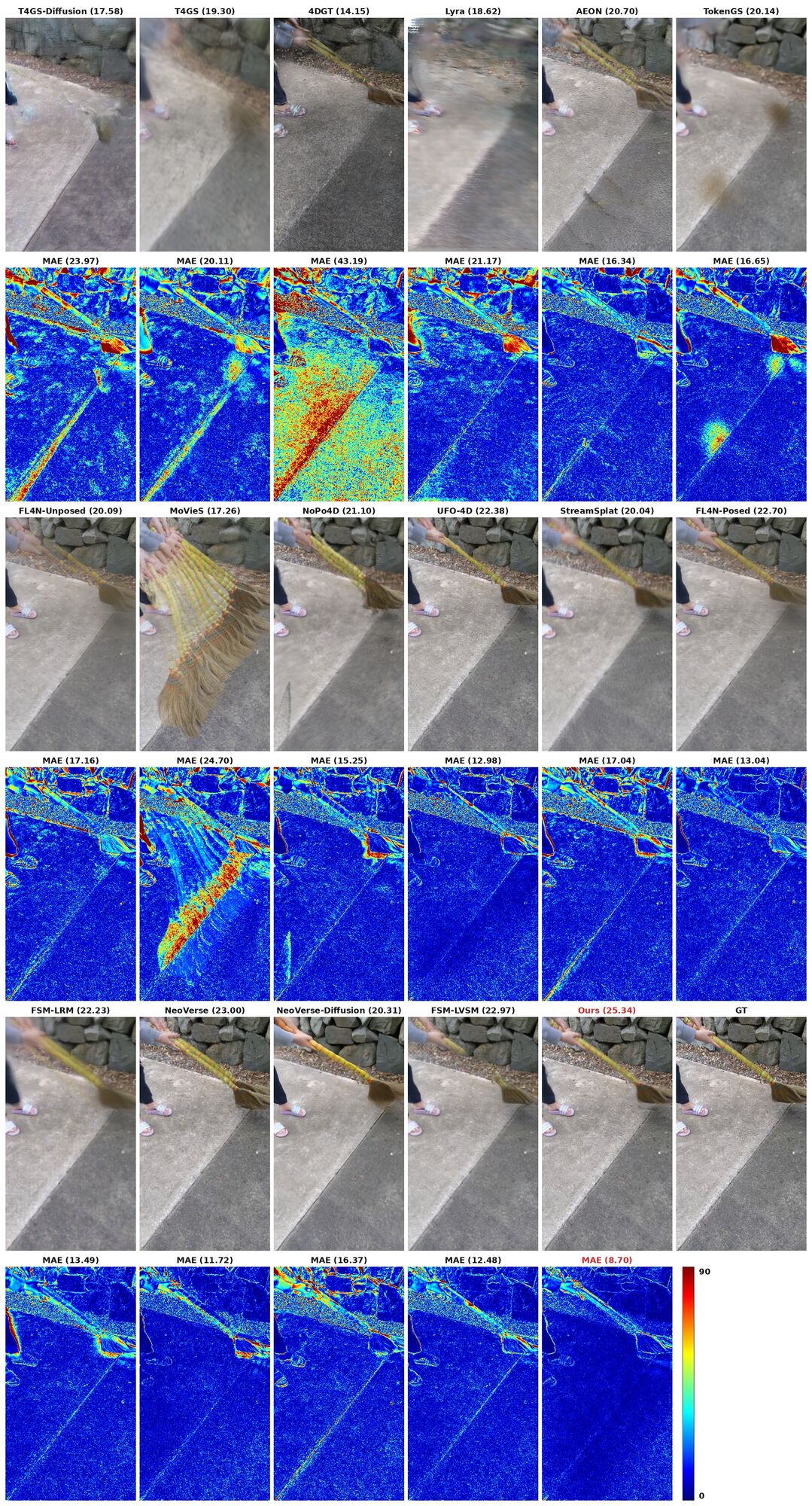}
    \caption{Qualitative renderings of all methods.}
\end{figure*}

\begin{figure*}[t]
    \centering
    \includegraphics[width=1.0\textwidth,height=0.98\textheight,keepaspectratio]{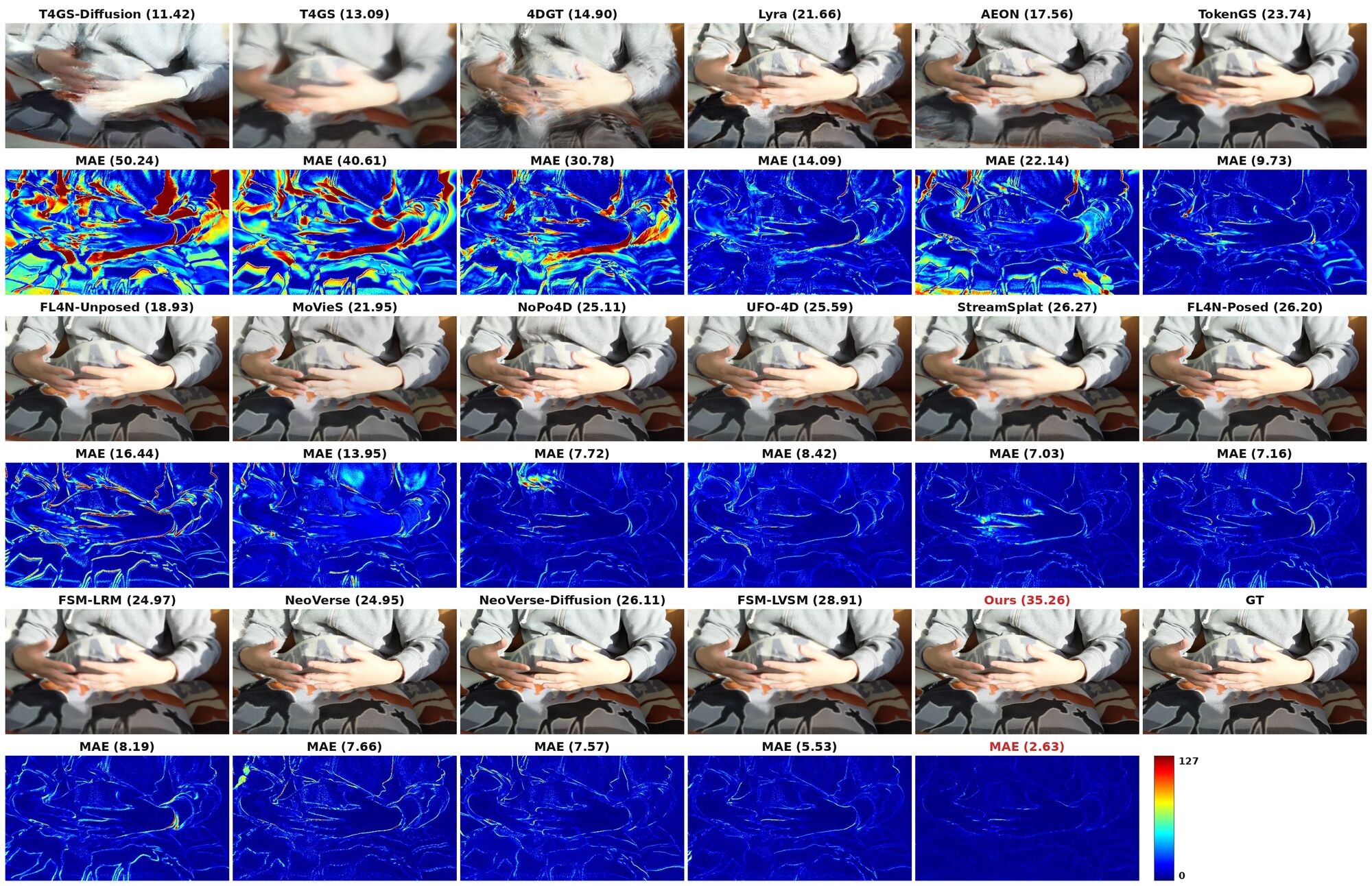}
    \caption{Qualitative renderings of all methods.}
\end{figure*}

\begin{figure*}[t]
    \centering
    \includegraphics[width=1.0\textwidth,height=0.98\textheight,keepaspectratio]{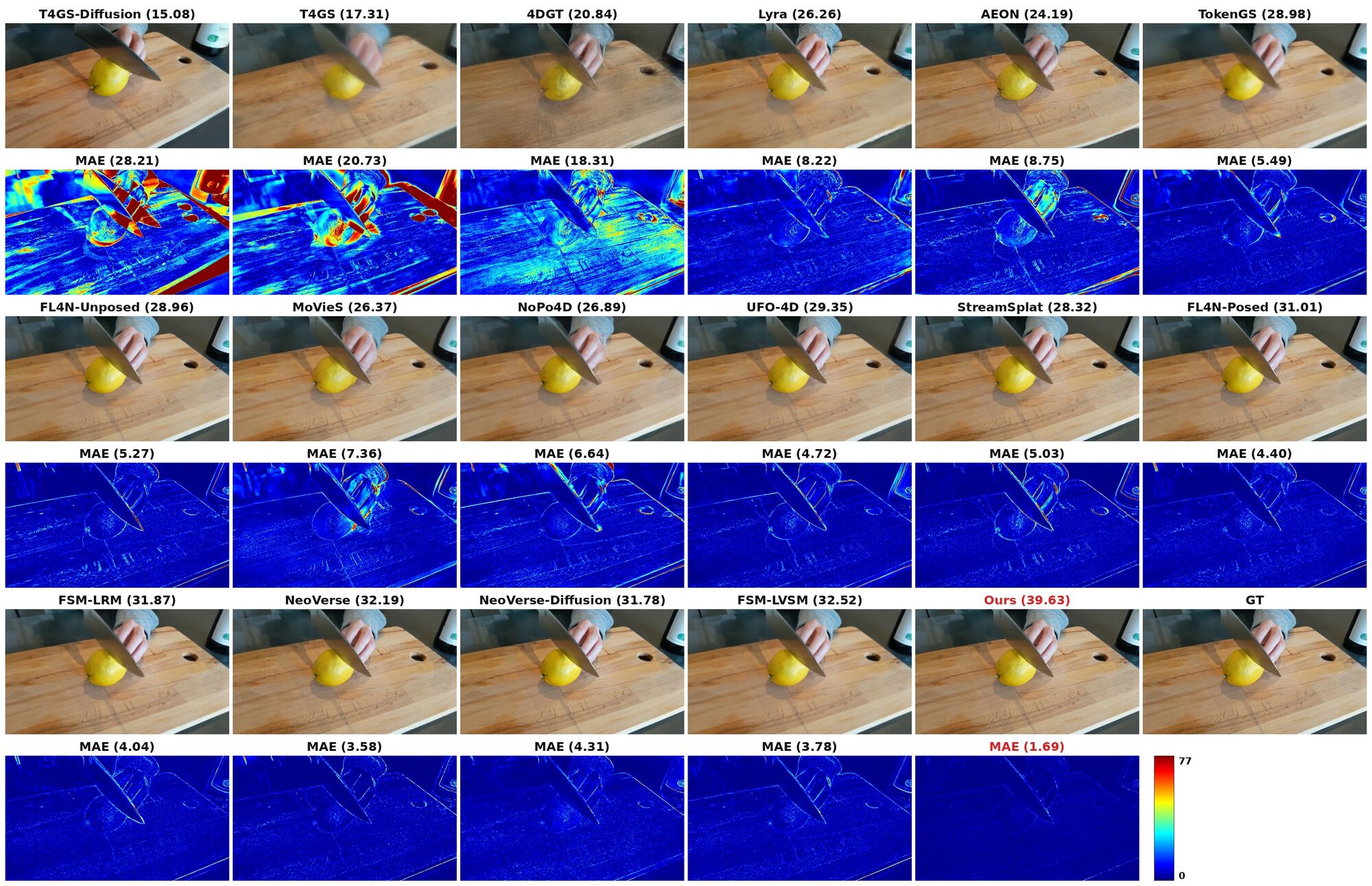}
    \caption{Qualitative renderings of all methods.}
\end{figure*}

\begin{figure*}[t]
    \centering
    \includegraphics[width=1.0\textwidth,height=0.98\textheight,keepaspectratio]{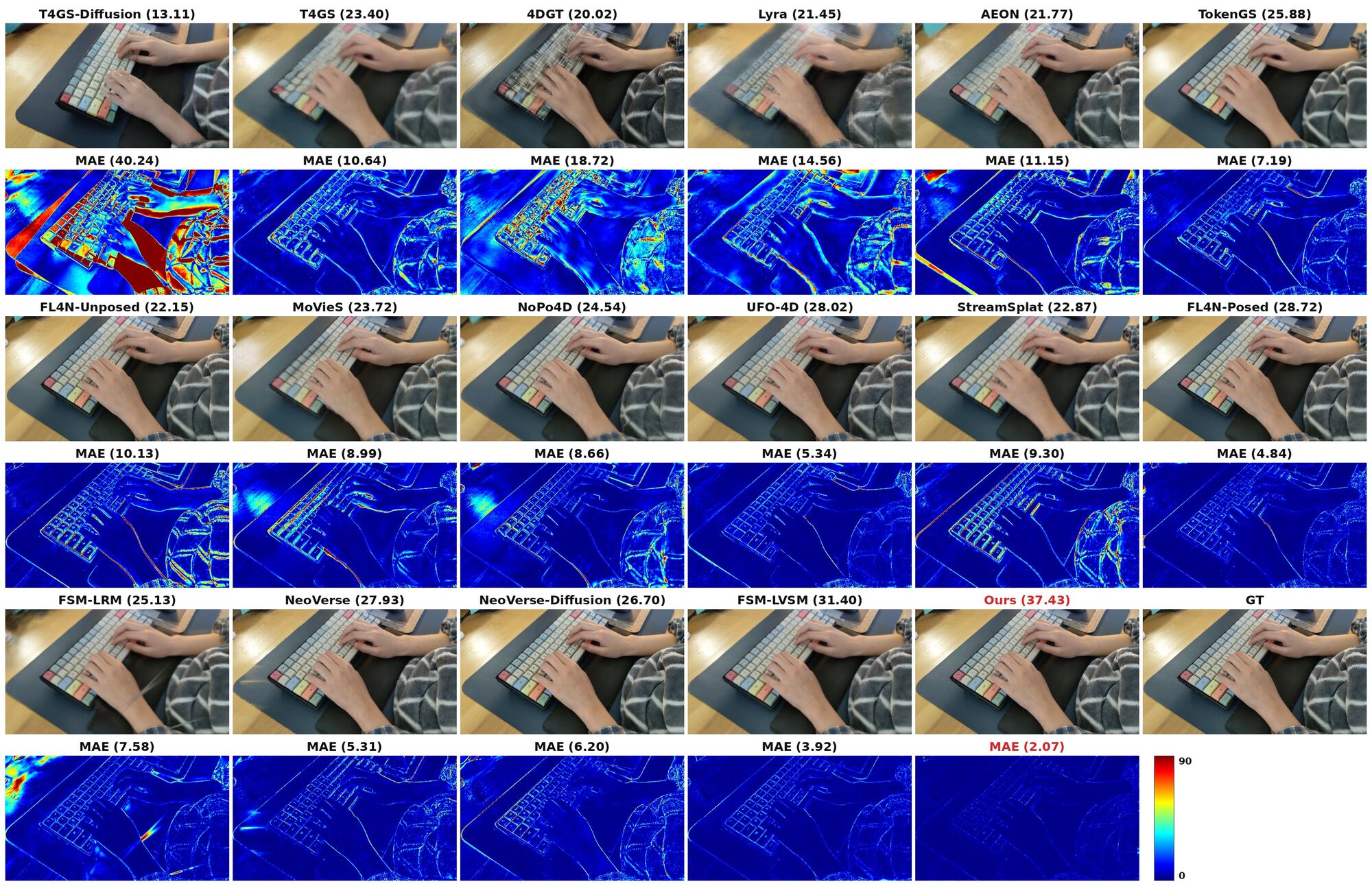}
    \caption{Qualitative renderings of all methods.}
\end{figure*}

\begin{figure*}[t]
    \centering
    \includegraphics[width=1.0\textwidth,height=0.98\textheight,keepaspectratio]{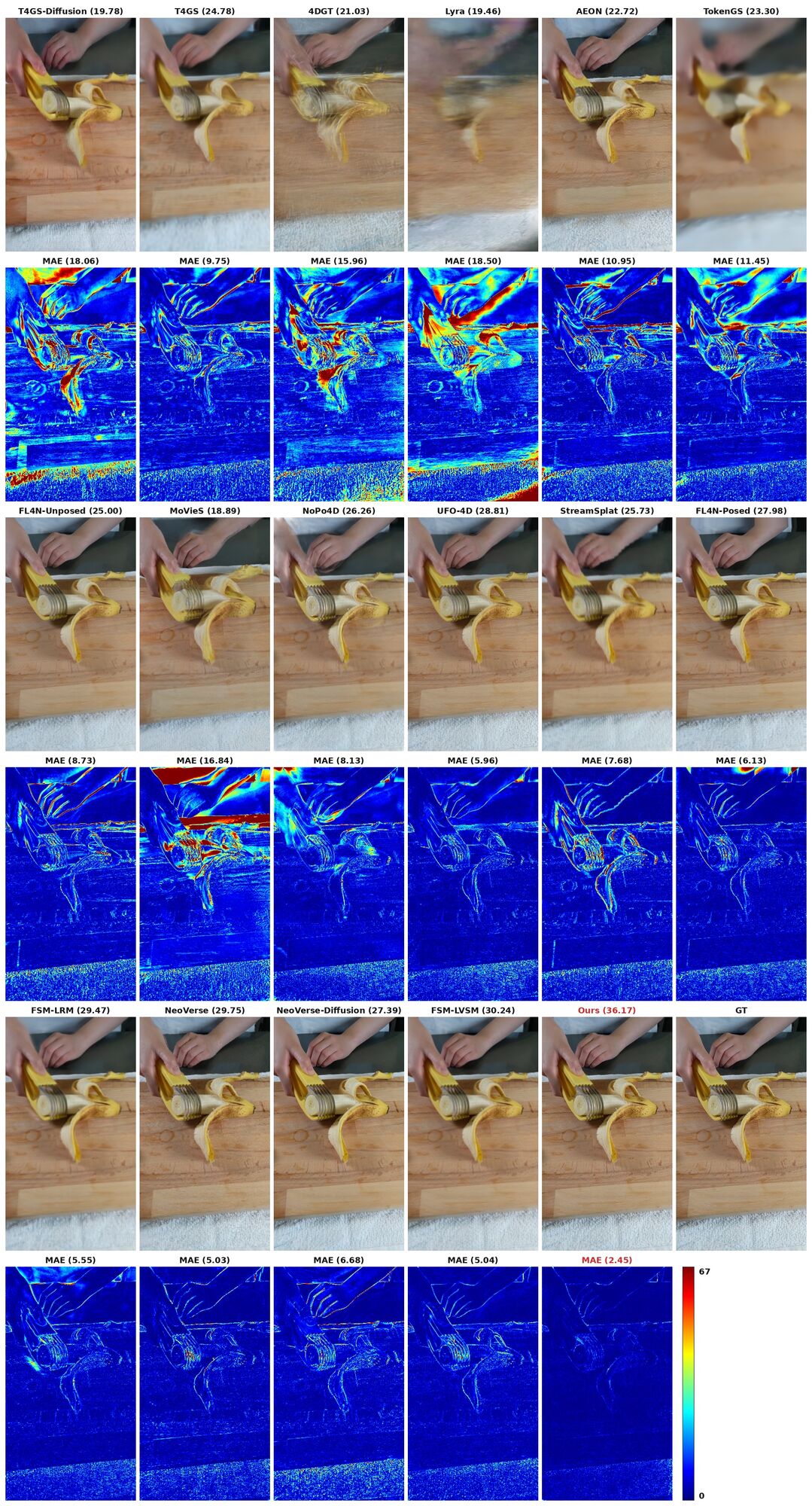}
    \caption{Qualitative renderings of all methods.}
\end{figure*}

\begin{figure*}[t]
    \centering
    \includegraphics[width=1.0\textwidth,height=0.98\textheight,keepaspectratio]{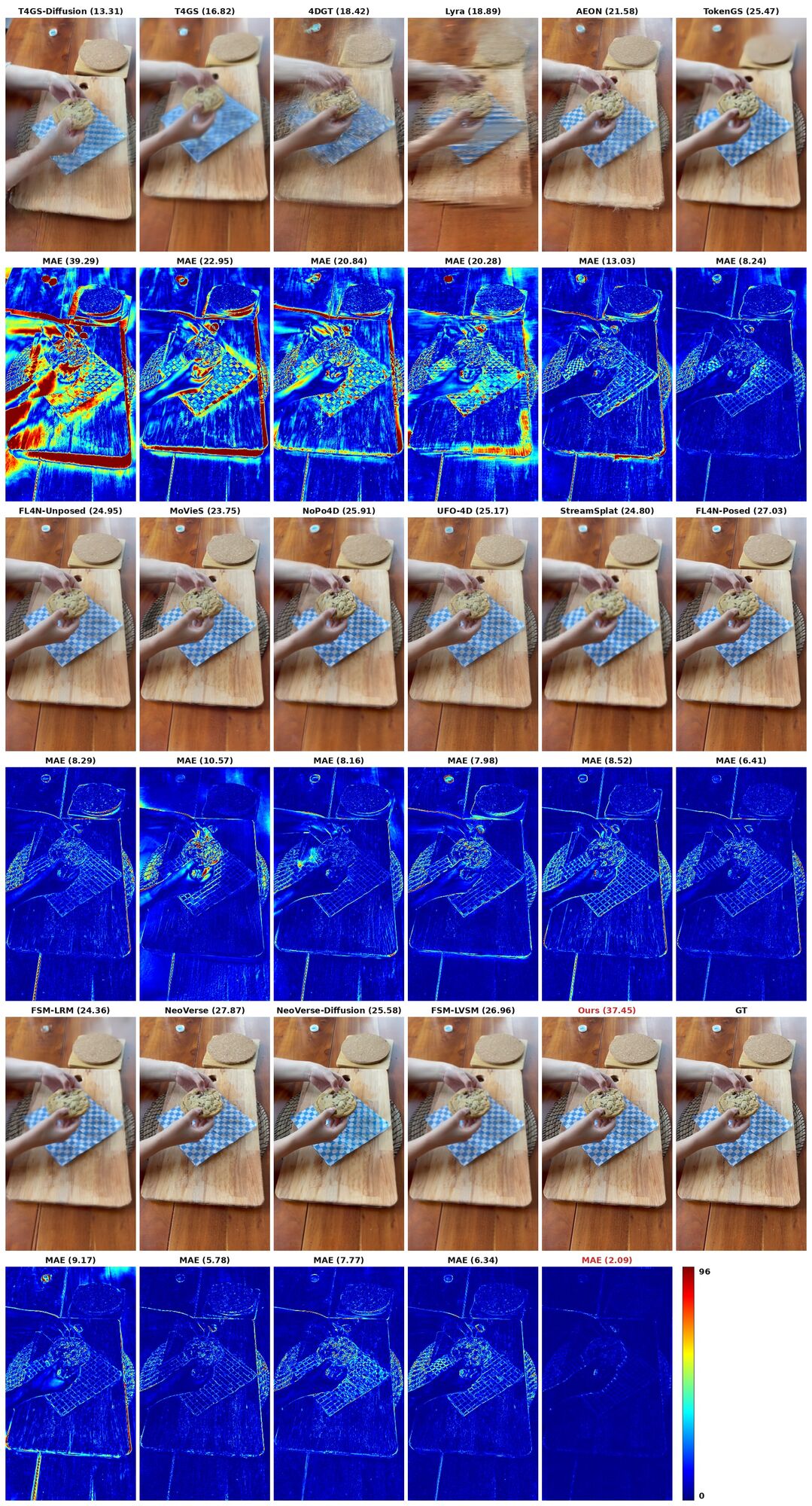}
    \caption{Qualitative renderings of all methods.}
\end{figure*}

\begin{figure*}[t]
    \centering
    \includegraphics[width=1.0\textwidth,height=0.98\textheight,keepaspectratio]{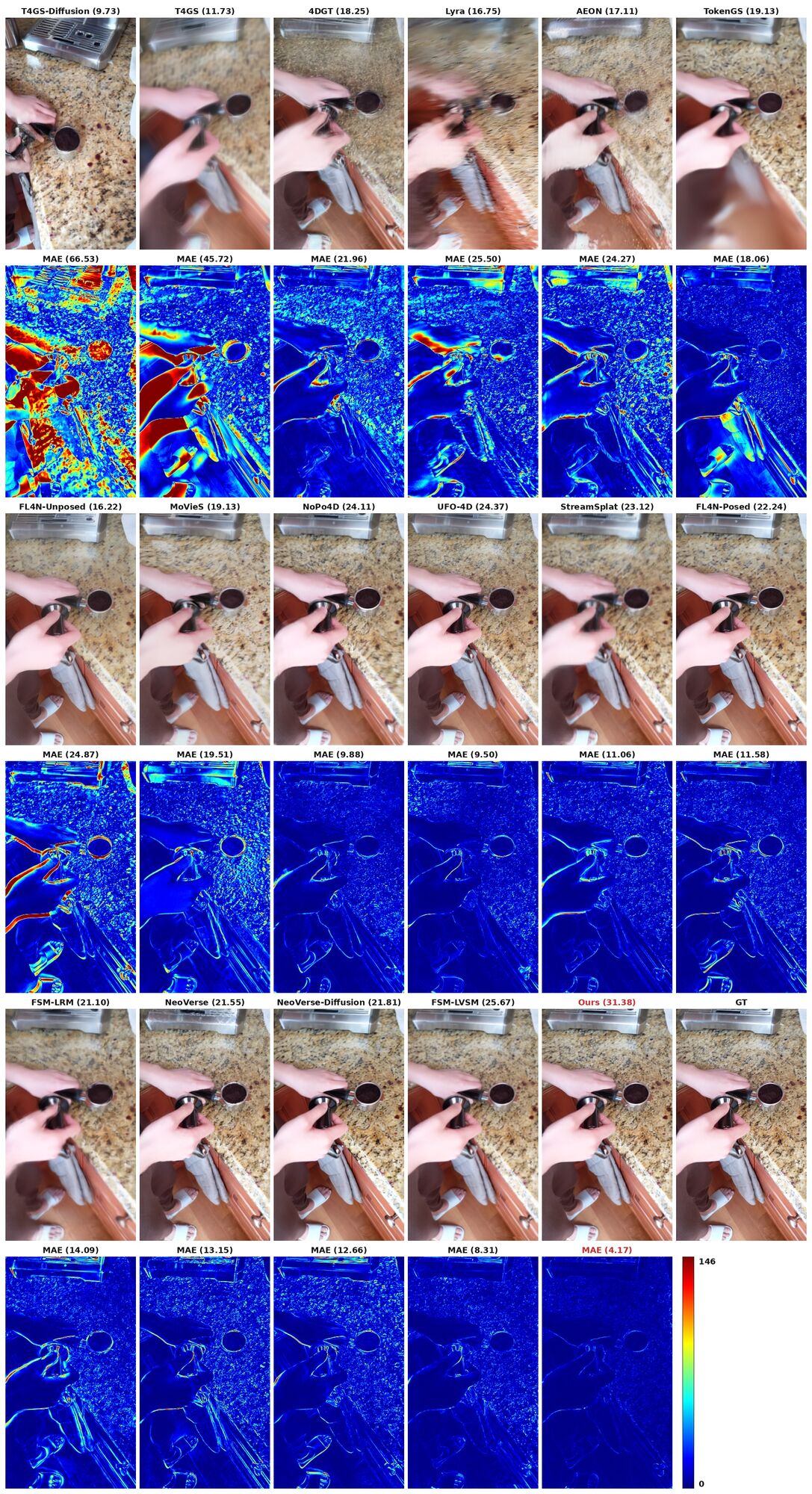}
    \caption{Qualitative renderings of all methods.}
\end{figure*}

\begin{figure*}[t]
    \centering
    \includegraphics[width=1.0\textwidth,height=0.98\textheight,keepaspectratio]{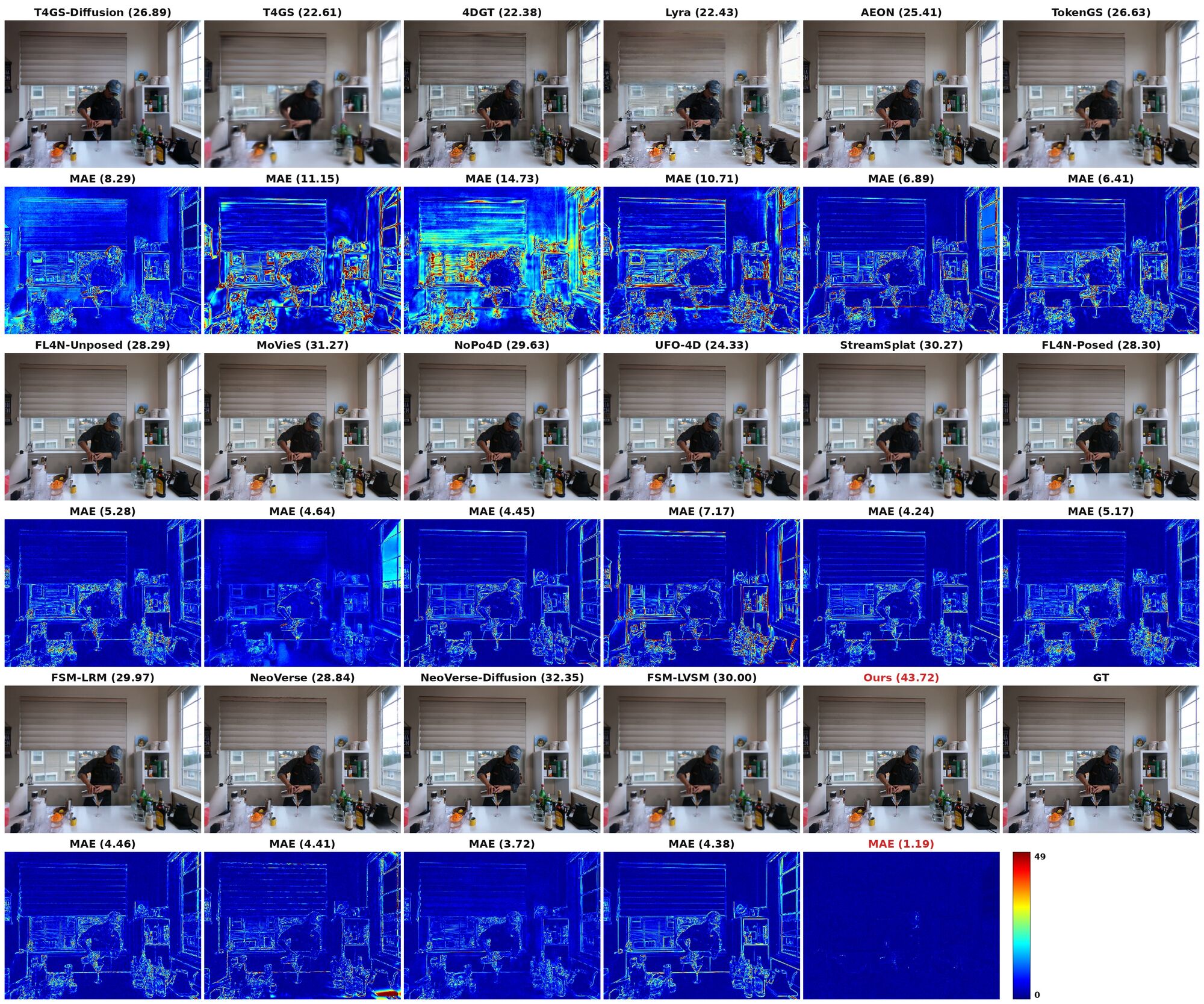}
    \caption{Qualitative renderings of all methods.}
\end{figure*}

\begin{figure*}[t]
    \centering
    \includegraphics[width=1.0\textwidth,height=0.98\textheight,keepaspectratio]{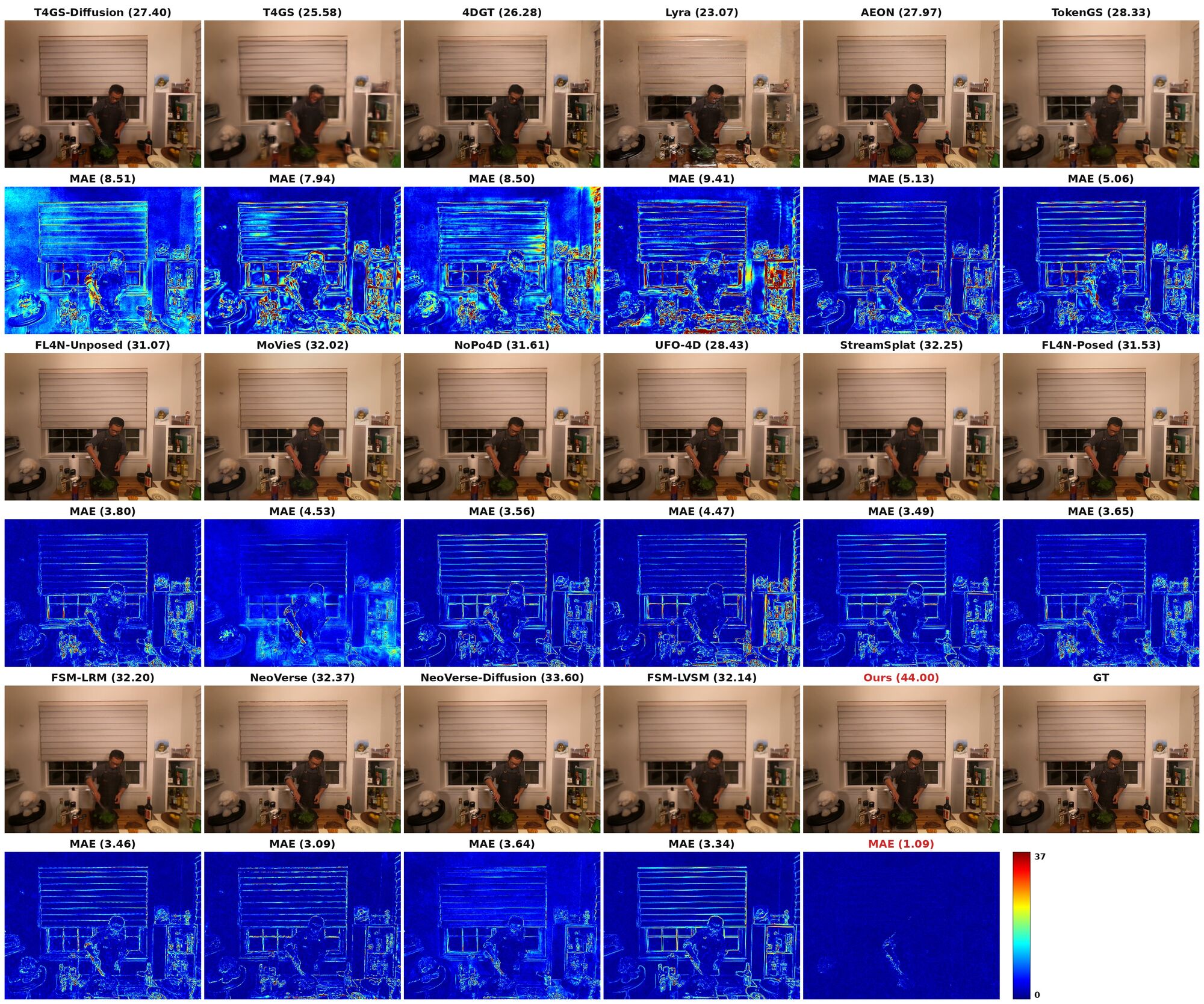}
    \caption{Qualitative renderings of all methods.}
\end{figure*}

\begin{figure*}[t]
    \centering
    \includegraphics[width=1.0\textwidth,height=0.98\textheight,keepaspectratio]{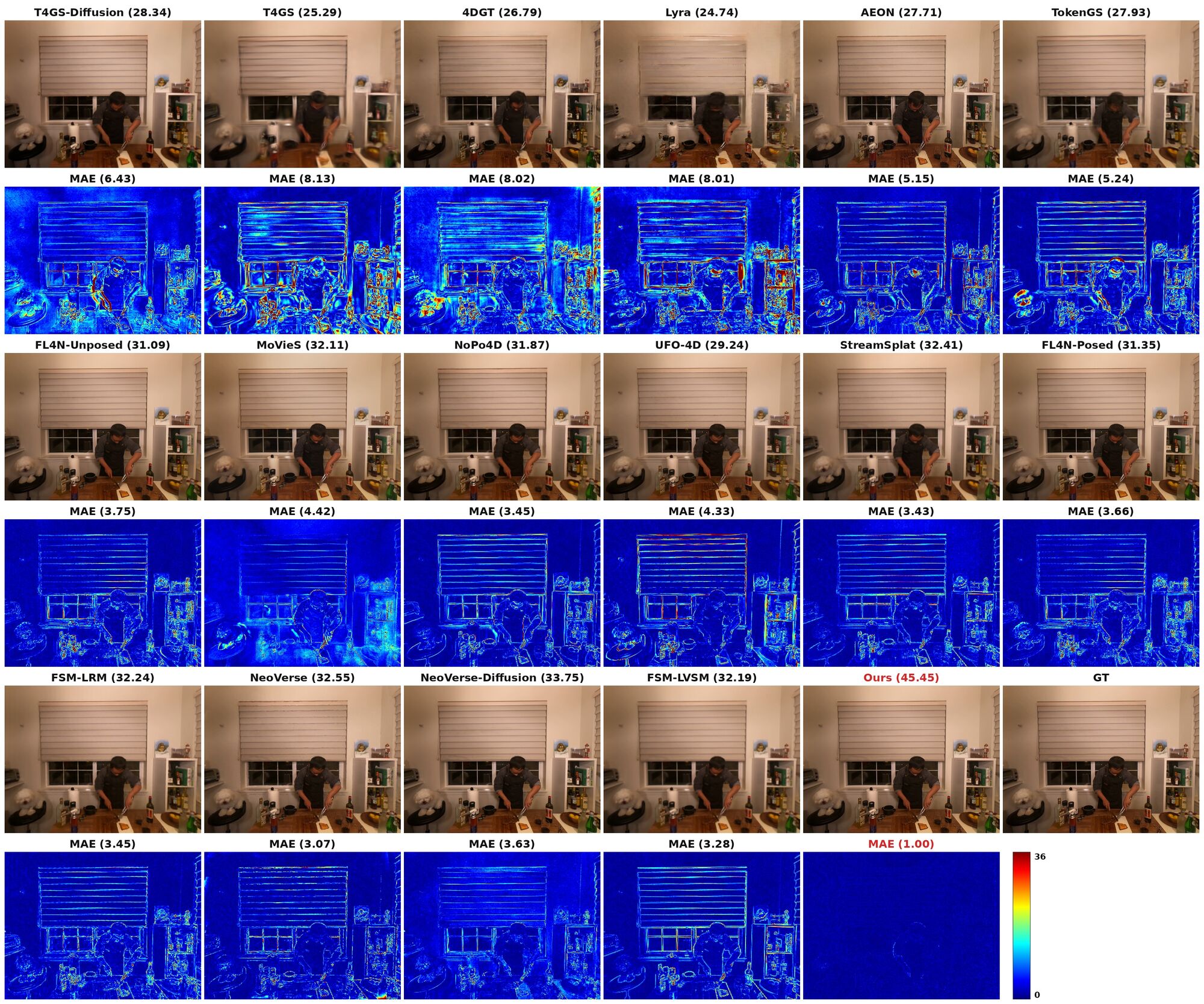}
    \caption{Qualitative renderings of all methods.}
\end{figure*}

\begin{figure*}[t]
    \centering
    \includegraphics[width=1.0\textwidth,height=0.98\textheight,keepaspectratio]{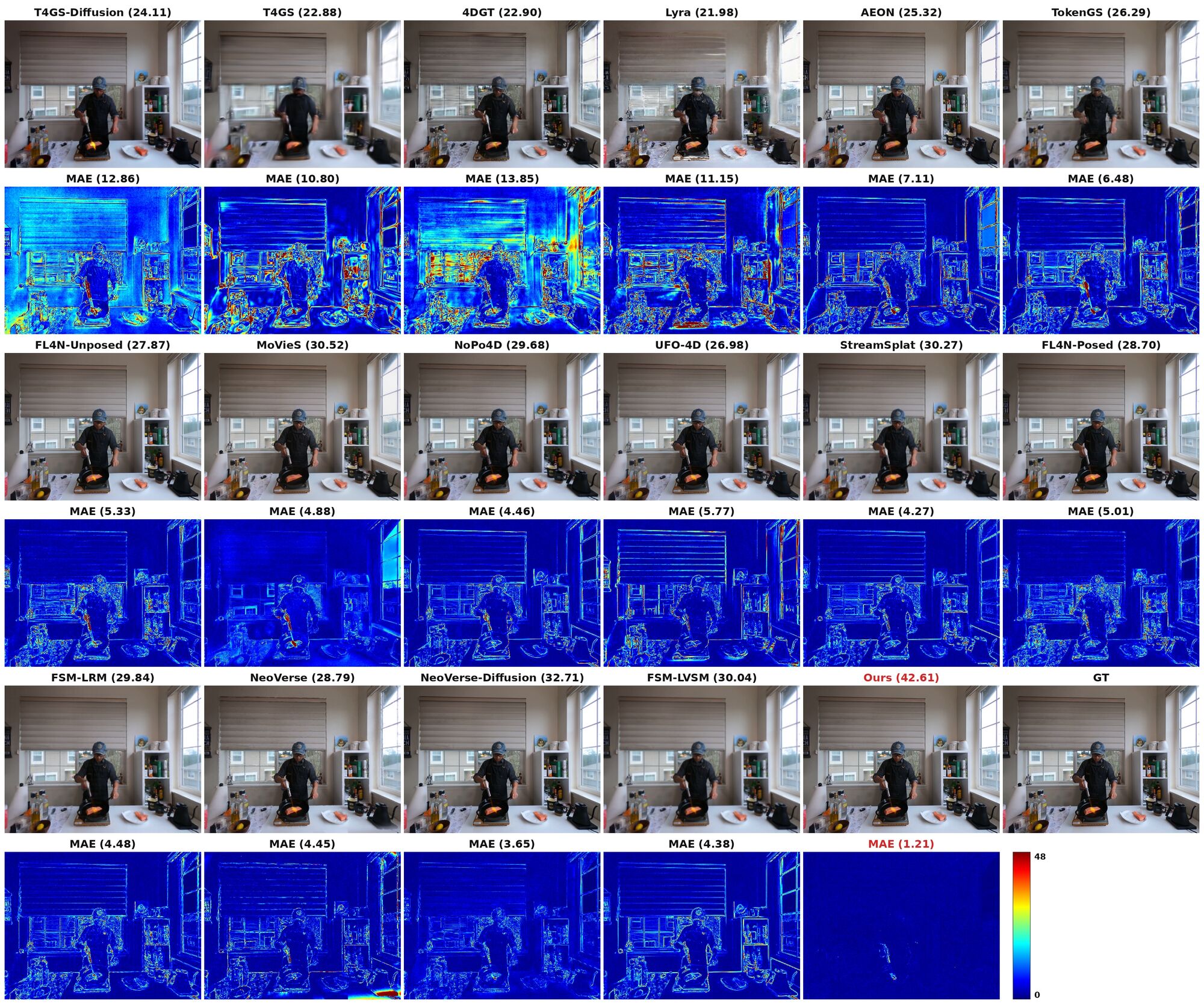}
    \caption{Qualitative renderings of all methods.}
\end{figure*}

\begin{figure*}[t]
    \centering
    \includegraphics[width=1.0\textwidth,height=0.98\textheight,keepaspectratio]{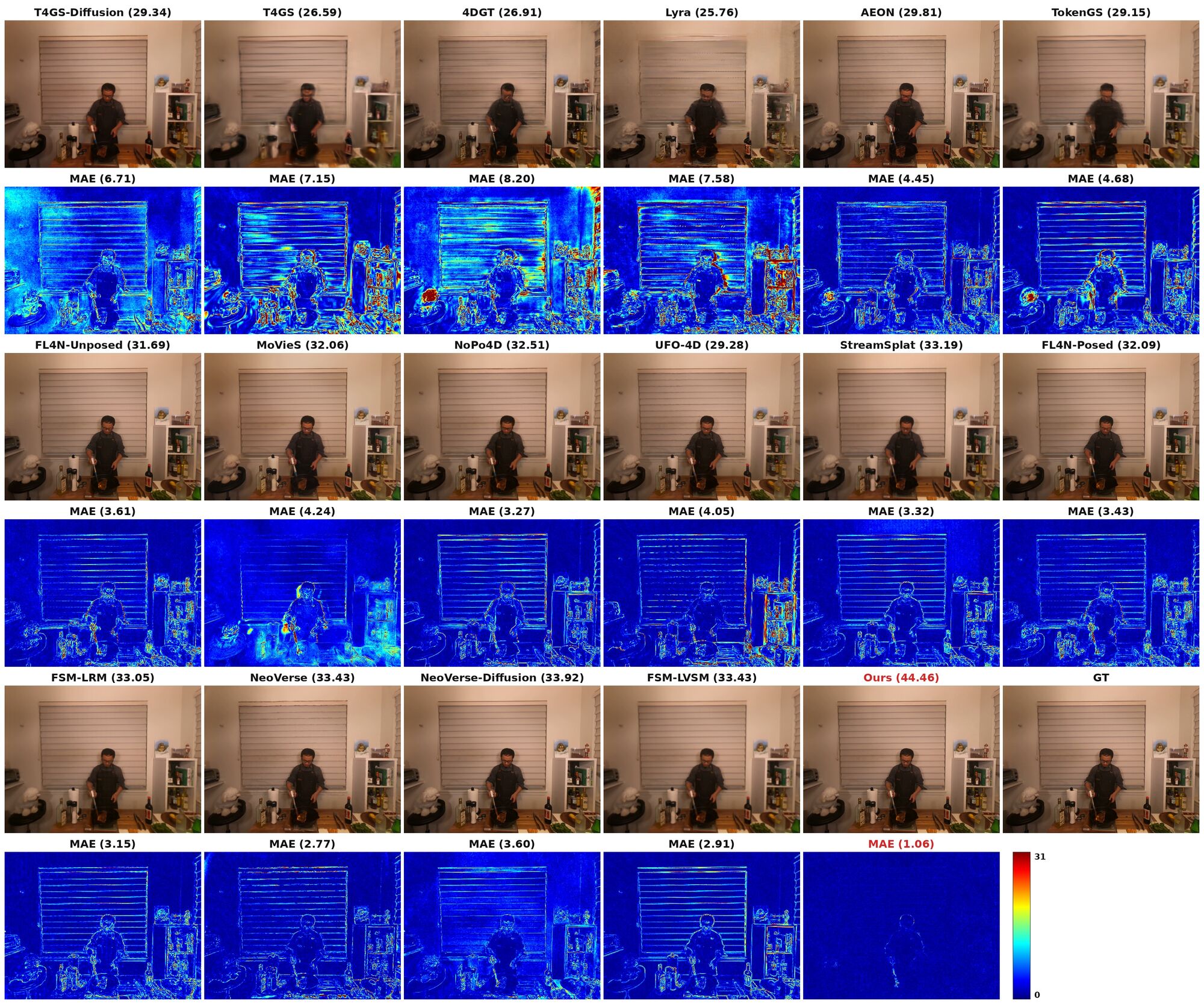}
    \caption{Qualitative renderings of all methods.}
\end{figure*}

\begin{figure*}[t]
    \centering
    \includegraphics[width=1.0\textwidth,height=0.98\textheight,keepaspectratio]{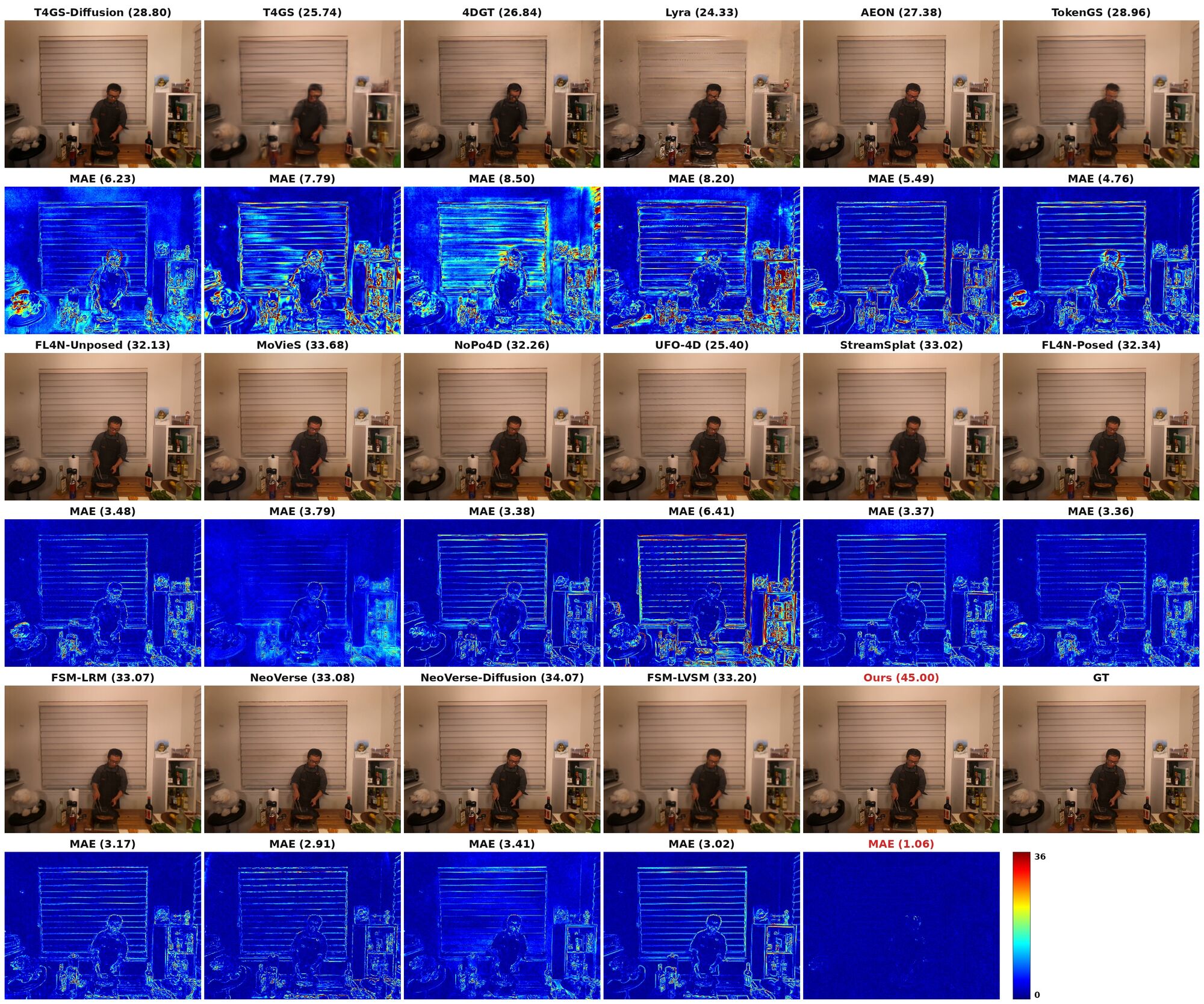}
    \caption{Qualitative renderings of all methods.}
\end{figure*}

\begin{figure*}[t]
    \centering
    \includegraphics[width=1.0\textwidth,height=0.98\textheight,keepaspectratio]{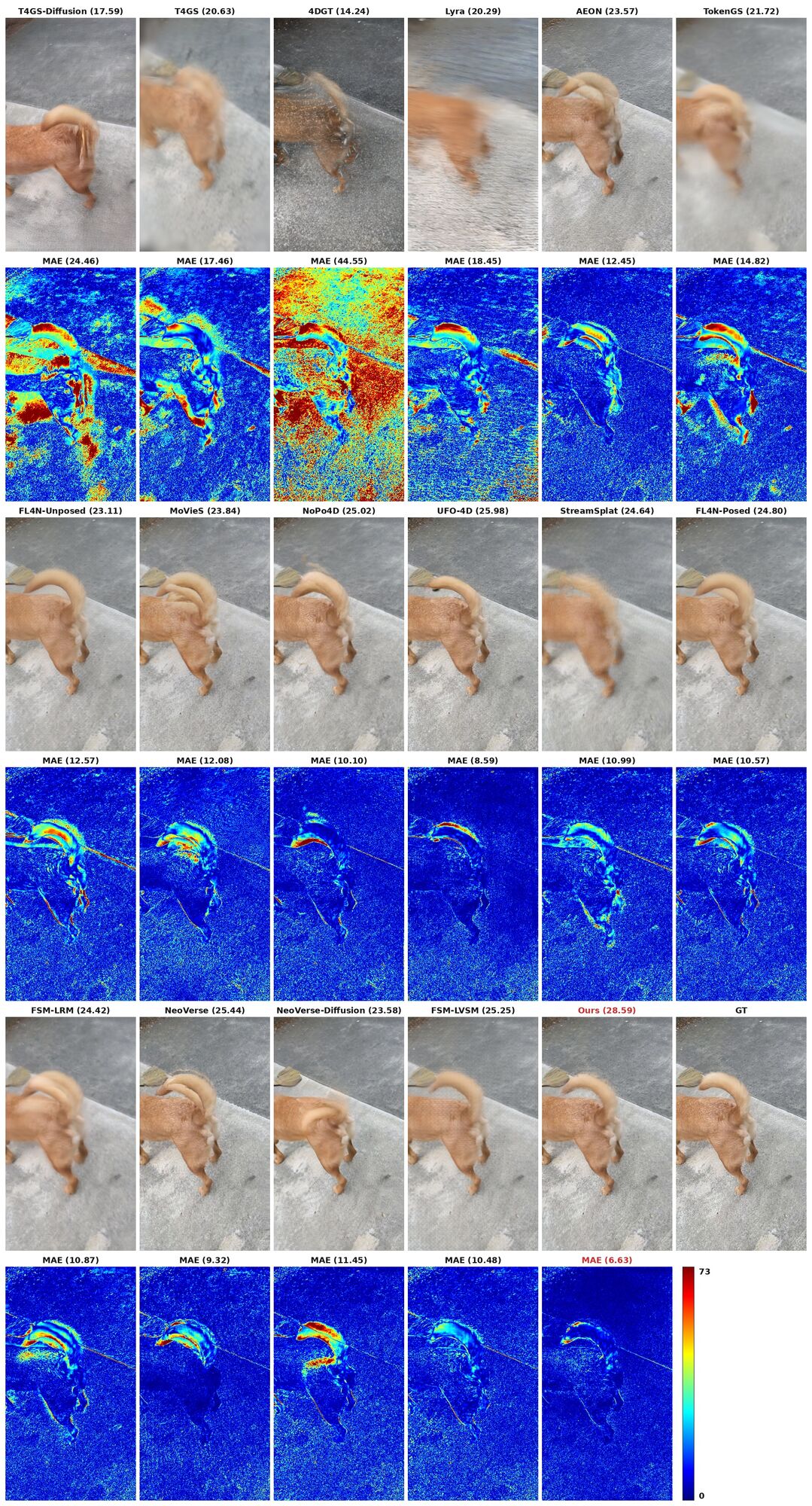}
    \caption{Qualitative renderings of all methods.}
\end{figure*}

\begin{figure*}[t]
    \centering
    \includegraphics[width=1.0\textwidth,height=0.98\textheight,keepaspectratio]{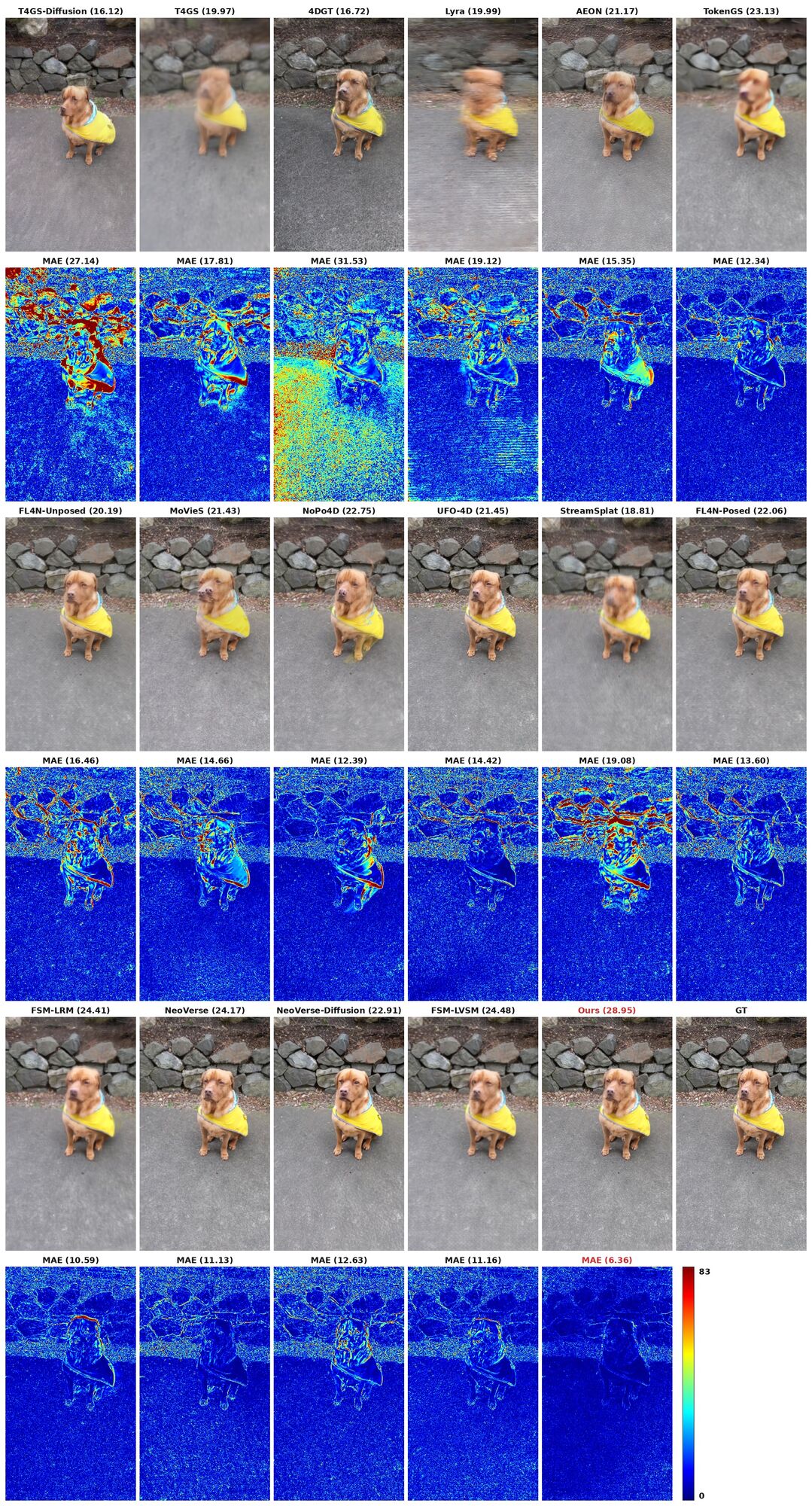}
    \caption{Qualitative renderings of all methods.}
\end{figure*}

\begin{figure*}[t]
    \centering
    \includegraphics[width=1.0\textwidth,height=0.98\textheight,keepaspectratio]{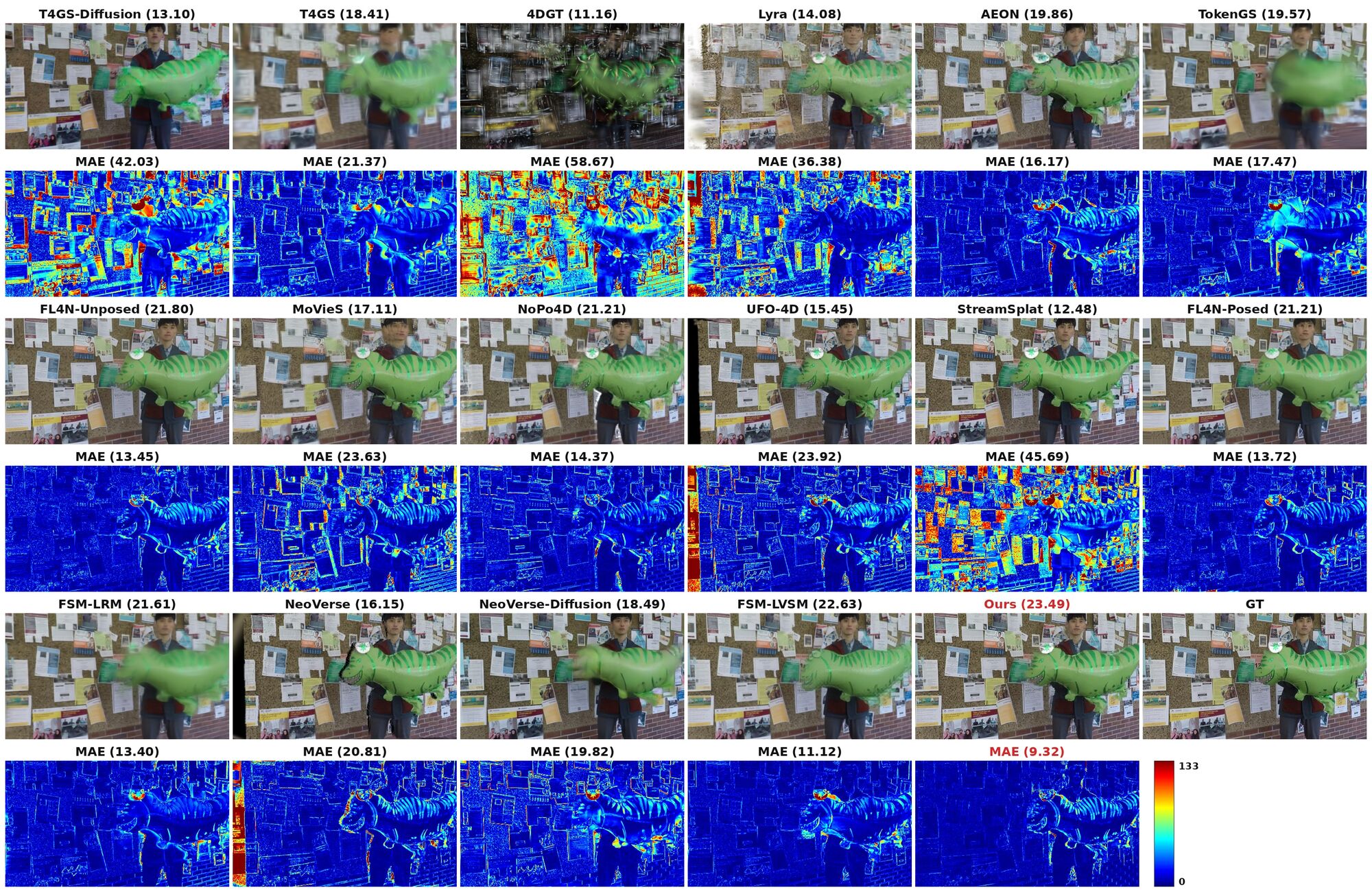}
    \caption{Qualitative renderings of all methods.}
\end{figure*}

\begin{figure*}[t]
    \centering
    \includegraphics[width=1.0\textwidth,height=0.98\textheight,keepaspectratio]{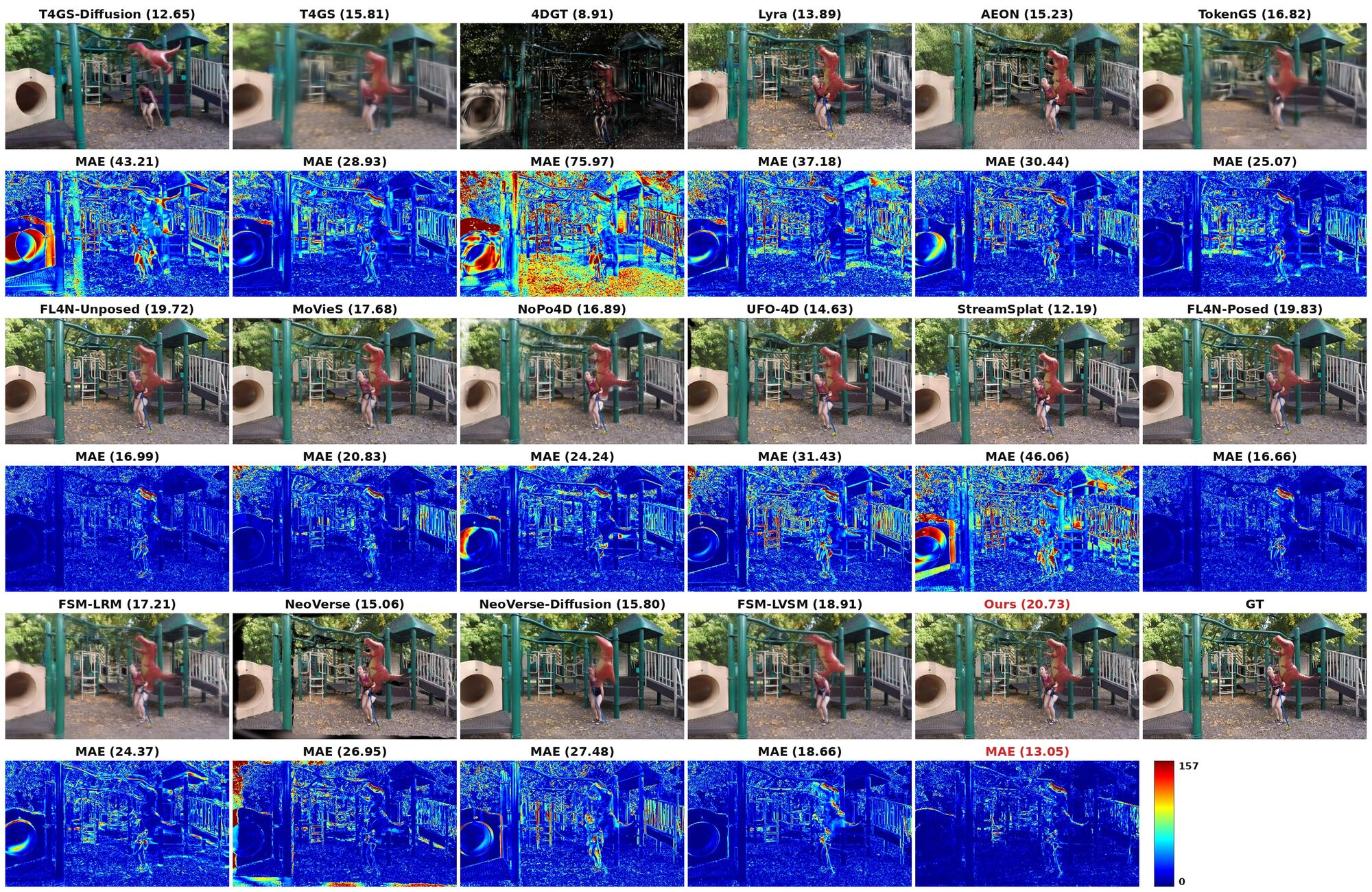}
    \caption{Qualitative renderings of all methods.}
\end{figure*}

\begin{figure*}[t]
    \centering
    \includegraphics[width=1.0\textwidth,height=0.98\textheight,keepaspectratio]{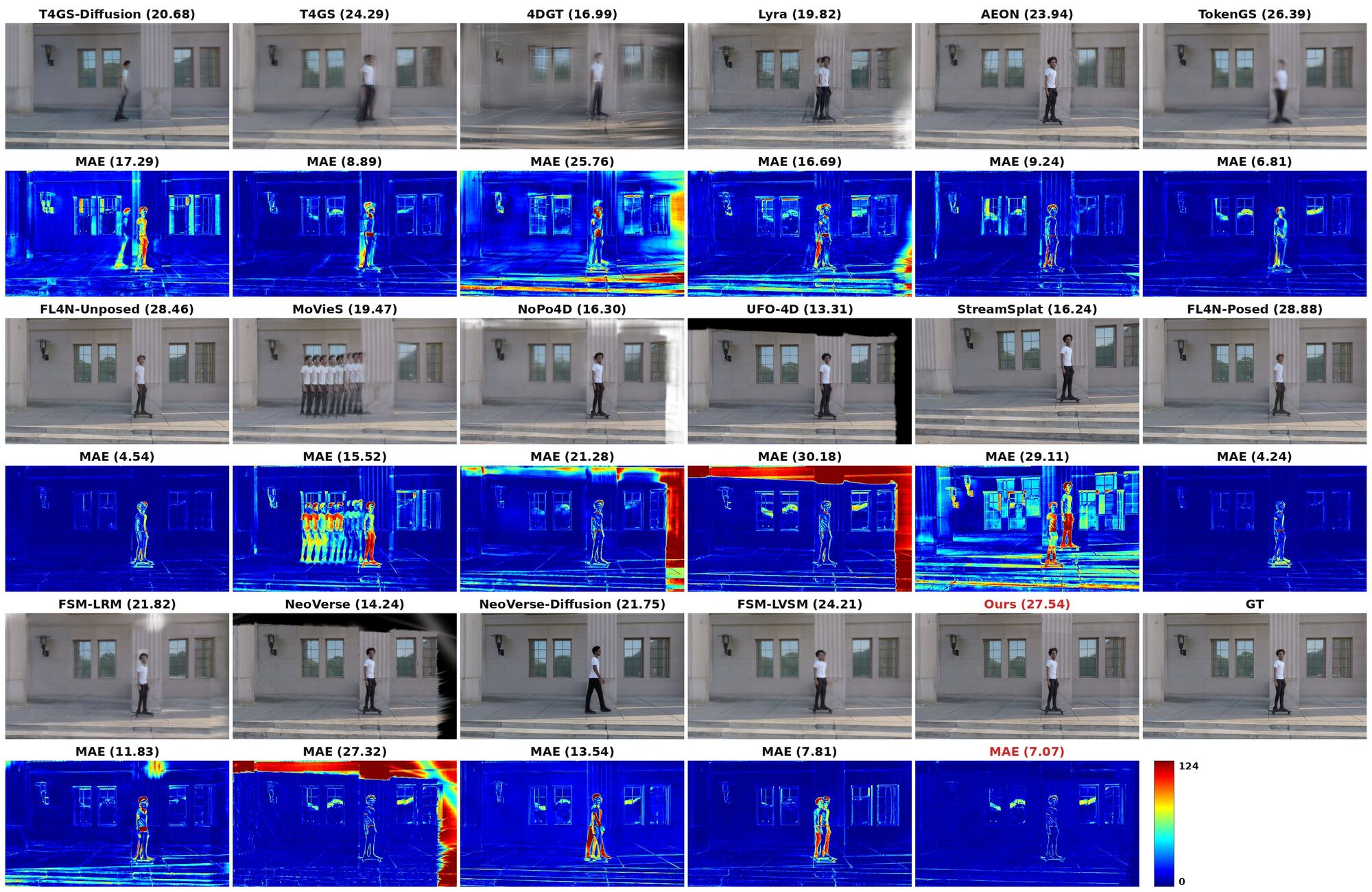}
    \caption{Qualitative renderings of all methods.}
\end{figure*}

\begin{figure*}[t]
    \centering
    \includegraphics[width=1.0\textwidth,height=0.98\textheight,keepaspectratio]{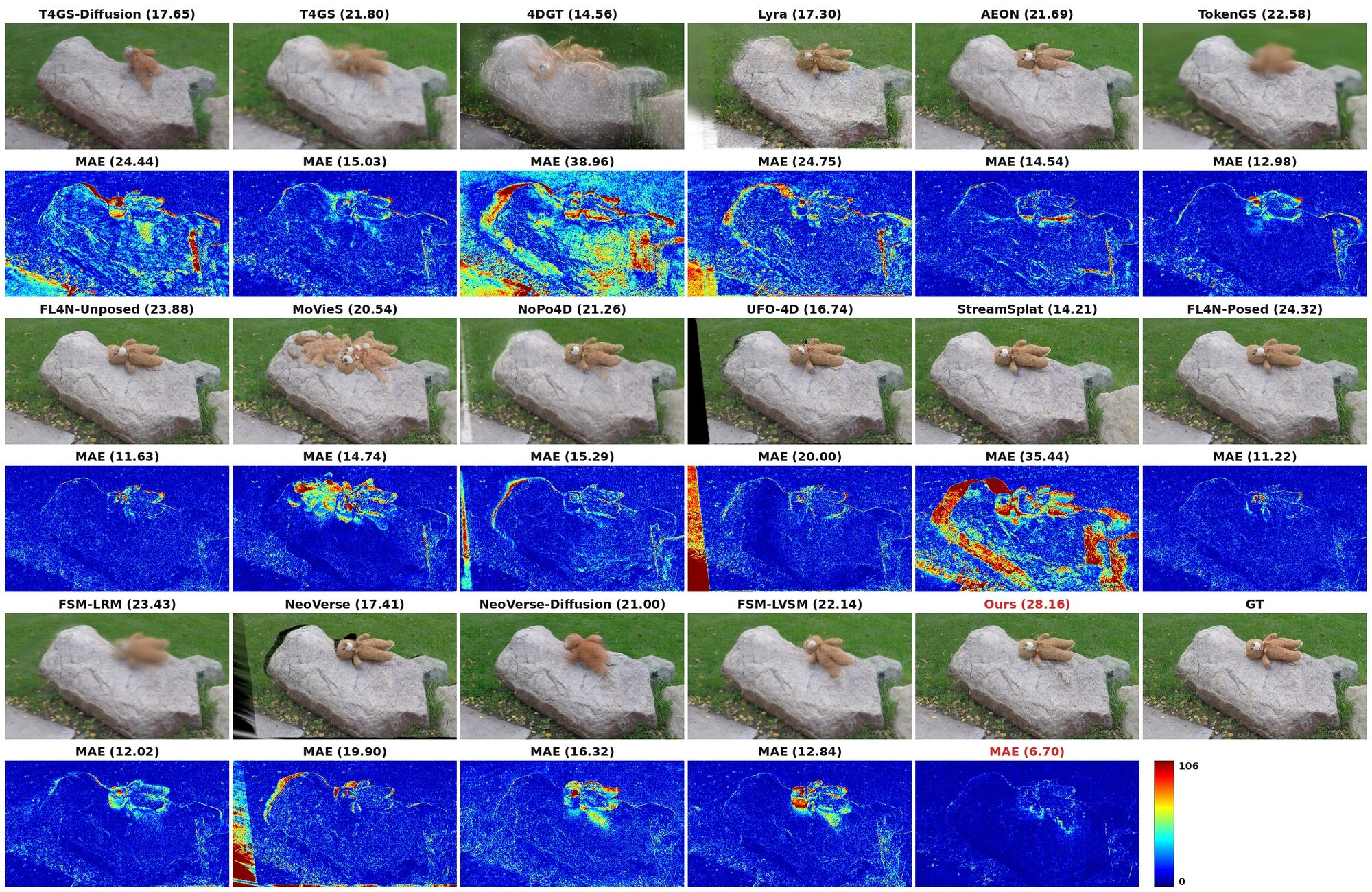}
    \caption{Qualitative renderings of all methods.}
\end{figure*}

\begin{figure*}[t]
    \centering
    \includegraphics[width=1.0\textwidth,height=0.98\textheight,keepaspectratio]{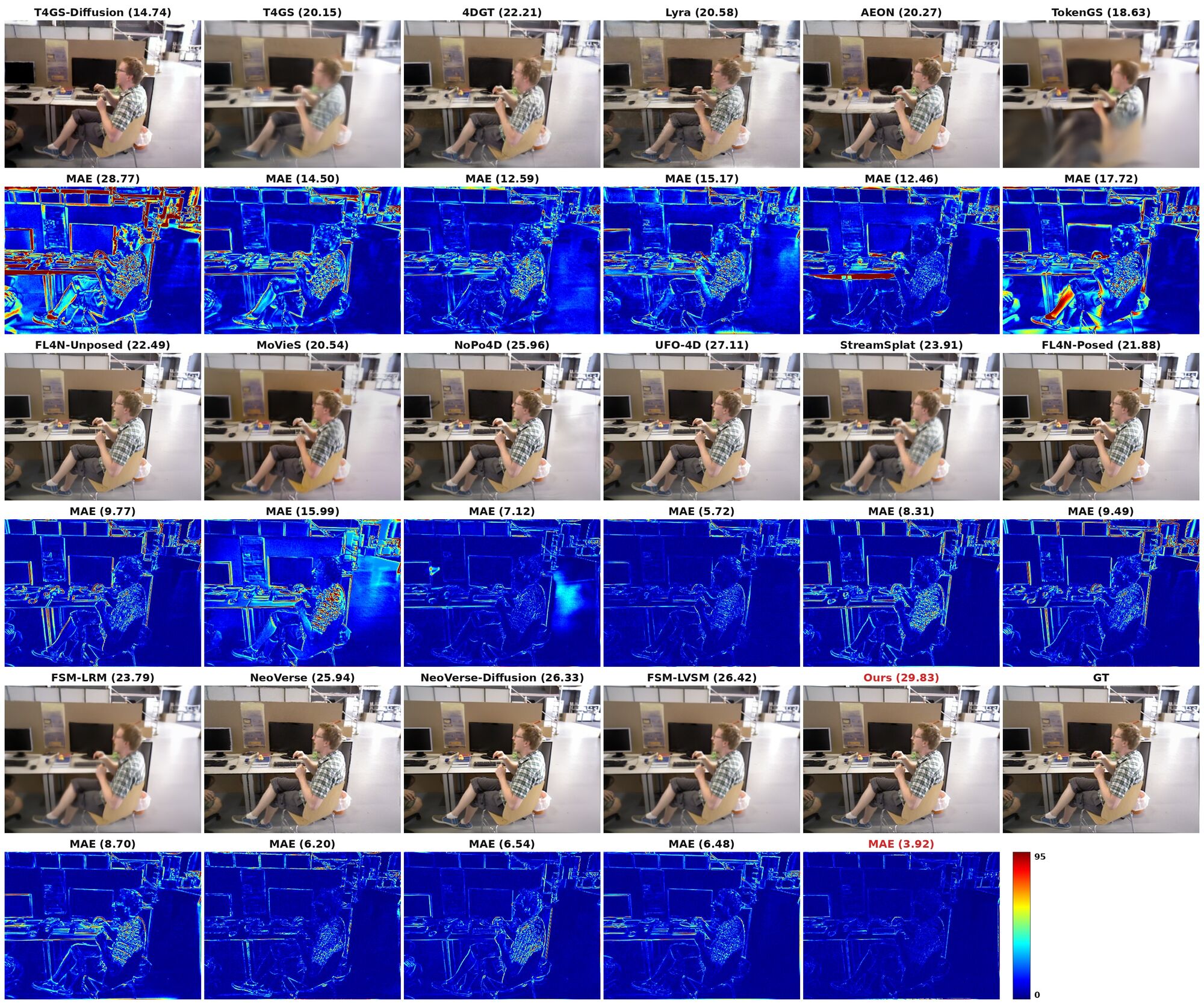}
    \caption{Qualitative renderings of all methods.}
\end{figure*}

\begin{figure*}[t]
    \centering
    \includegraphics[width=1.0\textwidth,height=0.98\textheight,keepaspectratio]{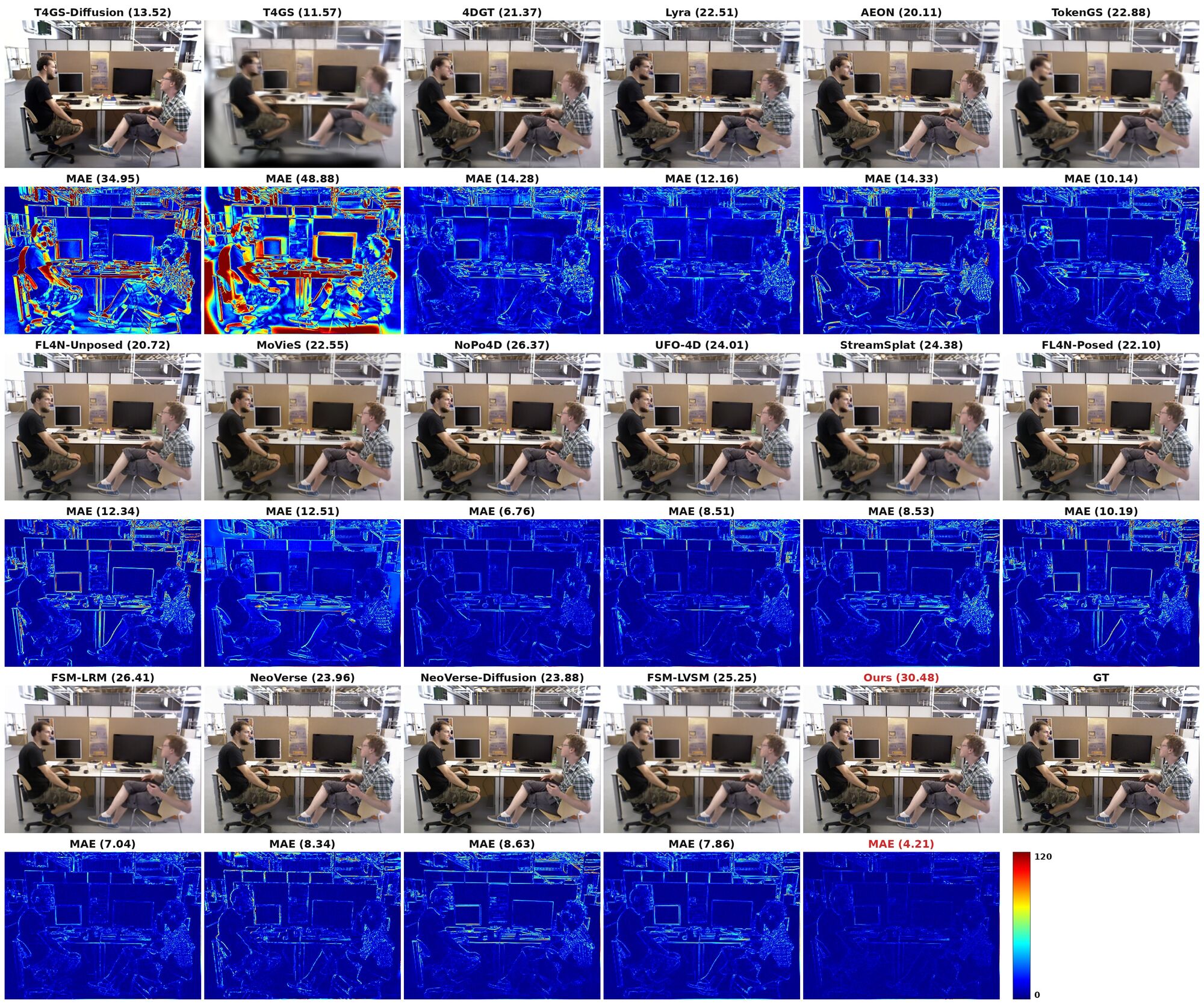}
    \caption{Qualitative renderings of all methods.}
\end{figure*}

\begin{figure*}[t]
    \centering
    \includegraphics[width=1.0\textwidth,height=0.98\textheight,keepaspectratio]{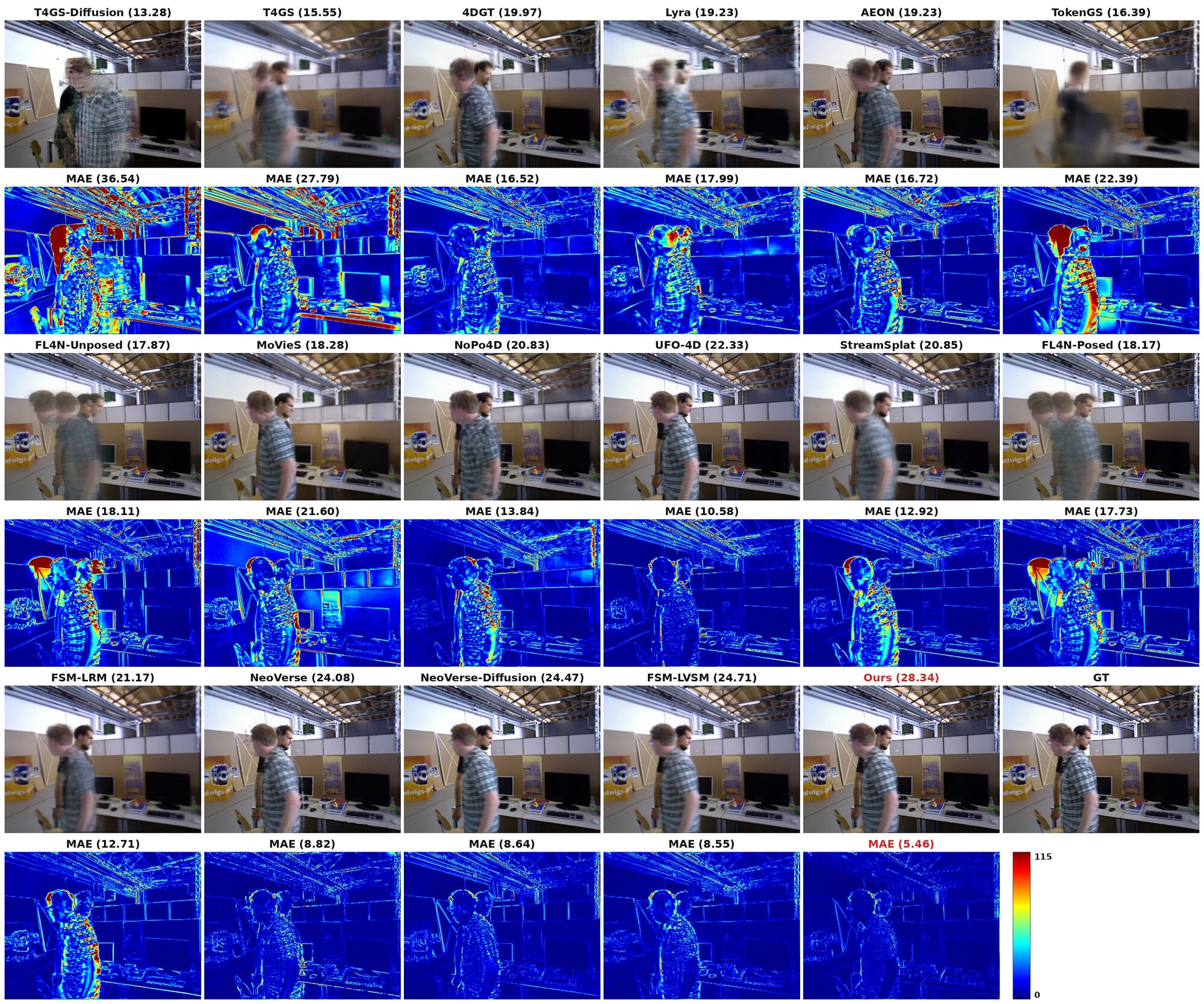}
    \caption{Qualitative renderings of all methods.}
\end{figure*}

\begin{figure*}[t]
    \centering
    \includegraphics[width=1.0\textwidth,height=0.98\textheight,keepaspectratio]{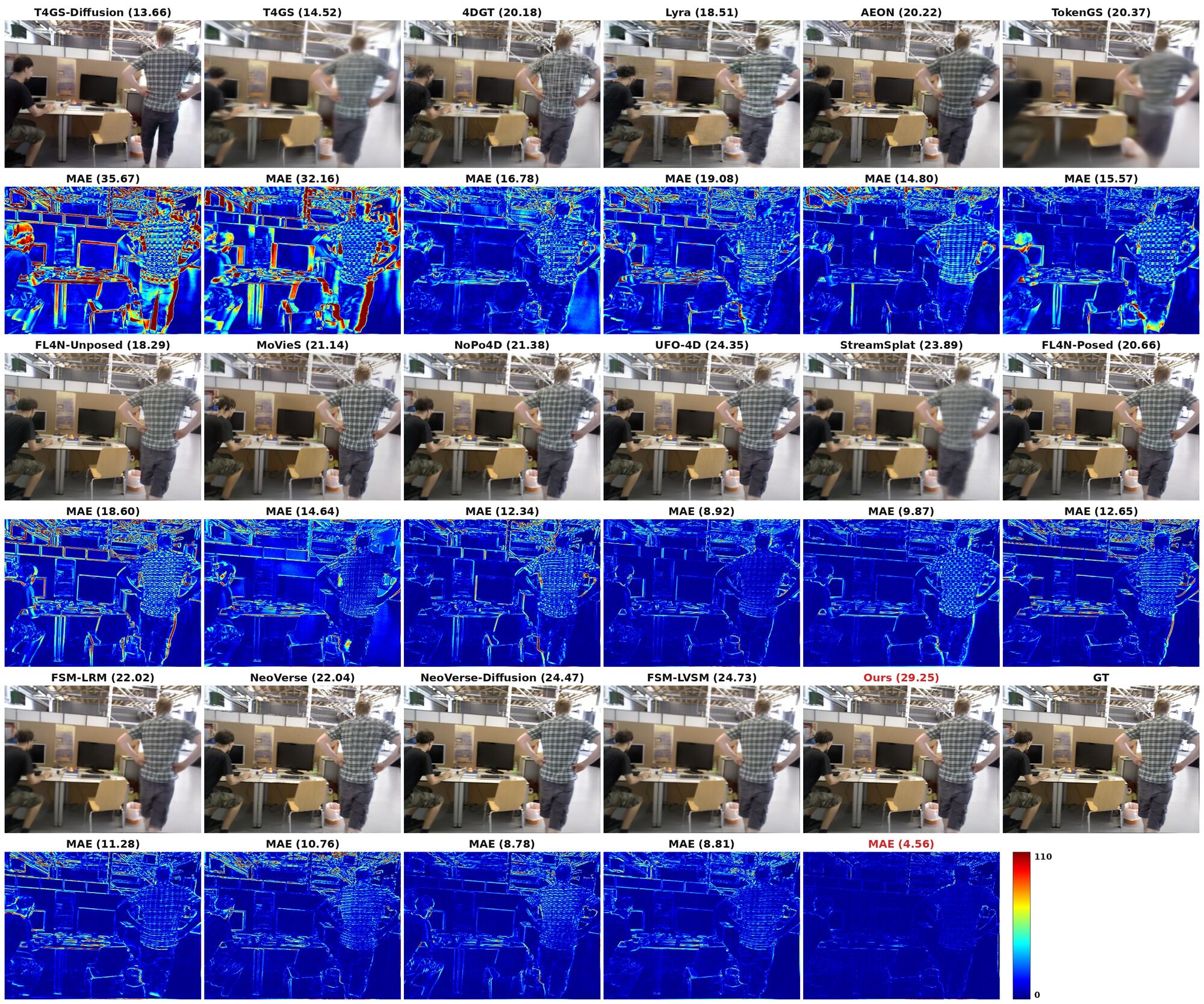}
    \caption{Qualitative renderings of all methods.}
    \label{fig:qualitative_end}
\end{figure*}